\documentclass{article} %
\usepackage{iclr2027_conference,times}

\usepackage{amsmath,amsfonts,bm}

\def\eqref#1{equation~\ref{#1}}

\def\1{\bm{1}}

\DeclareMathAlphabet{\mathsfit}{\encodingdefault}{\sfdefault}{m}{sl}
\SetMathAlphabet{\mathsfit}{bold}{\encodingdefault}{\sfdefault}{bx}{n}

\usepackage{hyperref}
\usepackage{url}

\usepackage{booktabs}
\usepackage{tabularx}
\usepackage{makecell}
\usepackage{multirow}
\usepackage{longtable}
\usepackage{graphicx}
\usepackage{capt-of}
\usepackage{wrapfig}
\usepackage{needspace}
\usepackage[table]{xcolor}
\usepackage[font=small]{caption}
\usepackage{enumitem}

\definecolor{cb_orange}{RGB}{213,94,0}
\definecolor{cb_green}{RGB}{34,136,51}
\definecolor{cbgreen}{RGB}{34,136,51}
\definecolor{sky_blue}{RGB}{204, 238, 255}
\definecolor{cb_purple}{RGB}{170, 51, 119}
\definecolor{cb_red}{RGB}{204, 51, 17}
\definecolor{cb_blue}{RGB}{0, 119, 187}
\definecolor{mydarkblue}{rgb}{0,0.08,0.45}
\definecolor{forestgreen}{RGB}{34,139,34}
\definecolor{periwinkle}{rgb}{0.4, 0.4, 0.8}
\definecolor{royalazure}{rgb}{0.0, 0.22, 0.66}
\definecolor{royalblue}{rgb}{0.0, 0.14, 0.4}
\definecolor{royalblue}{rgb}{0.0, 0.14, 0.4}
\definecolor{orange}{rgb}{0.72,0.31,0.00}
\definecolor{green}{rgb}{0.22,0.46,0.00}
\definecolor{blue}{rgb}{0.03,0.35,0.93}

\hypersetup{
    colorlinks=true,
    citecolor=blue,
    linkcolor=blue,
    urlcolor=royalazure
}

\title{Rethinking High-Fidelity View Synthesis: Simple Homography Augmentation for Viewpoint-Robust VLAs}

\author{Yusei Koen, Taiki Miyanishi, Yuta Oshima, Shu Morikuni, \\
\textbf{Daichi Azuma, Masahiro Suzuki, Yutaka Matsuo} \\[3pt]
The University of Tokyo\\
\texttt{yusei.koen@weblab.t.u-tokyo.ac.jp} \\
}

\iclrfinalcopy
\begin{document}

\maketitle
\pagestyle{plain} %

\begin{abstract}

Vision-Language-Action (VLA) models perform strongly across diverse language-conditioned manipulation tasks but remain sensitive to camera viewpoint changes.
Recent 3D-aware augmentation methods address this challenge by generating observations from novel viewpoints through learned view synthesis or 3D reconstruction.
However, generating these views is computationally expensive and requires additional pretrained models.
To address these limitations, we propose \textbf{SHARP} (\textbf{S}imple \textbf{H}omography \textbf{A}ugmentation for \textbf{R}obust \textbf{P}olicies), a lightweight view-augmentation method that improves VLA robustness to unseen third-person camera viewpoints.
For VLAs that combine third-person and wrist-camera observations, SHARP applies randomly sampled homographies to third-person images during policy finetuning while preserving the paired wrist observations and action labels.
These inexpensive 2D transformations enable online augmentation of demonstrations from a single third-person viewpoint, without additional pretrained synthesis or reconstruction models.
Evaluations on RLBench, LIBERO, and three real-robot tasks show that SHARP achieves success rates competitive with the evaluated view-synthesis methods at substantially lower augmentation cost.
Compared with policies finetuned on the same data without augmentation, SHARP improves average success by 11.8 percentage points on RLBench and 16.4 percentage points on LIBERO across all evaluated viewpoints.
On the real robot, the gain is 12.2 percentage points averaged over two shifted viewpoints.
Our analyses indicate complementary roles for wrist-grounded control and geometric variation approximating viewpoint changes.
These results suggest that lightweight geometric augmentation can suffice without faithful novel-view reconstruction when useful wrist observations remain available.
\end{abstract}

\section{Introduction}

Vision-Language-Action (VLA) models~\citep{2023_brohan_rt2,2024_kim_openvla,2024_black_pi0} can perform diverse manipulation tasks based on visual observations and language instructions.
However, changes in camera viewpoint can substantially degrade their performance~\citep{2025_fei_liberoplus}.
Such shifts alter the apparent positions, sizes, and visibility of objects, even when the task and physical scene remain unchanged.
This sensitivity limits the reuse of demonstrations collected with a fixed camera setup.
An important practical goal is to improve viewpoint robustness without collecting additional demonstrations at the target viewpoints.

Prior work addresses viewpoint changes in several ways.
Some methods incorporate camera geometry into policy inputs~\citep{2025_jiang_camcond}, while others transform test-time observations to resemble the training viewpoint~\citep{2026_heo_anycamvla}.
A promising line of work explores 3D-aware data augmentation, expanding policy training data with observations from different viewpoints.
For example, VISTA uses learned novel-view synthesis~\citep{2024_tian_vista}, while GenSplat renders additional views from feed-forward 3D Gaussian reconstructions~\citep{2026_wang_gensplat}.
These methods improve viewpoint robustness without modifying the policy architecture or adding inference-time processing.

These augmentation methods, however, require substantial computation for novel-view synthesis, raising the question of whether faithful view synthesis is necessary for viewpoint robustness when stable wrist observations are available.
Since the wrist-camera setup remains unchanged under third-person viewpoint shifts, augmentation may improve robustness partly by encouraging greater use of wrist observations.
Our analysis of a VISTA-finetuned policy shows increased attention to wrist images (\hyperref[sec:motivating]{Section~\ref*{sec:motivating}}), consistent with this possibility.
We further hypothesize that geometric variation in third-person images can provide additional benefits alongside wrist-grounded control, even without faithful view synthesis.
We therefore investigate lightweight 2D transformations as a low-cost approach to introducing such variation and improving viewpoint robustness.

\begin{figure}[t]
\centering
\includegraphics[width=\linewidth]{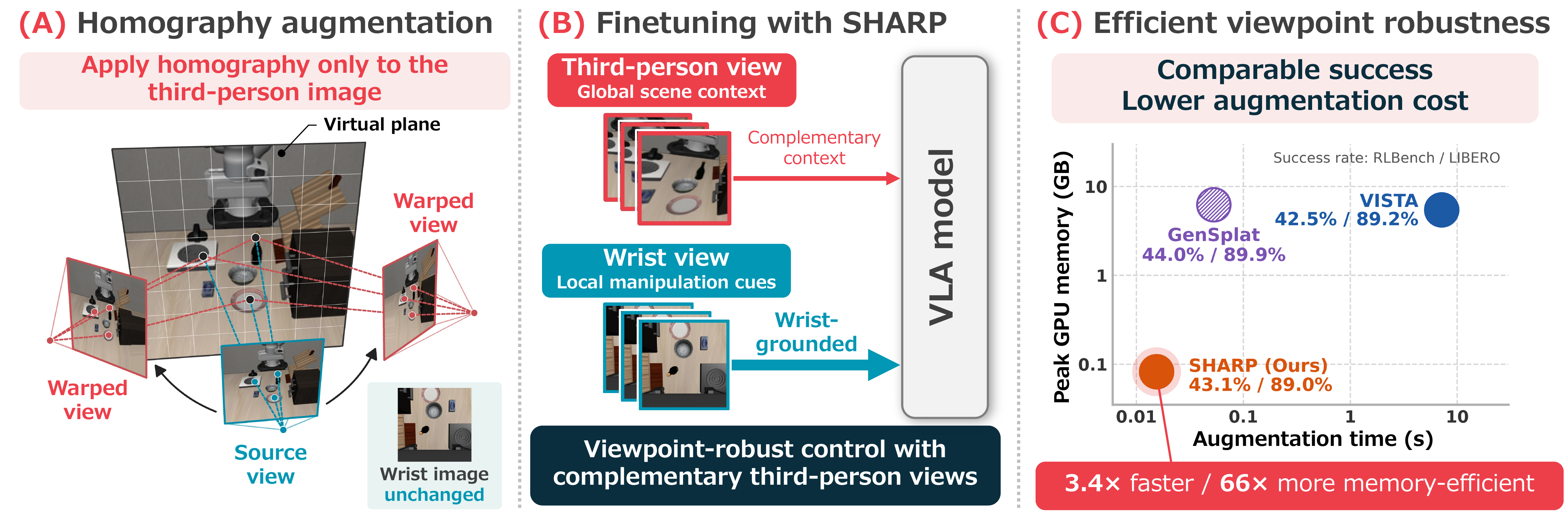}
\caption{Overview of SHARP.
\textbf{(A) Homography augmentation.} Random homographies transform source-view third-person images while preserving paired wrist observations and action labels.
\textbf{(B) Finetuning with SHARP.} Our analyses suggest that SHARP encourages wrist-grounded control complemented by third-person information.
\textbf{(C) Efficient viewpoint robustness.} SHARP achieves success rates competitive with the evaluated view-synthesis methods while substantially reducing augmentation time and peak GPU memory use.}
\label{fig:overview}
\vspace{-10pt}
\end{figure}

We propose \textbf{SHARP} (\textbf{S}imple \textbf{H}omography \textbf{A}ugmentation for \textbf{R}obust \textbf{P}olicies), a lightweight augmentation method for improving VLA robustness to viewpoint changes.
During finetuning, SHARP applies randomly sampled homographies~\citep{2003_hartley_mvg} to third-person images while retaining the paired wrist observations and action labels (\hyperref[fig:overview]{Figure~\ref*{fig:overview}(A, B)}).
These lightweight 2D warps combine changes in image position, scale, orientation, and perspective to approximate image variations associated with viewpoint changes.
The low cost of these transformations enables fresh augmentations at each training step.
The method uses demonstrations collected from a single third-person viewpoint and requires neither target-view demonstrations nor a learned view-synthesis model.

We evaluate SHARP with $\pi_{0.5}$ on RLBench~\citep{2020_james_rlbench} and LIBERO~\citep{2023_liu_libero}.
At evaluation time, we change the third-person camera viewpoint while keeping the wrist camera's mounting position fixed.
Compared with matched finetuning without homography augmentation, SHARP improves average success by 11.8 and 16.4 percentage points on RLBench and LIBERO, respectively.
Comparisons with VISTA, with and without generator finetuning, and GenSplat show competitive success rates at lower image-generation cost (\hyperref[fig:overview]{Figure~\ref*{fig:overview}(C)}).
In our measurements, SHARP achieves at least a $3.4\times$ reduction in per-image generation time and a $66\times$ reduction in peak GPU
memory use relative to the evaluated synthesis pipelines.
SHARP also improves success averaged over three real-robot tasks (\hyperref[sec:real_robot_results]{Section~\ref*{sec:real_robot_results}}).
We further investigate what contributes to SHARP's gains in viewpoint robustness.
SHARP, VISTA, and GenSplat show increased wrist-image attention and smaller performance drops under third-person blackout than No augmentation, consistent with greater wrist reliance.
SHARP also outperforms a wrist-only policy at small to moderate viewpoint shifts, and blacking out or freezing its third-person input reduces success, indicating that third-person information remains useful.
Furthermore, SHARP outperforms other 2D augmentation methods in strength-matched comparisons, supporting the value of geometric variation beyond perturbation magnitude alone.
On LIBERO, its gains persist on average even under small wrist-camera tilts but disappear without wrist observations.

In this work, we make three main contributions:
(1) We show that simple geometric augmentation can achieve competitive viewpoint robustness without faithful novel-view reconstruction in VLAs with third-person and wrist cameras. Our lightweight online homography method, SHARP, achieves success competitive with the evaluated view-synthesis methods at substantially lower augmentation cost on RLBench, LIBERO, and three real-robot tasks, with gains across three VLA backbones on LIBERO.
(2) Our analyses suggest two complementary effects: geometric variation that roughly mimics viewpoint changes, and greater use of wrist observations while retaining useful third-person information. Shared camera-use patterns across SHARP and the evaluated view-synthesis methods help explain their comparable robustness.
(3) We characterize SHARP's conditions and limits: gains persist on average under small wrist-camera tilts but disappear without wrist observations in our evaluations, suggesting that lightweight geometric augmentation can suffice when useful complementary observations remain available.

\section{Problem Formulation}
\label{sec:problem}

Our objective is to improve the task success of a pretrained VLA policy under third-person camera
viewpoint changes without using target-view demonstrations during finetuning.
We consider language-conditioned manipulation tasks.
At environment timestep $t$, the observation
$o_t=(I_t^{\mathrm{third}},I_t^{\mathrm{wrist}},s_t,\ell)$ contains a third-person image,
a wrist-camera image, a proprioceptive state $s_t$, and a task instruction $\ell$ that is fixed within
an episode.
The policy $\pi_\theta(a_{t:t+H}\mid o_t)$, parameterized by $\theta$, predicts a sequence of
actions $a_{t:t+H}=(a_t,a_{t+1},\ldots,a_{t+H-1})$ given $o_t$, where $a_t$ is the action at timestep $t$
and $H$ is the chunk length.
Let $v_{\mathrm{src}}$ and $v_{\mathrm{tgt}}$ denote the source and target third-person camera
viewpoints, respectively.
We finetune $\pi_\theta$ on a dataset $\mathcal{D}_{\mathrm{src}}$ of demonstrations collected at
$v_{\mathrm{src}}$ and evaluate the resulting policy at $v_{\mathrm{tgt}}$.
The wrist-camera setup, task, embodiment, and action coordinates remain unchanged between viewpoints.

\section{Motivating Analysis}
\label{sec:motivating}

Wrist cameras observe the local manipulation region, while third-person cameras can cover parts of the scene outside the wrist camera's field of view~\citep{2022_hsu_handcam}.
We examine how viewpoint augmentation affects a policy's use of these complementary observations.

\noindent\textbf{Setup.}~~
We use VISTA~\citep{2024_tian_vista} as an example of learned novel-view synthesis.
On LIBERO~\citep{2023_liu_libero}, we compare three $\pi_{0.5}$ policies~\citep{2025_pi_pi05}: the released LIBERO checkpoint without additional finetuning (Pretrained), the same checkpoint finetuned on the original source-view demonstrations (No augmentation), and its counterpart finetuned with VISTA augmentation (VISTA).
The two finetuned policies use the same source demonstrations and policy-update budget (\hyperref[sec:setup]{Section~\ref*{sec:setup}}).
VISTA varies third-person images while preserving paired wrist observations and action labels.
The analysis uses the source viewpoint $v_{\mathrm{src}}$, with no viewpoint change at evaluation time.

\begin{wrapfigure}{R}{0.34\textwidth}
\centering
\vspace{-15pt}
\includegraphics[width=\linewidth]{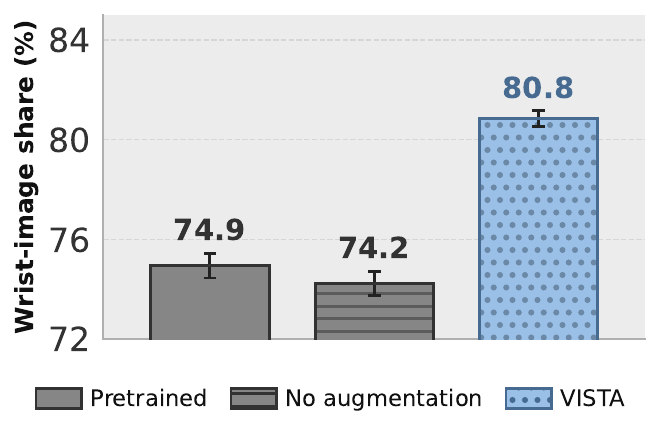}
\caption{Wrist-image attention share on LIBERO. VISTA increases the share of attention to wrist images.}
\label{fig:motivating_attention}
\end{wrapfigure}

\noindent\textbf{Attention allocation across cameras.}~~
To examine visual attention during action prediction, we measure attention from action tokens to each camera's image tokens using identical source-view observations for all three policies (\hyperref[fig:motivating_attention]{Figure~\ref*{fig:motivating_attention}}).
For each observation, we define the wrist-image attention share as
$r=A_{\mathrm{wrist}}/(A_{\mathrm{third}}+A_{\mathrm{wrist}})$, where
$A_{\mathrm{wrist}}$ and $A_{\mathrm{third}}$ denote the attention mass from action tokens
to wrist-image tokens and third-person image tokens, respectively.
Measurement and aggregation details are provided in \hyperref[app:attention_measurement]{Appendix~\ref*{app:attention_measurement}}.
The wrist-image attention share is 74.9\% for Pretrained, 74.2\% for No augmentation, and 80.8\% for VISTA.
Thus, VISTA increases the share by 5.9 percentage points relative to Pretrained and by 6.6 percentage points relative to No augmentation.

\noindent\textbf{Hypotheses and research question.}~~
The observed attention shift suggests that viewpoint augmentation may change how the policy uses the two camera streams.
First, we hypothesize that wrist-grounded control contributes to the robustness gains from viewpoint augmentation.
Varying third-person images while preserving paired wrist observations may encourage the policy to use the wrist view as a stable basis for control.
Other forms of third-person image augmentation may also encourage greater wrist reliance.
Exclusive wrist reliance can be a shortcut~\citep{2026_huang_scvc,2026_huang_crossviewaction}, but greater wrist reliance can still be useful if the policy also uses third-person information.
Second, we hypothesize that geometric variations that roughly mimic viewpoint changes improve viewpoint robustness when stable wrist observations are available.
We also examine whether the resulting policy continues to benefit from third-person information.

VISTA improves viewpoint robustness despite imperfections in its synthesized views (\hyperref[app:vista_images]{Appendix~\ref*{app:vista_images}}, \hyperref[fig:aug_examples]{Figure~\ref*{fig:aug_examples}}).
These observations and hypotheses motivate us to ask whether simple geometric augmentation of third-person images, while preserving paired wrist observations, can improve viewpoint robustness without faithful novel-view synthesis.
We introduce SHARP in \hyperref[sec:method]{Section~\ref*{sec:method}} and evaluate both hypotheses in the subsequent experiments.

\section{Method}
\label{sec:method}

SHARP improves viewpoint robustness by applying random homography transformations to third-person images during policy finetuning.
Each training step uses freshly sampled transformations while preserving the paired wrist observations and action labels.
The method retains the policy's original training objective and requires no changes to its architecture or inference procedure.

\begin{figure}[t]
\centering
\begin{minipage}[t]{0.46\textwidth}
\centering
\includegraphics[width=\linewidth]{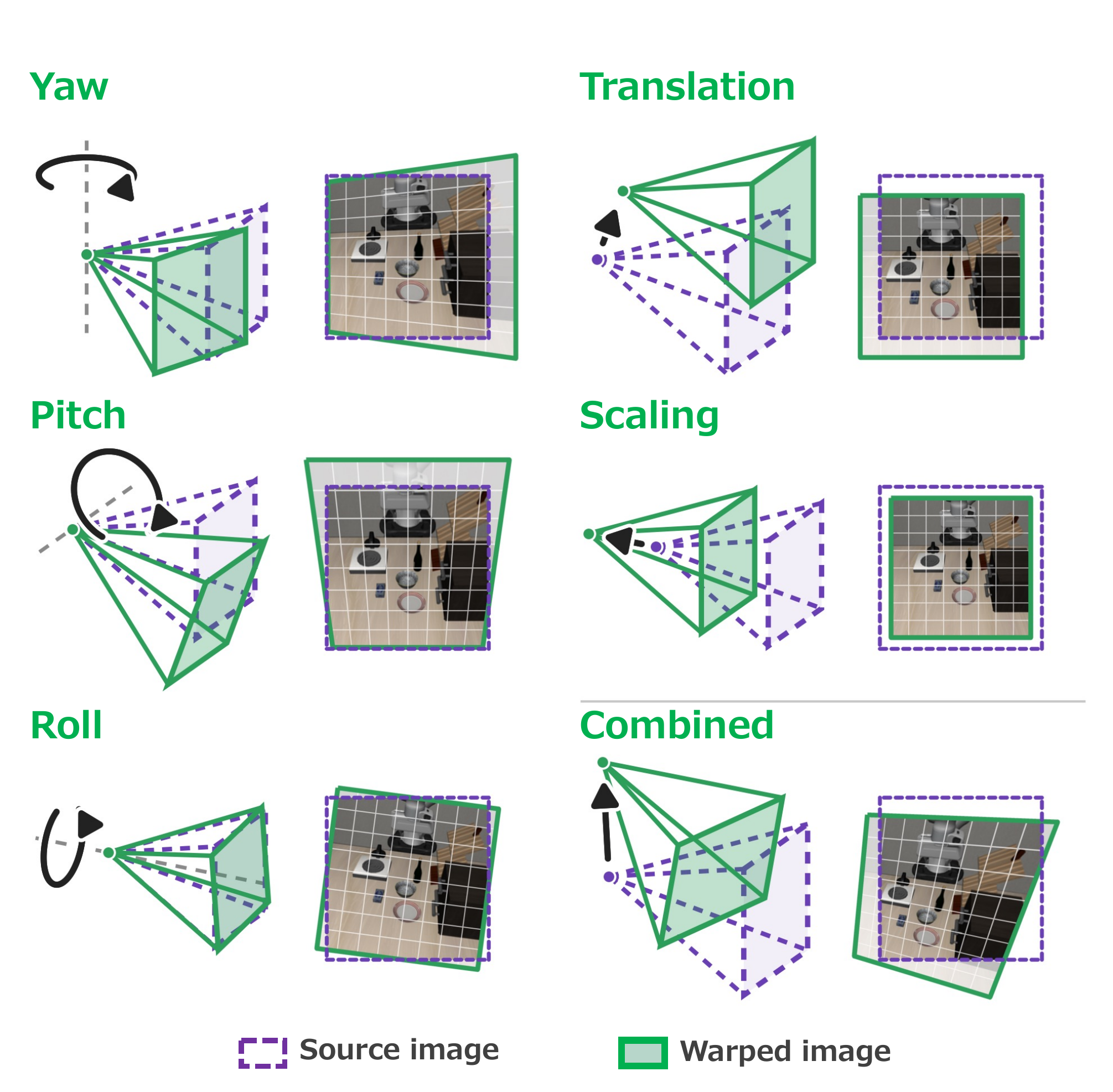}
\end{minipage}
\hfill
\begin{minipage}[t]{0.46\textwidth}
\centering
\includegraphics[width=\linewidth]{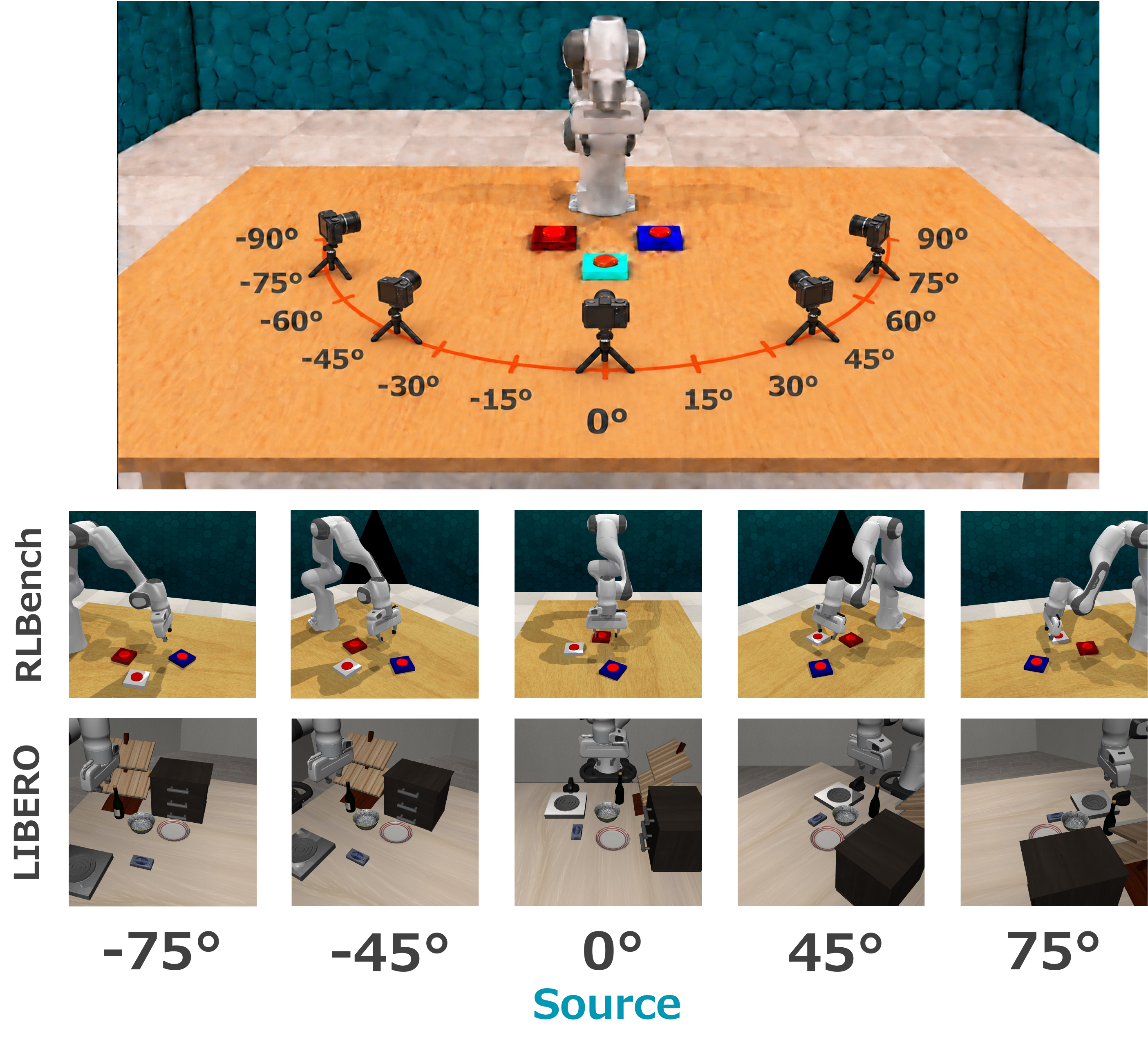}
\end{minipage}
\caption{\textbf{(Left)} Individual homography components and their combined effect on a source image.
Purple dashed and green solid outlines indicate source and transformed configurations.
\textbf{(Right)} Evaluation camera positions and example observations on RLBench and LIBERO.
The source view is at $0^\circ$, and the remaining viewpoints are target views.
}
\label{fig:homography_examples}
\label{fig:task_viewpoints}
\end{figure}

\subsection{Homography Transformation}
\label{sec:homography}
We use homographies as flexible, inexpensive 2D transformations to approximate image changes associated with camera viewpoint shifts.
A homography is a 2D projective transformation that can combine image translation, scaling, rotation, and perspective distortion~\citep{2003_hartley_mvg}.
We parameterize the transformation using a virtual camera and a fronto-parallel reference plane.
The parameters $\omega=(R,\mathbf{t})$ consist of a rotation matrix $R$ and a translation vector $\mathbf{t}=(t_x,t_y,t_z)^\top$.
The rotation matrix $R$ is parameterized by roll, pitch, and yaw, corresponding to rotations about the virtual camera's optical, horizontal, and vertical axes, respectively.
Roll rotates the image in its plane, while yaw and pitch introduce perspective distortions.
For the translation vector $\mathbf{t}$, we use the lateral components $(t_x,t_y)$ to control image displacement and the depth component $t_z$ to vary image scale.
Given a virtual intrinsic matrix $K$, a plane normal $n=(0,0,1)^\top$, and a normalized plane distance $d=1$, we construct the homography
\begin{equation}
H_\omega = C_R K\left(R + \frac{\mathbf{t} n^\top}{d}\right)K^{-1},
\label{eq:homography}
\end{equation}
where $C_R$ is an image-plane translation that compensates for the image-center displacement induced by rotation alone, while preserving the effect of the virtual-camera translation $\mathbf{t}$.
The virtual camera and reference plane define the augmentation without requiring estimates of scene depth or the physical camera pose.
We apply $H_\omega$ to an image $I$ through inverse mapping with bilinear interpolation.
Pixels mapped outside the source image take the value of the nearest boundary pixel.
\hyperref[fig:homography_examples]{Figure~\ref*{fig:homography_examples}} \textbf{(Left)} illustrates yaw, pitch, roll, image translation, and scaling, as well as their combined effect.
Additional examples appear in \hyperref[app:vista_images]{Appendix~\ref*{app:vista_images}} (\hyperref[fig:aug_examples]{Figure~\ref*{fig:aug_examples}}).

\subsection{Policy Finetuning with Augmentation}
\label{sec:finetuning}

SHARP finetunes a pretrained policy by applying random homographies to source-view third-person images.
At each training step, we independently sample $\omega\sim p_{\mathrm{aug}}$ for each third-person image in the batch.
We sample yaw, pitch, and roll from predefined ranges.
Translation and scaling are jointly determined by a virtual-camera translation vector sampled with a random direction and magnitude.
We chose the default parameter ranges by visually inspecting the warped images to avoid distortions that make the scene unrecognizable.
\hyperref[app:homography_sampling]{Appendix~\ref*{app:homography_sampling}} provides the sampling distributions, numerical ranges, and implementation details.

For a source observation $o_t$, let $\widetilde{I}_t^{\mathrm{third}}$ denote the image obtained by applying $H_\omega$ to $I_t^{\mathrm{third}}$ as described in \hyperref[sec:homography]{Section~\ref*{sec:homography}}.
The augmented observation is
\begin{equation}
\mathcal{H}_\omega(o_t)
= \bigl(\widetilde{I}_t^{\mathrm{third}},
I_t^{\mathrm{wrist}},s_t,\ell\bigr).
\end{equation}
Only the third-person image is transformed.
The paired wrist image, proprioceptive state, and instruction remain unchanged, and the augmented observation is paired with the original action labels.
SHARP retains the original training objective of the policy.
For $\pi_{0.5}$~\citep{2025_pi_pi05}, we use its conditional flow-matching loss.
Let $\mathcal{L}_{\mathrm{FM}}(\theta,o_t,a_{t:t+H})$ denote this loss for an observation and its corresponding action chunk, averaged over sampled noise and flow timesteps.
The finetuning objective is
\begin{equation}
    \mathcal{L}_s(\theta)
      = \mathbb{E}_{(o_t,a_{t:t+H})\sim\mathcal{D}_{\mathrm{src}},\,\omega\sim p_{\mathrm{aug}}}
         [\mathcal{L}_{\mathrm{FM}}(\theta,\mathcal{H}_\omega(o_t),a_{t:t+H})].
    \label{eq:source_loss}
\end{equation}
In this work, we use low-rank adaptation (LoRA)~\citep{2021_hu_lora} in the vision encoder, language backbone, and action expert while keeping the pretrained weights frozen.

\section{Experiments}
\label{sec:experiments}
The main text focuses on viewpoint generalization without target-view demonstrations.
Additional experiments extending SHARP to one-shot viewpoint adaptation are presented in
\hyperref[app:one_shot_details]{Appendix~\ref*{app:one_shot_details}}.

\subsection{Experimental Setup}
\label{sec:setup}

\noindent\textbf{Simulation Experiments.}~~We evaluate viewpoint generalization on two simulation benchmarks, RLBench~\citep{2020_james_rlbench} and LIBERO~\citep{2023_liu_libero}.
We use a subset of 12 RLBench tasks, listed in \hyperref[app:rlbench_tasks]{Appendix~\ref*{app:rlbench_tasks}}.
For LIBERO, we evaluate on four suites totaling 40 tasks.

\begin{wrapfigure}[14]{r}{0.5\textwidth}
\centering
\includegraphics[width=\linewidth]{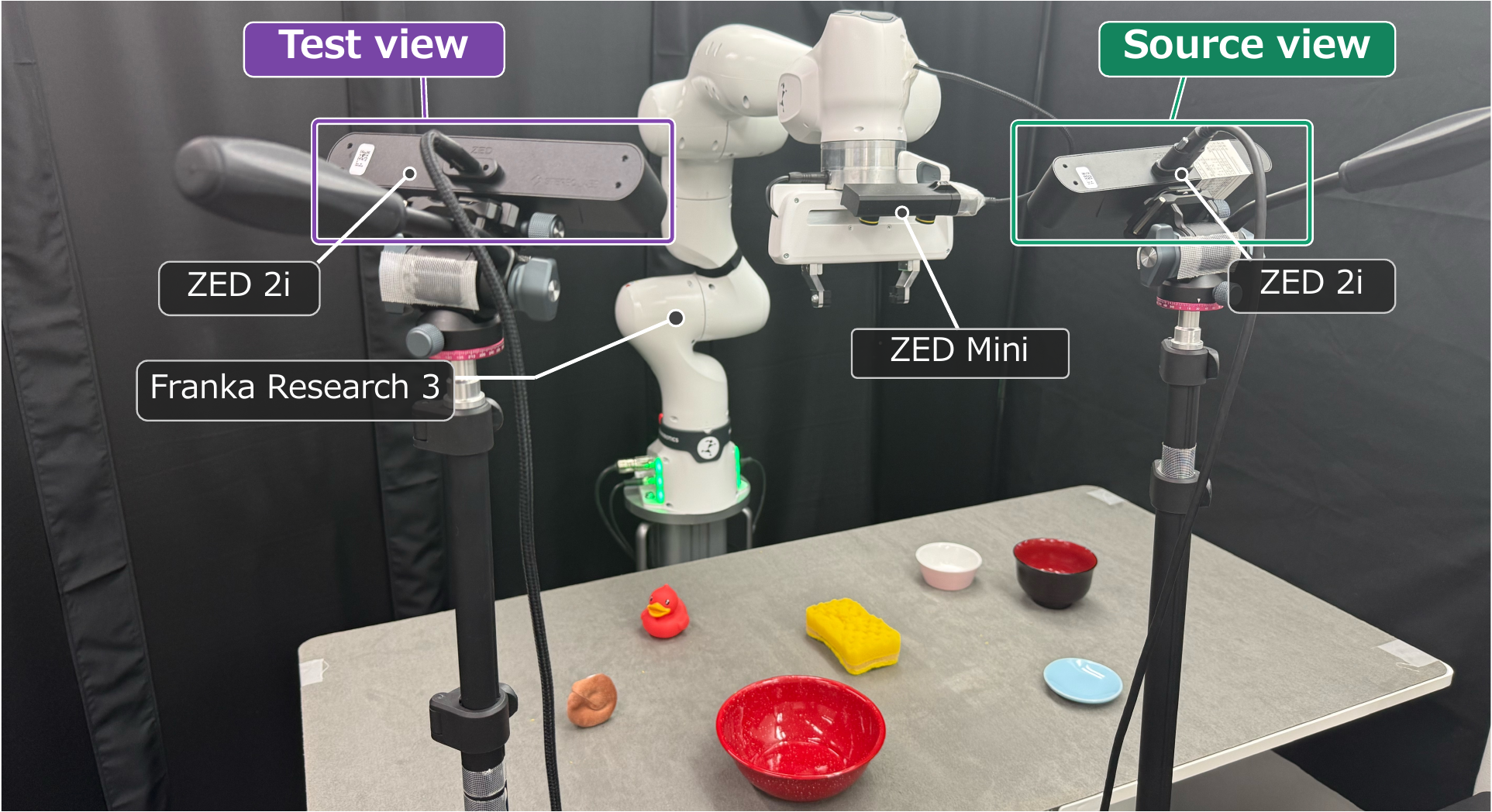}
\caption{Real-robot setup. The policy uses one external camera view together with the wrist-camera view.}
\label{fig:real_robot_setup}
\end{wrapfigure}
\noindent\textbf{Real-Robot Experiments.}~~
We evaluate on three tabletop manipulation tasks using a Franka Research 3 arm
with third-person and wrist-camera observations (Figure~\ref{fig:real_robot_setup}).
We vary the third-person viewpoint while keeping the wrist-camera mounting unchanged.
Task descriptions, data collection, and hardware and control details are provided in
\hyperref[app:real_robot_setup]{Appendix~\ref*{app:real_robot_setup}}.

\noindent\textbf{Policy backbones.}~~
We use $\pi_{0.5}$~\citep{2025_pi_pi05} for our main experiments, initialized from an RLBench-finetuned base model or the public LIBERO checkpoint in simulation.
For the real-robot experiments, we initialize from the public DROID checkpoint of $\pi_{0.5}$ and first finetune it on our source-view demonstrations to obtain a shared task-specific checkpoint.
To assess whether SHARP's benefits extend beyond $\pi_{0.5}$, we additionally evaluate it with OpenVLA-OFT~\citep{2025_kim_openvlaoft} and X-VLA~\citep{2026_zheng_xvla} on LIBERO using their public checkpoints.
All three backbones receive third-person and wrist-camera images and a language instruction.
$\pi_{0.5}$ uses proprioceptive inputs on RLBench but not on LIBERO.
OpenVLA-OFT and X-VLA use robot state inputs on LIBERO.

\noindent\textbf{Compared methods.}~~
In simulation, we compare SHARP with source-view finetuning and learned view-synthesis methods.
{No augmentation} serves as the source-view baseline, finetuning the policy on the source-view demonstrations without viewpoint augmentation.
For learned view synthesis, we evaluate {VISTA}~\citep{2024_tian_vista}, which synthesizes augmented views using ZeroNVS~\citep{2024_sargent_zeronvs}, either with its released checkpoint (VISTA) or after benchmark-specific finetuning (VISTA-FT).
We also include GenSplat~\citep{2026_wang_gensplat}, which uses feed-forward 3D Gaussian reconstruction and renders additional views from sampled camera poses, as a reference with additional input views.
It uses two simulator-rendered images at azimuth offsets of $\pm40^\circ$ from $v_{\mathrm{src}}$, whereas SHARP and both VISTA variants use a single source view as input for augmentation.
For the real-robot experiments, we compare SHARP with No augmentation and VISTA.
Details of view-synthesis model training and image generation are provided in \hyperref[app:vista_images]{Appendix~\ref*{app:vista_images}}.

\noindent\textbf{Training protocol.}~~
In simulation, No augmentation, SHARP, and both VISTA variants use the same source demonstration dataset $\mathcal{D}_{\mathrm{src}}$ within each benchmark.
On RLBench, this dataset contains 100 demonstrations per task and was also used to obtain the initial checkpoint.
Because object configurations vary substantially across evaluation episodes in RLBench, we retain the full dataset to preserve the diversity of object configurations during finetuning.
On LIBERO, $\mathcal{D}_{\mathrm{src}}$ contains one demonstration per task.
GenSplat uses the same number of demonstrations, with the additional input views described above.
Within each benchmark and backbone, all finetuned methods start from the same policy checkpoint and use 1,000 finetuning updates.
For the main $\pi_{0.5}$ comparison on RLBench and LIBERO, we repeat policy finetuning with three random seeds.
The additional backbones, ablations, and camera analyses use one training seed per condition, except for the strength-matched augmentation comparison, homography component-removal ablations, and unaugmented-image mixing experiments with wrist observations, which use three seeds.
Optimizer and adapter settings are provided in \hyperref[app:pi05_settings]{Appendix~\ref*{app:pi05_settings}} for $\pi_{0.5}$ and \hyperref[app:cross_model_settings]{Appendix~\ref*{app:cross_model_settings}} for OpenVLA-OFT and X-VLA.
The real-robot comparison likewise uses the same source-view demonstrations and update budget across methods, with one training seed and no target-view demonstrations.
Training details are provided in \hyperref[app:real_robot_policy]{Appendix~\ref*{app:real_robot_policy}}.

\noindent\textbf{Evaluation protocol.}~~
For the main $\pi_{0.5}$ simulation comparison, we evaluate at the source viewpoint ($0^\circ$) and offsets of $\pm15^\circ$ to $\pm90^\circ$ in $15^\circ$ increments (\hyperref[fig:task_viewpoints]{Figure~\ref*{fig:task_viewpoints}}; \textbf{Right}).
The wrist-camera mounting remains unchanged.
All simulation experiments use the full evaluation task set of each benchmark, with 50 episodes per task and viewpoint.
We report success rates averaged across tasks and training seeds.
The main text reports representative shifts of $\pm45^\circ$ and $\pm75^\circ$, with detailed results in \hyperref[app:detailed_results]{Appendix~\ref*{app:detailed_results}}.
On the real robot, we evaluate task success at Source, Small viewpoint shift, and Large viewpoint shift with 15 trials per method, task, and viewpoint.
Viewpoint definitions and evaluation details are provided in \hyperref[app:real_robot_evaluation]{Appendix~\ref*{app:real_robot_evaluation}}.

\begin{table}[t]
\centering
\begin{minipage}[t]{0.38\textwidth}
\captionsetup{type=figure,skip=3pt}
\centering
\includegraphics[width=\linewidth]{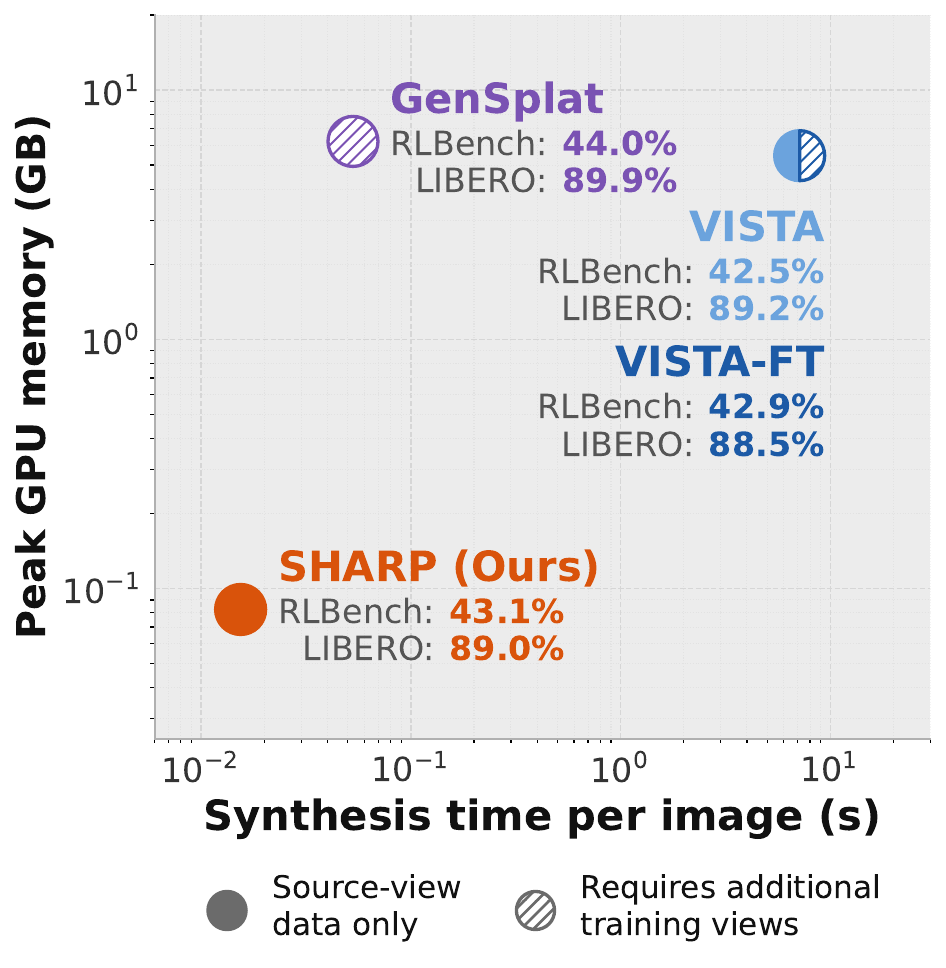}
\caption{Augmentation cost and success.}
\label{fig:synthesis_cost}
\end{minipage}\hfill
\begin{minipage}[t]{0.59\textwidth}
\vspace{0pt}
\caption{Effect of SHARP across three policy backbones on LIBERO (success rate in \%).
Results average three training seeds for $\pi_{0.5}$ and use one seed for OpenVLA-OFT and X-VLA.
SHARP improves success over No augmentation at all four viewpoints shown for each evaluated backbone.}
\label{tab:cross_model}
\fontsize{7.5}{8}\selectfont
\renewcommand{\arraystretch}{1.7}
\setlength{\tabcolsep}{1.2pt}
\begin{tabularx}{\linewidth}{@{}c|c|*{4}{>{\centering\arraybackslash}X}|>{\centering\arraybackslash}>{\columncolor{white}[\tabcolsep][0pt]}X@{}}
\toprule
\textbf{Model} & \textbf{Method}
& $\boldsymbol{-75^\circ}$ & $\boldsymbol{-45^\circ}$
& $\boldsymbol{+45^\circ}$ & $\boldsymbol{+75^\circ}$
& \textbf{Avg.} \\
\midrule
\multirow{2}{*}{\makecell{$\pi_{0.5}$\\\citep{2025_pi_pi05}}}
 & No aug. & 56.2 & 77.1 & 80.0 & 50.7 & 66.0 \\
 & \cellcolor{sky_blue!55}\textbf{SHARP}
 & \cellcolor{sky_blue!55}87.4
 & \cellcolor{sky_blue!55}90.3
 & \cellcolor{sky_blue!55}88.3
 & \cellcolor{sky_blue!55}85.7
 & \cellcolor{sky_blue!55}\textbf{87.9} \\
\midrule
\multirow{2}{*}{\makecell{OpenVLA-OFT\\\citep{2025_kim_openvlaoft}}}
 & No aug. & 25.9 & 55.2 & 61.6 & 38.1 & 45.2 \\
 & \cellcolor{sky_blue!55}\textbf{SHARP}
 & \cellcolor{sky_blue!55}70.0
 & \cellcolor{sky_blue!55}76.9
 & \cellcolor{sky_blue!55}79.8
 & \cellcolor{sky_blue!55}75.3
 & \cellcolor{sky_blue!55}\textbf{75.5} \\
\midrule
\multirow{2}{*}{\makecell{X-VLA\\\citep{2026_zheng_xvla}}}
 & No aug. & 5.0 & 12.2 & 8.7 & 4.4 & 7.6 \\
 & \cellcolor{sky_blue!55}\textbf{SHARP}
 & \cellcolor{sky_blue!55}68.3
 & \cellcolor{sky_blue!55}75.4
 & \cellcolor{sky_blue!55}76.1
 & \cellcolor{sky_blue!55}69.7
 & \cellcolor{sky_blue!55}\textbf{72.4} \\
\bottomrule
\end{tabularx}
\end{minipage}
\end{table}

\subsection{Viewpoint Robustness}

\subsubsection{Simulation Experiments}

\noindent\textbf{Performance and augmentation cost.}~~
\label{sec:performance_comparison}
Averaged across three training seeds, tasks, and all 13 evaluation viewpoints, SHARP achieves success rates of $43.1\pm1.0$\% on RLBench and $89.0\pm0.1$\% on LIBERO (mean $\pm$ standard error), competitive with VISTA and GenSplat at a substantially lower augmentation cost (\hyperref[fig:synthesis_cost]{Figure~\ref*{fig:synthesis_cost}}).
SHARP generates one augmented image in 0.0154\,s, making it approximately $3.4\times$ faster than GenSplat and $460\times$ faster than VISTA.
Peak allocated GPU memory for augmentation is 0.082\,GB, compared with 6.220\,GB for GenSplat and 5.454\,GB for VISTA.

The methods also differ in their input and model requirements.
GenSplat uses two input views at azimuth offsets of $\pm40^\circ$, whereas SHARP and VISTA use a single source view.
VISTA-FT and GenSplat additionally use multi-view rendered images for model finetuning.
SHARP directly warps source-view images without a learned synthesis or reconstruction model.
Its low computational cost allows a fresh transformation each time a frame is sampled during finetuning.
SHARP outperforms a variant that reuses one fixed augmented image per source frame on both benchmarks, suggesting that this training diversity contributes to its performance (\hyperref[app:fixed_homography]{Appendix~\ref*{app:fixed_homography}}).
Additional evaluations under camera elevation angle and distance changes are provided in
\hyperref[app:elevation_distance]{Appendix~\ref*{app:elevation_distance}}.

\noindent\textbf{Generalization across policy models.}~~
To assess whether the benefits of SHARP extend beyond $\pi_{0.5}$, we evaluate it on OpenVLA-OFT~\citep{2025_kim_openvlaoft} and X-VLA~\citep{2026_zheng_xvla}.
For each model, we compare finetuning without augmentation and with SHARP using the same source demonstrations and training budget.
We evaluate at six shifted viewpoints and report four ($\pm45^\circ$, $\pm75^\circ$) here.
As shown in \hyperref[tab:cross_model]{Table~\ref*{tab:cross_model}}, SHARP increases mean success from 45.2\% to 75.5\% on OpenVLA-OFT and from 7.6\% to 72.4\% on X-VLA.
For reference, the comparison on $\pi_{0.5}$ yields an increase from 66.0\% to 87.9\%.
SHARP improves success at all four viewpoints for all three models, supporting its effectiveness across the evaluated policy backbones.

\subsubsection{Real-Robot Experiments}
\label{sec:real_robot_results}

\begin{table}[!t]
\centering
\begin{minipage}[t]{0.42\linewidth}
\vspace{0pt}
\centering
\captionsetup{type=figure,skip=3pt}
\includegraphics[width=\linewidth]{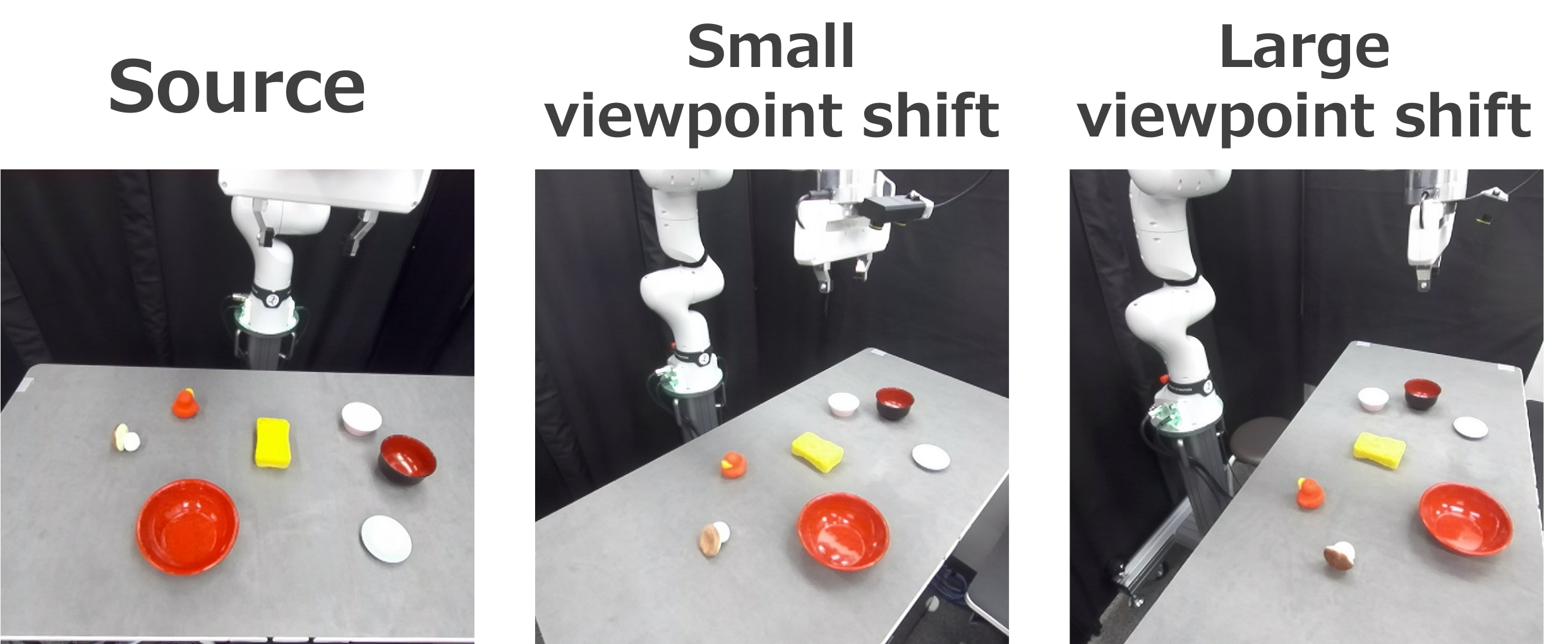}
\caption{Example third-person camera views in the real-robot experiments.
Source is the viewpoint used to collect training data; Small and Large viewpoint shift denote two shifted viewpoints used for evaluation.}
\label{fig:real_robot_views}
\end{minipage}\hfill
\begin{minipage}[t]{0.56\linewidth}
\vspace{0pt}
\centering
\captionsetup{type=table,skip=3pt}
\caption{Real-robot success counts, mean success rates (\%), and measured augmentation costs.
Success is aggregated over the two shifted viewpoints and three tasks.
Dashes indicate no viewpoint augmentation.}
\label{tab:real_robot_summary}
\fontsize{7.5}{9}\selectfont
\renewcommand{\arraystretch}{1.15}
\setlength{\tabcolsep}{2pt}
\begin{tabularx}{\linewidth}{@{}>{\columncolor{white}[0pt][\tabcolsep]}l*{3}{>{\centering\arraybackslash}X}>{\centering\arraybackslash}>{\columncolor{white}[\tabcolsep][0pt]}X@{}}
\toprule
 & \multicolumn{2}{c}{\textbf{Aug. cost $\downarrow$}} & \multicolumn{2}{c}{\textbf{Success $\uparrow$}} \\
\cmidrule(lr){2-3}\cmidrule(l){4-5}
\textbf{Method} & \makecell[t]{\textbf{Time}\\\textbf{(s/img)}} & \makecell[t]{\textbf{GPU mem.}\\\textbf{(GB)}} & \makecell[t]{\textbf{Successful}\\\textbf{trials}} & \makecell[t]{\textbf{Mean}\\\textbf{(\%)}} \\
\midrule
No aug. & --- & --- & 53/90 & 58.9 \\
VISTA & 6.357 & 5.44 & 62/90 & 68.9 \\
\rowcolor{sky_blue!55}
\textbf{SHARP} & \textbf{0.01339} & \textbf{0.0824} & \textbf{64/90} & \textbf{71.1} \\
\bottomrule
\end{tabularx}
\end{minipage}
\end{table}

\hyperref[fig:real_robot_views]{Figure~\ref*{fig:real_robot_views}} shows the evaluated viewpoints, and \hyperref[tab:real_robot_summary]{Table~\ref*{tab:real_robot_summary}} reports success at shifted viewpoints on the three real-robot tasks alongside augmentation costs measured on real-robot images.
Across the two shifted viewpoints, SHARP achieves 71.1\% success (64/90), compared with 58.9\% (53/90) for No augmentation and 68.9\% (62/90) for VISTA.
SHARP exceeds No augmentation by 12.2 percentage points and achieves performance comparable to that of VISTA at substantially lower augmentation cost.
We measure augmentation time and peak GPU memory on real-robot images using the same benchmarking setup as for LIBERO.
Per-task and source-view results are provided in \hyperref[app:real_robot_results]{Appendix~\ref*{app:real_robot_results}}, and cost measurement details in \hyperref[app:cost_measurement]{Appendix~\ref*{app:cost_measurement}}.

\subsection{What Makes the Augmentation Effective?}
\label{sec:ablations}

Having established SHARP's effectiveness across benchmarks and policy backbones, we next examine which aspects of augmentation contribute to its gains.
Specifically, we analyze augmentation type, homography components, and augmentation strength using $\pi_{0.5}$ on LIBERO.

\begin{table}[t]
\centering

\caption{Comparison of image augmentation strategies for viewpoint robustness on LIBERO (success rate in \%).
Each condition uses one training seed.
SHARP achieves the highest success rate at every viewpoint, supporting the benefit of more general geometric transformations.
Color-W/S denote weak/strong color augmentation and H-/V-flip denote horizontal/vertical flipping.}
\label{tab:strength}
\scriptsize
\setlength{\tabcolsep}{3pt}
\renewcommand{\arraystretch}{1.0}
\setlength{\aboverulesep}{0pt}
\setlength{\belowrulesep}{0pt}
\setlength{\extrarowheight}{0.5ex}
\resizebox{\linewidth}{!}{%
\begin{tabular}{c|*{10}{c}|>{\columncolor{sky_blue!55}}c}
\toprule
\textbf{Angle}
& \shortstack{No aug.}
& Crop
& Resize
& \shortstack{Color-W}
& \shortstack{Color-S}
& Noise
& \shortstack{H-flip}
& \shortstack{V-flip}
& \shortstack{Masking}
& \shortstack{Dropout}
& \shortstack{\textbf{SHARP}} \\
\midrule
$-75^\circ$
& 55.2 & 81.7 & 61.2 & 55.6 & 70.8 & 57.1 & 74.8 & 61.4 & 78.2 & 71.5 & \textbf{87.0} \\
$-45^\circ$
& 76.8 & 88.1 & 81.5 & 77.2 & 84.2 & 77.3 & 76.7 & 78.5 & 87.9 & 82.6 & \textbf{91.0} \\
$+45^\circ$
& 79.4 & 86.7 & 82.9 & 80.1 & 83.2 & 80.5 & 77.1 & 81.2 & 86.0 & 82.7 & \textbf{88.0} \\
$+75^\circ$
& 51.4 & 77.1 & 60.6 & 51.9 & 63.5 & 52.5 & 63.6 & 61.3 & 77.6 & 65.2 & \textbf{86.9} \\
\midrule
\textbf{Avg.}
& 65.7 & 83.4 & 71.5 & 66.2 & 75.4 & 66.8 & 73.0 & 70.6 & 82.4 & 75.5 & \textbf{88.2} \\
\bottomrule
\end{tabular}%
}
\vspace{-10pt}
\end{table}

\noindent\textbf{Comparison with other image augmentations.}~~
We compare SHARP with alternative third-person image augmentations to examine the hypothesized benefit of geometric variation in policies using both camera streams (\hyperref[sec:motivating]{Section~\ref*{sec:motivating}}).
The controls include crop, resize, color augmentation, noise, horizontal and vertical flips, random masking, and image dropout.
All methods use the same source demonstrations, pretrained checkpoint, and training budget, modifying only third-person images while preserving wrist observations and action labels.
We evaluate success at four viewpoint shifts ($\pm45^\circ$ and $\pm75^\circ$). Augmentation details and examples appear in \hyperref[app:augmentation_controls]{Appendix~\ref*{app:augmentation_controls}}.

\hyperref[tab:strength]{Table~\ref*{tab:strength}} shows that SHARP achieves the highest mean success rate of 88.2\%, compared with 83.4\% for crop, 82.4\% for random masking, and 65.7\% without augmentation.
Crop and resize also improve viewpoint robustness, indicating that changes in image position and scale already provide useful training variation.
SHARP achieves higher success, consistent with a benefit from combining a broader range of geometric transformations.
To examine whether these gains arise simply from stronger perturbations,
we match crop and affine augmentation to SHARP's mean induced flow magnitude,
and random masking to its mean pixel L1 change.
Across three training seeds, SHARP retains a 2.5--3.9 percentage-point advantage
over these controls
(\hyperref[app:augmentation_controls]{Appendix~\ref*{app:augmentation_controls}},
\hyperref[tab:augmentation_strength_matched]{Table~\ref*{tab:augmentation_strength_matched}}).
These results suggest that the geometric variation introduced by SHARP
contributes to viewpoint robustness beyond
perturbation magnitude alone.

\begin{wrapfigure}{r}{0.45\textwidth}
\centering
\includegraphics[width=\linewidth]{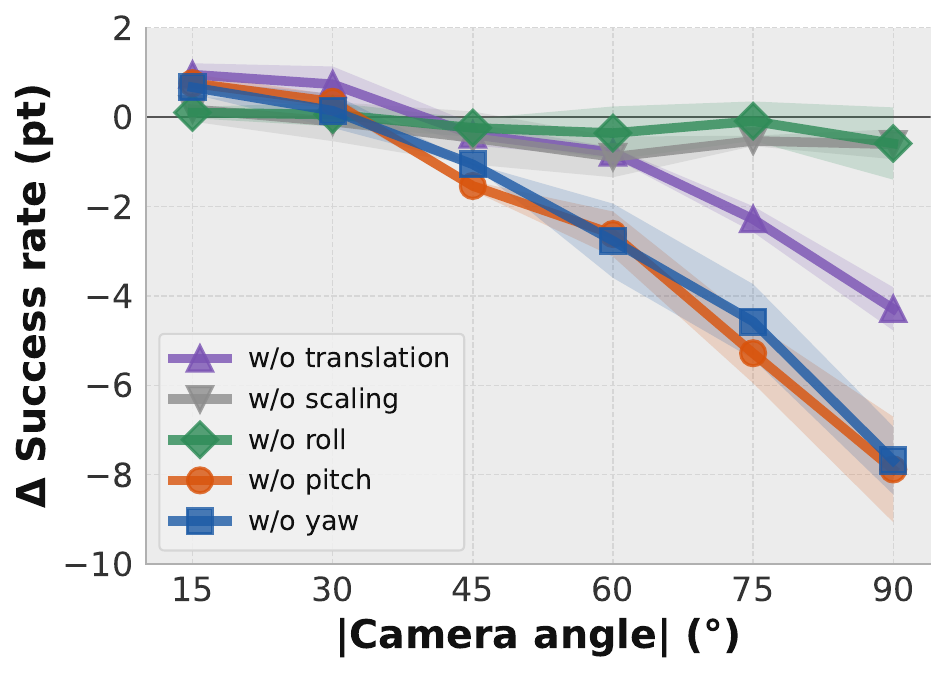}
\caption{Component ablation: mean changes from full SHARP over three seeds, with SE bands.}
\label{fig:homography_components}
\end{wrapfigure}

\noindent\textbf{Contribution of transformation components.}~~
We next examine which homography components contribute to viewpoint robustness under the chosen sampling ranges by removing translation, scaling, roll, pitch, or yaw one at a time.
\hyperref[fig:homography_components]{Figure~\ref*{fig:homography_components}} shows success-rate changes relative to full SHARP, paired within each training seed and averaged over positive and negative viewpoint offsets of the same magnitude, then over three seeds.
Removing individual components has little effect at small viewpoint shifts.
At $\pm90^\circ$, however, removing pitch, yaw, or translation reduces success by $7.9\pm1.2$, $7.7\pm0.8$, or $4.3\pm0.5$ percentage points, respectively (mean $\pm$ standard error).
Removing roll or scaling changes mean success by at most 0.9 percentage points across the evaluated angle magnitudes.
Per-angle results are provided in \hyperref[app:homography_components]{Appendix~\ref*{app:homography_components}}.

\begin{figure}[t]
\centering
\includegraphics[width=\linewidth]{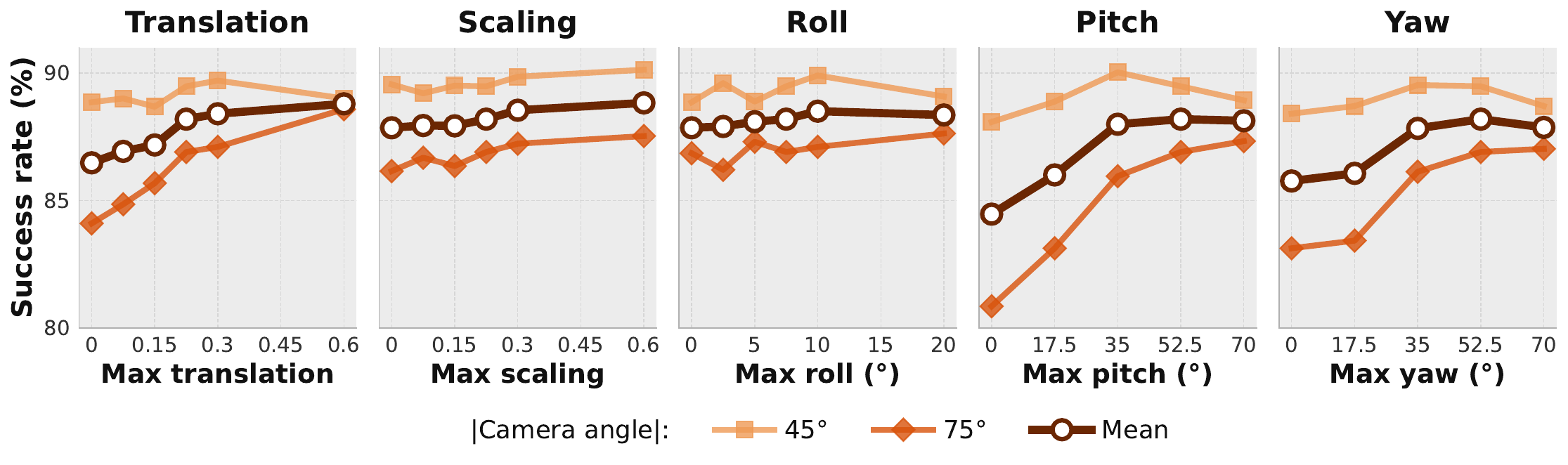}
\vspace{-10pt}
\caption{Effect of homography component strength on LIBERO viewpoint robustness.
Stronger translation, pitch, and yaw generally help most at $\pm75^\circ$, while scaling and roll have smaller effects over the tested ranges.}
\label{fig:homography_component_strength}
\end{figure}

\noindent\textbf{Effect of augmentation strength.}~~
To assess how augmentation strength affects viewpoint robustness, we vary the maximum sampled magnitude of each homography component.
Increasing translation, pitch, and yaw generally improves success more at $\pm75^\circ$ than at $\pm45^\circ$, while scaling and roll have smaller effects over the tested ranges (\hyperref[fig:homography_component_strength]{Figure~\ref*{fig:homography_component_strength}}).
An additional sweep jointly scaling rotation and translation shows similar benefits at large viewpoint shifts (\hyperref[app:warp_strength]{Appendix~\ref*{app:warp_strength}}).

\subsection{The Role of Third-Person and Wrist Observations}
\label{sec:analysis}

Building on the analysis in \hyperref[sec:motivating]{Section~\ref*{sec:motivating}}, we examine how SHARP uses the two camera streams and whether third-person information remains useful.

\begin{figure}[!t]
\centering
\edef\analysispanelheight{\the\dimexpr0.205\linewidth\relax}
\begin{minipage}[t]{0.49\linewidth}
\centering
\raisebox{0pt}[\analysispanelheight][0pt]{%
\includegraphics[height=\analysispanelheight]{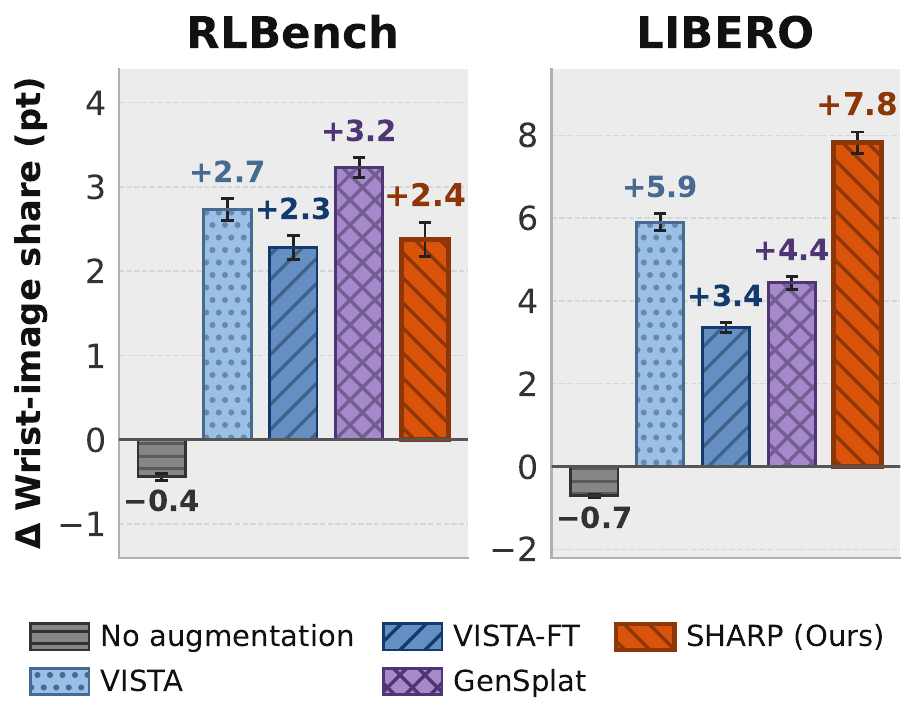}}\hfill%
\raisebox{0pt}[\analysispanelheight][0pt]{%
\includegraphics[height=\analysispanelheight]{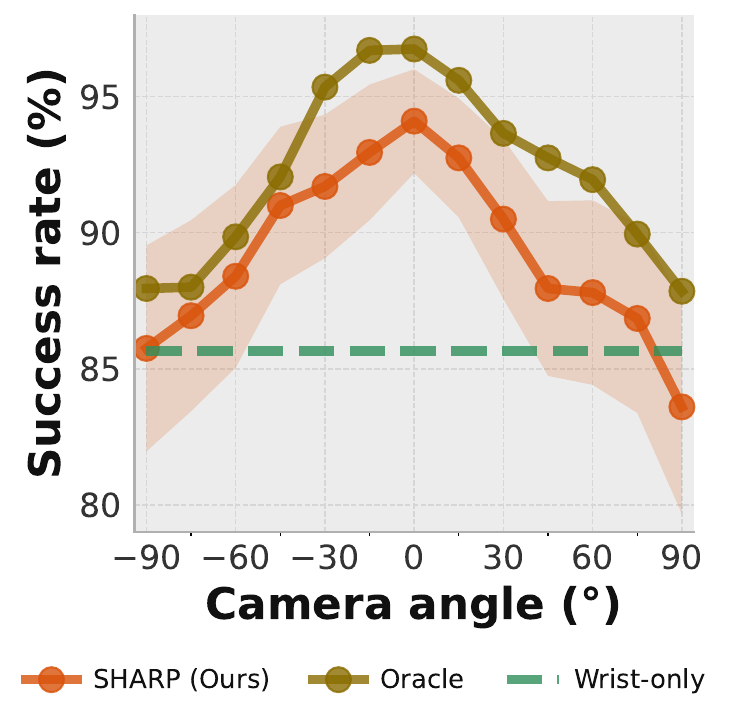}}
\captionsetup{margin=0pt,justification=raggedright,singlelinecheck=false,skip=3pt}
\caption{\textbf{(Left)} Changes in wrist-image attention share from Pretrained on RLBench and LIBERO.
\textbf{(Right)} LIBERO viewpoint robustness of SHARP, a wrist-only policy, and a viewpoint-specific oracle.}
\label{fig:attention_maps}
\label{fig:wrist_only_comparison}
\end{minipage}\hfill%
\begin{minipage}[t]{0.49\linewidth}
\centering
\raisebox{0pt}[\analysispanelheight][0pt]{%
\includegraphics[height=\analysispanelheight]{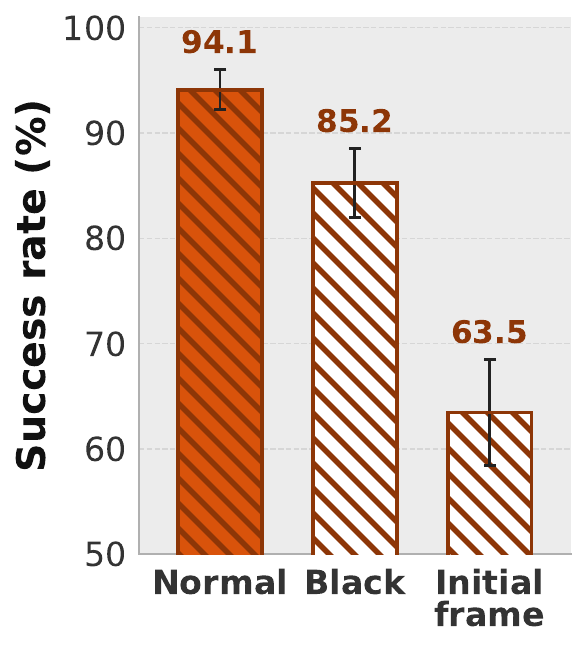}}\hspace{0.02\linewidth}%
\raisebox{0pt}[\analysispanelheight][0pt]{%
\includegraphics[height=\analysispanelheight]{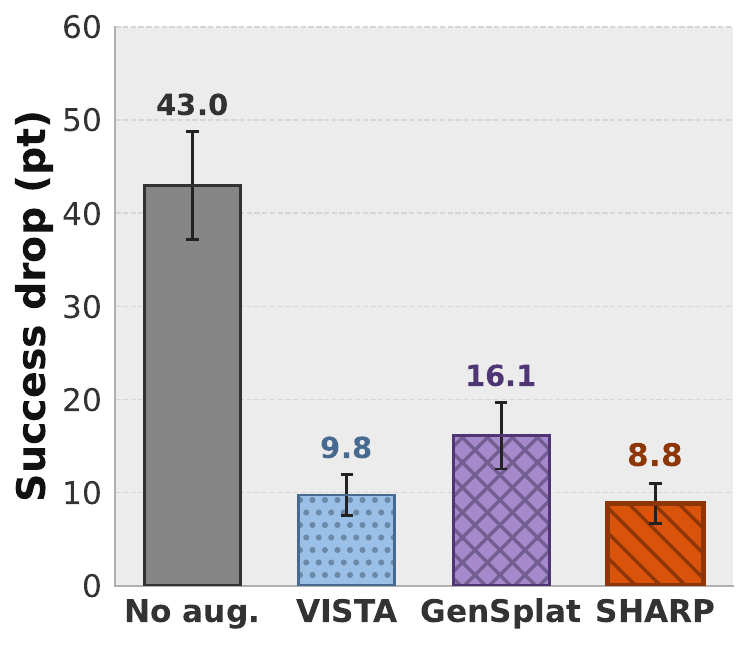}}
\captionsetup{margin=0pt,justification=raggedright,singlelinecheck=false,skip=3pt}
\caption{\textbf{(Left)} SHARP's LIBERO success with Normal, Black, or Initial frame third-person inputs.
\textbf{(Right)} Success-rate drop (pp) from third-person blackout, measured against normal inputs at $0^\circ$.}
\label{fig:inference_interventions}
\label{fig:mainblank_drop}
\end{minipage}
\vspace{-8pt}
\end{figure}

\noindent\textbf{Attention allocation across cameras.}~~
We extend the attention analysis in \hyperref[sec:motivating]{Section~\ref*{sec:motivating}} to SHARP
on RLBench and LIBERO, using identical source-view observations for all checkpoints (\hyperref[fig:attention_maps]{Figure~\ref*{fig:attention_maps}}; \textbf{Left}).
We use the wrist-image attention share defined in \hyperref[sec:motivating]{Section~\ref*{sec:motivating}} and the aggregation procedure detailed in \hyperref[app:attention_measurement]{Appendix~\ref*{app:attention_measurement}}.
Here, we report the change from Pretrained, $100(r-r_{\mathrm{pretrained}})$, in percentage points.
Like the other viewpoint-augmentation methods, SHARP increases the wrist-image attention share on both benchmarks, by 2.4 percentage points on RLBench and 7.8 percentage points on LIBERO relative to Pretrained.
In contrast, No augmentation decreases this share by 0.4 and 0.7 percentage points, respectively.
This shared pattern suggests that SHARP encourages a shift toward more wrist-grounded control.

\noindent\textbf{Comparison with a wrist-only policy.}~~
We finetune a wrist-only policy using the same pretrained checkpoint, 40 source demonstrations, and 1,000 updates, with third-person images blacked out during both training and evaluation.
This policy achieves 85.7\% mean success across the 40 tasks.
Since its inputs are unaffected by changes to the third-person camera, \hyperref[fig:wrist_only_comparison]{Figure~\ref*{fig:wrist_only_comparison}} \textbf{(Right)} shows its single evaluation as a horizontal reference.
For context, we also include a viewpoint-specific oracle, finetuned separately on simulator-rendered demonstrations from each evaluation angle and evaluated at that same angle.
SHARP achieves 88.0--93.0\% success at $\pm15^\circ$, $\pm30^\circ$, and $\pm45^\circ$, exceeding the wrist-only reference.
The advantage narrows at larger shifts.
At $-90^\circ$ and $+90^\circ$, SHARP achieves 85.8\% and 83.6\%, respectively.
The oracle also declines from 96.8\% at $0^\circ$ to 88.0\% and 87.9\% at $-90^\circ$ and $+90^\circ$, respectively, indicating that extreme viewpoints remain challenging even with target-view supervision.
SHARP's advantage over the wrist-only policy at small to moderate viewpoint shifts suggests that it benefits from third-person observations in addition to the wrist view.

\noindent\textbf{Third-person input interventions.}~~
To analyze how policies use both views, we intervene on the third-person input at inference on LIBERO at the source viewpoint, keeping each policy fixed and retaining current wrist observations.
Normal uses the current third-person image, Black replaces it with zeros, and Initial frame reuses the first policy-query image throughout the episode.
We compare all three conditions for SHARP and the Normal and Black conditions across methods.
\hyperref[fig:inference_interventions]{Figure~\ref*{fig:inference_interventions}} \textbf{(Left)} shows that replacing SHARP's Normal inputs with Black or Initial frame inputs reduces success.
These reductions suggest that SHARP uses current third-person information alongside wrist observations.
\hyperref[fig:mainblank_drop]{Figure~\ref*{fig:mainblank_drop}} \textbf{(Right)} shows a larger success-rate drop under third-person blackout for No augmentation than for VISTA, GenSplat, and SHARP.
All three retain higher blackout success (\hyperref[app:camera_input_controls]{Appendix~\ref*{app:camera_input_controls}}).
These results support our hypothesis that viewpoint augmentation can improve robustness by encouraging wrist-grounded control while preserving useful third-person information.

\section{Discussion and Limitations}
\label{sec:discussion}

SHARP, VISTA, and GenSplat show increased wrist-image attention and smaller success-rate drops under third-person blackout than No augmentation at the source viewpoint (\hyperref[sec:analysis]{Section~\ref*{sec:analysis}}).
These shared trends are consistent with greater wrist reliance, while SHARP's wrist-only comparison and input interventions suggest that third-person information remains useful.
SHARP's gains over other 2D augmentation methods in strength-matched comparisons support the value of geometric variation that roughly mimics viewpoint changes beyond perturbation magnitude alone (\hyperref[sec:ablations]{Section~\ref*{sec:ablations}}).
These findings suggest that third-person perturbations encourage wrist-grounded control, while geometric variations that roughly mimic viewpoint changes improve viewpoint robustness.
This interpretation helps explain why SHARP achieves robustness comparable to the evaluated view-synthesis methods without requiring faithful reconstruction of novel views.

On LIBERO, SHARP retains an average advantage over No augmentation under small wrist-camera tilts despite lower absolute success (\hyperref[app:wrist_shifts]{Appendix~\ref*{app:wrist_shifts}}).
Without wrist observations, SHARP falls below No augmentation, while VISTA-FT and GenSplat also show lower success than with both cameras (\hyperref[app:main_camera_only]{Appendix~\ref*{app:main_camera_only}}).
These results suggest that lightweight geometric augmentation can suffice when complementary observations retain useful task information.
Extending these insights to policies that rely solely on third-person observations remains an open challenge.

\section{Related Work}
\label{sec:related_work}
\noindent\textbf{Viewpoint robustness in visuomotor policies.}~~
Prior work incorporates camera geometry~\citep{2025_jiang_camcond} or pretrained geometric features~\citep{2025_abouzeid_geoawarevla} into policies.
Paired-view objectives encourage camera-frame action equivariance~\citep{2026_zhang_ocvlapp} or action-flow consistency~\citep{2026_huang_crossviewaction}.
Deployment-time approaches adapt visual encoders through frozen dynamics models~\citep{2023_yang_movie} or synthesize training-view observations for frozen policies~\citep{2026_heo_anycamvla,2026_park_gsvla}.
Domain updates can also be extracted from models finetuned on source- and target-domain demonstrations of the same task~\citep{2026_kang_dart}.
For combined wrist and third-person observations, an information bottleneck on the third-person representation improves generalization~\citep{2022_hsu_handcam}.
SHARP addresses viewpoint robustness through homography augmentation during VLA finetuning.
It uses demonstrations from a single third-person viewpoint with paired wrist observations and requires neither scene geometry estimation nor additional cross-view objectives.

\noindent\textbf{Data augmentation for visual policy learning.}~~
Simple image transformations improve visual reinforcement learning~\citep{2020_laskin_rad,2021_kostrikov_drq}, while expert-student training enables stronger visual perturbations~\citep{2021_fan_secant}.
Generative augmentation modifies objects and scene appearance~\citep{2023_chen_genaug,2023_yu_rosie}.
NeRF-based augmentation pairs perturbed eye-in-hand views with corrective actions~\citep{2023_zhou_spartn}.
Other approaches augment viewpoints through learned view synthesis~\citep{2024_tian_vista,2024_chen_roviaug}, 3D Gaussian rendering~\citep{2025_yang_robosplat,2026_wang_gensplat}, or depth-based rendering with diffusion-based video completion~\citep{2026_cai_robonvs}.
Under source-view evaluation, conventional 2D augmentations have been reported to often underperform a single-view baseline and fall short of multi-view training~\citep{2026_cai_robonvs}.
We show that homography augmentation of third-person images can improve unseen-view robustness in VLAs while retaining paired wrist observations and action labels.
SHARP achieves competitive viewpoint robustness at substantially lower augmentation cost than the evaluated view-synthesis methods, without requiring learned synthesis or scene reconstruction.

\section{Conclusion}
\label{sec:conclusion}

We introduced SHARP, a lightweight homography augmentation method for VLAs using both
wrist and third-person images. It augments third-person images during finetuning without
target-view demonstrations or a learned view-synthesis model.
On RLBench and LIBERO, SHARP achieves success rates competitive with the evaluated view-synthesis methods at substantially lower augmentation cost.
Its robustness gains extend across three VLA backbones on LIBERO.
SHARP also improves average success at shifted viewpoints over No augmentation in a three-task real-robot evaluation.
Augmentation comparisons and camera-use analyses suggest that third-person perturbations encourage control grounded in stable wrist observations, while geometric variations that roughly mimic viewpoint changes improve viewpoint robustness.
These results suggest that lightweight geometric augmentation can improve viewpoint robustness in VLAs when useful wrist observations remain available, even without faithfully reconstructing novel views.

\subsection*{AI use statement}

We used generative AI tools to assist with implementing methods and translating text.
We did not use these tools to develop
theoretical models or conceptual frameworks, formulate mathematical claims,
propose or refine hypotheses, design or provide feedback on research methodology
or experiments, clean or reformat datasets, support qualitative or thematic data analysis, or interpret
results. Generating synthetic datasets and developing or writing mathematical
proofs, including providing key ingredients for proofs, were not applicable to
this work.

Additionally, we used generative AI tools to create or modify scientific figures or images,
create or edit software code, draft portions of the manuscript, and improve its
readability.
The authors reviewed and tested AI-assisted code and reviewed the content of AI-assisted translations and
manuscript text.
The authors take responsibility for the final content of this work, including
all text, claims, and artifacts produced with the assistance of generative AI.

\subsection*{Ethics statement}
This study concerns robotic manipulation under visual domain shifts.
Failures in real-world deployment could cause harm to people or property,
and our results do not establish safety in such settings.
Deployment around people or in unconstrained environments would require task-specific safety
validation beyond what we report here.

\subsection*{Reproducibility statement}
\hyperref[sec:method]{Section~\ref*{sec:method}} describes SHARP, and
\hyperref[sec:setup]{Section~\ref*{sec:setup}} specifies the training and evaluation protocols.
\hyperref[app:implementation]{Appendix~\ref*{app:implementation}} provides benchmark details,
homography sampling procedures, model-specific settings, and
computational cost measurement protocols.
\hyperref[app:vista_images]{Appendix~\ref*{app:vista_images}} documents the view-synthesis baselines,
and \hyperref[app:ablation_protocols]{Appendix~\ref*{app:ablation_protocols}} describes the attention
measurements and camera-input and augmentation controls.

\bibliography{iclr2027_conference}
\bibliographystyle{iclr2027_conference}

\clearpage
\appendix
\section{Implementation and Evaluation Details}
\label{app:implementation}

\subsection{Simulation Benchmarks and Pretrained Policies}
\label{app:tasks}
\label{app:rlbench_tasks}

Our RLBench subset contains 12 tasks:
\textit{close box}, \textit{close laptop lid}, \textit{meat on grill}, \textit{open box},
\textit{push buttons}, \textit{stack wine}, \textit{take lid off saucepan},
\textit{toilet seat down}, \textit{sweep to dustpan}, \textit{close jar},
\textit{open drawer}, and \textit{slide block to target}.
The pretrained RLBench policy is obtained by finetuning the $\pi_{0.5}$ base model on
100 demonstrations per task for 30,000 steps with a global batch size of 256.
On LIBERO, we initialize $\pi_{0.5}$ from its publicly released LIBERO checkpoint.

\subsection{Homography Sampling}
\label{app:homography_sampling}

We sample a virtual-camera rotation and translation to construct the image warp in
\hyperref[eq:homography]{Equation~\ref*{eq:homography}}.
The coordinate mappings underlying cropping and resizing are special cases of homographies.

\noindent\textbf{Coordinate and sign conventions.}~~
Let $\mathbf{X}_{\mathrm{src}}$ and $\mathbf{X}_{\mathrm{dst}}$ denote the coordinates of the same
3D point in the source and destination virtual camera frames, respectively. We define
\[
\mathbf{X}_{\mathrm{dst}} = R\mathbf{X}_{\mathrm{src}} + \mathbf{t},
\]
where $R$ maps source-frame coordinates into the destination frame and $\mathbf{t}$ is
expressed in the destination frame. The destination camera center, expressed in the
source frame, is $-R^\top\mathbf{t}$.
The reference plane is defined in the source frame by $n^\top\mathbf{X}_{\mathrm{src}}=d$,
with $n=(0,0,1)^\top$ and $d=1$.
For points on this plane, the coordinate transformation becomes
$\mathbf{X}_{\mathrm{dst}}=(R+\mathbf{t}n^\top/d)\mathbf{X}_{\mathrm{src}}$,
which gives the positive sign in \hyperref[eq:homography]{Equation~\ref*{eq:homography}}.
Both virtual cameras use the same intrinsic matrix $K$, and $C_R$ applies the image-plane
centering correction described below. The resulting $H_\omega$ maps source-image coordinates
to augmented-image coordinates; image resampling uses its inverse.

\noindent\textbf{Virtual camera and rotation.}~~
The virtual camera has a $45^\circ$ field of view and its principal point at the image center,
giving focal length $f=W/[2\tan(22.5^\circ)]$ for image width $W$.
Yaw and pitch are sampled independently. Each has a magnitude uniformly drawn from
$[0^\circ,52.5^\circ]$ and an equally likely positive or negative sign.
Roll is sampled uniformly from $[-7.5^\circ,7.5^\circ]$.
We combine these rotations as $R=R_z(\mathrm{roll})R_x(\mathrm{pitch})R_y(\mathrm{yaw})$.

\noindent\textbf{Translation and scaling.}~~
We sample a direction uniformly on the unit sphere and a normalized magnitude
$\|\mathbf{t}\|/d\sim U(0,0.225)$ to form the translation vector $\mathbf{t}$,
where $U(a,b)$ denotes the uniform distribution on $[a,b]$.
Its lateral components $(t_x,t_y)$ shift the image, while its depth component $t_z$ controls scaling.
These effects therefore come from one sampled vector, rather than independent translation
and scaling parameters. Translation is measured relative to the virtual plane distance $d=1$.

\noindent\textbf{Centering and image warping.}~~
Rotation alone can move the image center. We compute this displacement using $KRK^{-1}$
and apply the image-plane correction $C_R$ to bring the center back to its original position.
This correction is computed before adding $\mathbf{t}$, so it preserves the sampled translation
and scaling. We apply the resulting homography using bilinear interpolation at $224\times224$
resolution for $\pi_{0.5}$ and $256\times256$ for OpenVLA-OFT and X-VLA.
OpenVLA-OFT then resizes the warped image to $224\times224$ as part of its input preprocessing.
Pixels sampled outside the image take the nearest boundary pixel value.

\subsection{Policy Settings for Simulation}
\label{app:policy_settings}

This subsection describes the policy settings for RLBench and LIBERO.
Real-robot policy settings are provided in \hyperref[app:real_robot_policy]{Appendix~\ref*{app:real_robot_policy}}.

\subsubsection{\texorpdfstring{$\pi_{0.5}$}{π₀.₅} Settings}
\label{app:pi05_settings}

On both RLBench and LIBERO, SHARP and VISTA use the same optimization settings, with
1,000 updates, batch size 64, and LoRA with rank and scaling parameter 32, training adapters
in the vision encoder, language backbone, and action expert while freezing the original weights.
We use AdamW as the optimizer with a constant learning rate of $10^{-4}$ and weight decay of $10^{-2}$.
The action horizon is 10, and we sample the flow timestep as
$\tau=0.999b+0.001$, $b\sim\operatorname{Beta}(1.5,1)$,
where $\operatorname{Beta}(\alpha,\beta)$ denotes the beta distribution
with shape parameters $\alpha$ and $\beta$.

\subsubsection{OpenVLA-OFT and X-VLA Settings}
\label{app:cross_model_settings}

\noindent\textbf{Models and training.}~~
We initialize OpenVLA-OFT~\citep{2025_kim_openvlaoft} from
\nolinkurl{moojink/openvla-7b-oft-finetuned-libero-spatial-object-goal-10}
and X-VLA~\citep{2026_zheng_xvla} from \nolinkurl{2toINF/X-VLA-Libero}.
Each adapted policy is trained for 1,000 updates on one source-view demonstration
per task across the 40 LIBERO tasks.
Both models use an effective batch size of 64.

OpenVLA-OFT uses rank-32 LoRA on all linear layers with zero adapter dropout,
while also training the action head and proprioceptive projector.
Its learning rate is constant at $5\times10^{-4}$.
X-VLA uses rank-8 LoRA with scaling parameter 16 on all linear layers,
while also training the soft prompt, action encoder, and action decoder.
Its learning rate warms up over 100 steps to $10^{-4}$ and then follows a cosine schedule
to $10^{-5}$. These settings are shared by SHARP, VISTA, and GenSplat within each model.

\noindent\textbf{Inputs and control.}~~
Both models receive third-person and wrist images, a task instruction, and proprioceptive state.
OpenVLA-OFT uses $224\times224$ images and predicts chunks of eight relative end-effector actions,
executing the full chunk before replanning.
X-VLA uses $256\times256$ images and absolute end-effector pose control.
Source demonstration actions are converted from relative commands to absolute controller targets.
It predicts chunks of 30 actions with 10 denoising steps and executes the full chunk before replanning.

\noindent\textbf{Evaluation.}~~
We evaluate No augmentation, SHARP, VISTA, and GenSplat policies on all four LIBERO suites
at $\pm15^\circ$, $\pm45^\circ$, and $\pm75^\circ$.
\hyperref[tab:cross_model]{Table~\ref*{tab:cross_model}} reports success averaged across suites at four of these viewpoints ($\pm45^\circ$ and $\pm75^\circ$). Its final column averages those four viewpoints.
\hyperref[tab:oft_suite_results]{Tables~\ref*{tab:oft_suite_results}} and~\hyperref[tab:xvla_suite_results]{\ref*{tab:xvla_suite_results}} provide all six viewpoints, with six-view averages.

\subsection{Computational Cost Measurement}
\label{app:cost_measurement}

We measure mean image-synthesis time and peak allocated GPU memory on the same
NVIDIA RTX PRO 6000 Blackwell Max-Q Workstation Edition GPU at batch size one.
We use 320 source frames per domain, with two repetitions per frame.
Timing excludes model loading, compilation, file I/O, training, and evaluation.
VISTA's LIBERO timing includes LPIPS scoring~\citep{2018_zhang_lpips}; the real-robot
protocol disables quality filtering. GenSplat's unused distillation teacher is
excluded from memory measurements.

For a fixed augmentation pipeline and input resolution, computational cost
is expected to be the same for simulated and real-robot images.
The two domains were measured in separate runs, so runtime variability can cause
small differences in the reported values, alongside the VISTA scoring difference noted above.

\begin{table}[htbp]
\centering
\caption{Single-image synthesis cost on simulated (LIBERO) and real-robot images.
LIBERO values correspond to \hyperref[fig:synthesis_cost]{Figure~\ref*{fig:synthesis_cost}};
real-robot values correspond to \hyperref[tab:real_robot_summary]{Table~\ref*{tab:real_robot_summary}}.
Dashes indicate that GenSplat was not evaluated on real-robot images.}
\label{tab:cost}
\small
\setlength{\tabcolsep}{7pt}
\begin{tabularx}{\linewidth}{l*{4}{>{\centering\arraybackslash}X}}
\toprule
 & \multicolumn{2}{c}{\textbf{Simulation (LIBERO)}} & \multicolumn{2}{c}{\textbf{Real robot}} \\
\cmidrule(lr){2-3}\cmidrule(lr){4-5}
\textbf{Method} & \makecell{\textbf{Time}\\\textbf{(s/image)}} & \makecell{\textbf{Peak memory}\\\textbf{(GB)}} & \makecell{\textbf{Time}\\\textbf{(s/image)}} & \makecell{\textbf{Peak memory}\\\textbf{(GB)}} \\
\midrule
GenSplat & 0.0530 & 6.220 & --- & --- \\
VISTA & 7.1411 & 5.454 & 6.357 & 5.44 \\
\midrule
\rowcolor{sky_blue!55}
\textbf{SHARP} & 0.0154 & 0.082 & 0.01339 & 0.0824 \\
\bottomrule
\end{tabularx}
\end{table}

\begingroup
\subsection{Real-Robot Experimental Setup}
\label{app:real_robot_setup}

\hyperref[fig:real_robot_setup]{Figure~\ref*{fig:real_robot_setup}} shows the robot and camera arrangement.
We use a Franka Research 3 arm with external ZED 2i cameras for the source and shifted
third-person views and a wrist-mounted ZED Mini camera for the local manipulation region.
The policy receives one third-person view together with the wrist view.

\subsubsection{Tasks and Pretrained Policy}
\label{app:real_robot_tasks}

We collect demonstrations by teleoperating the arm with a GELLO leader arm for three tasks:
\textit{put the duck in the black bowl}, \textit{put the mushroom on the white dish},
and \textit{push the sponge next to the red bowl}.
The training set contains 22 source-view demonstrations per task, for 66 demonstrations in total.
We initialize from the public DROID checkpoint of $\pi_{0.5}$ and fully finetune it
for 30,000 updates with batch size 32 to obtain the shared task-specific checkpoint.

\subsubsection{Policy Settings}
\label{app:real_robot_policy}

\noindent\textbf{Training.}~~
Starting from the same task-specific checkpoint, No augmentation, VISTA, and SHARP
use the same source-view demonstrations and 1,000 additional updates with rank-32 LoRA,
batch size 64, and a single training seed.
The comparison changes the viewpoint augmentation of third-person images while retaining
paired wrist images and action labels. No target-view demonstrations are used for training.
VISTA uses the released ZeroNVS weights without task-specific generator finetuning.
SHARP uses the homography distribution in
\hyperref[app:homography_sampling]{Appendix~\ref*{app:homography_sampling}}.

\noindent\textbf{Inputs and control.}~~
At inference, the third-person and wrist cameras each provide $1280\times720$ RGB images
(width $\times$ height). Each image is center-cropped to $720\times720$ and downsampled
to $224\times224$, matching the final policy input resolution used during training.
The policy takes these two images, joint and gripper states, and a task instruction as input.
It predicts 16-step action chunks, with each action specifying seven joint velocities
and a normalized gripper-width target. The robot is controlled at 15\,Hz.

\subsubsection{Evaluation Protocol}
\label{app:real_robot_evaluation}

\noindent\textbf{Viewpoints and trials.}~~
Source denotes the training camera viewpoint; Small viewpoint shift and Large viewpoint shift denote two
shifted third-person viewpoints. These are qualitative labels, as the physical camera
displacements were not precisely measured. The wrist-camera mounting remains unchanged.
We use 15 trials per method, task, and viewpoint, totaling 405 trials.
Each trial has a 64\,s time limit, and success is scored from the final recorded task-completion label.
\par
\endgroup

\section{View-Augmentation Baselines}
\label{app:vista_images}

\subsection{VISTA}
\label{app:vista}

\noindent\textbf{Pretrained ZeroNVS.}~~
VISTA~\citep{2024_tian_vista} uses the released ZeroNVS~\citep{2024_sargent_zeronvs}
checkpoint with no benchmark-specific finetuning.
We retain the first generated sample without acceptance filtering, retries, or source-image
fallbacks because the released generator is not adapted to the benchmark renderer.

\noindent\textbf{ZeroNVS finetuning.}~~
For LIBERO, we use the 90 LIBERO-90 tasks, excluding the 40 policy-evaluation
tasks. For RLBench, we collect data from the 94 tasks outside our 12-task
evaluation set and retain those that pass the trajectory and rendering checks.
We select 16 states per task and render each state from eight viewpoints to
construct the finetuning dataset.
The ZeroNVS generators used for image generation are finetuned for 5,000 updates
on LIBERO and 2,750 updates on RLBench.

\noindent\textbf{Image generation.}~~
Both VISTA variants use the same viewpoint sampling and image-generation settings.
For each source frame, we sample an azimuth offset uniformly from
$[-90^\circ,90^\circ]$ and generate an image with 250 DDIM steps, stochasticity parameter $\eta=1$,
and guidance scale 7.5.
The calibrated scene scales are 0.8 for LIBERO and 1.3 for RLBench. The camera
fields of view are $45^\circ$ and $40^\circ$, respectively.
For VISTA-FT, we accept the first image whose AlexNet LPIPS distance~\citep{2018_zhang_lpips}
to the source image is below 0.55, using the VISTA implementation's $[0,1]$ input convention.
If a sample is rejected, we keep the target pose fixed and change the diffusion
seed, allowing at most five attempts in total. If all five fail, we retain the
original source image. This yields one stored image per source frame, including
fallbacks, while preserving its action, wrist image, state, and instruction.

\subsection{GenSplat}
\label{app:gensplat}

\noindent\textbf{Training.}~~
We train separate GenSplatPi3 generators for LIBERO and RLBench using the same tasks outside
the policy-evaluation set as ZeroNVS. Each training sample contains two images of the same
simulator state, captured at azimuth offsets of $\pm40^\circ$ from the source camera.
Starting from pretrained Pi3~\citep{2026_wang_pi3}, the model learns to represent the scene with 3D
Gaussians that can be rendered from different viewpoints. Training encourages the
rendered images to match the two input images and uses a frozen Pi3 model to guide
the predicted geometry. We split training and validation data by trajectory state,
train for 10,000 updates, and select the checkpoint with the lowest LPIPS~\citep{2018_zhang_lpips} on
novel views of validation states.

\begin{figure}[t]
\centering
\includegraphics[width=0.95\linewidth]{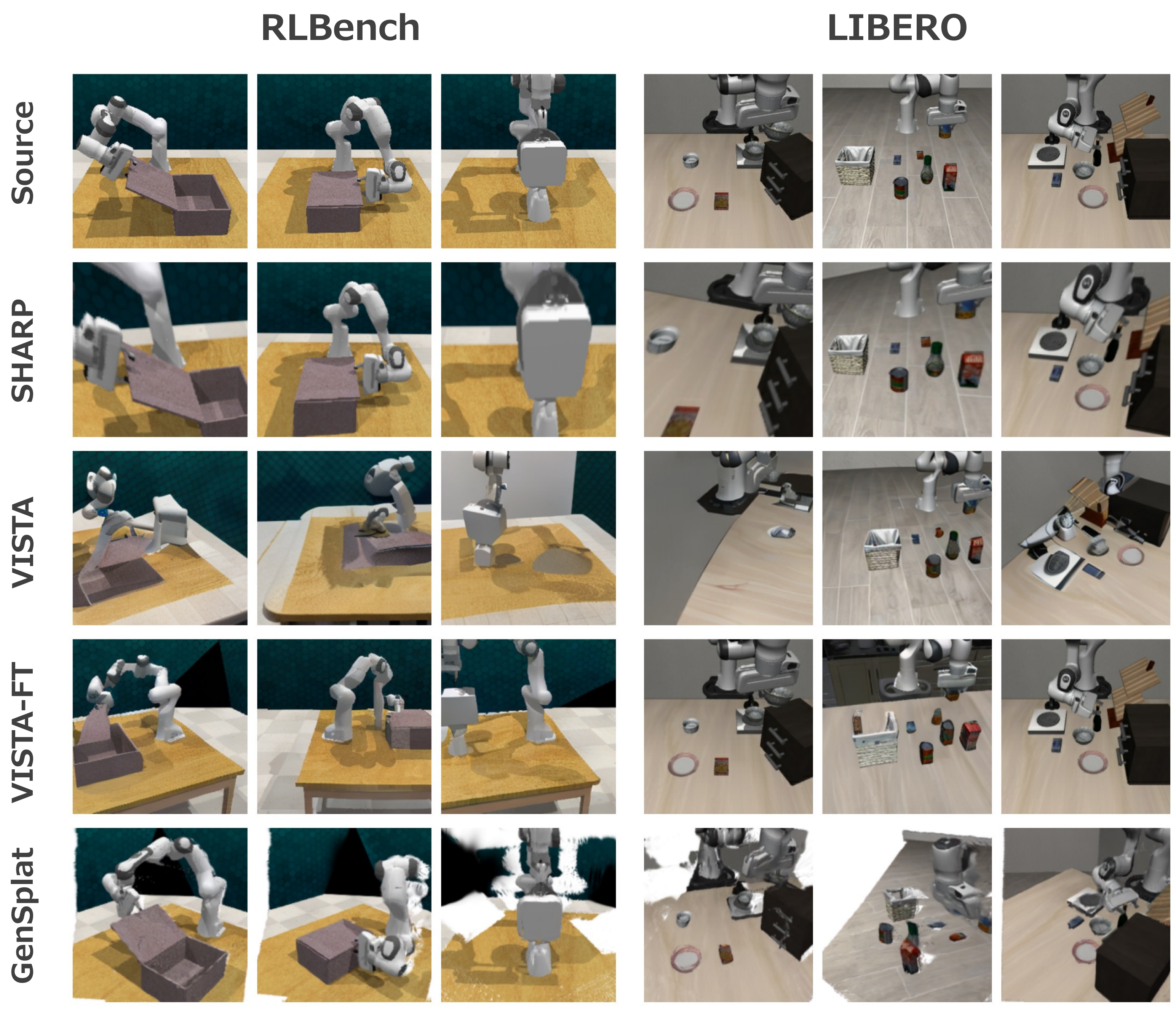}
\caption{View augmentation on three RLBench examples (left) and three LIBERO examples (right).
Each column uses a common source frame
(top), followed by outputs from SHARP, VISTA, VISTA-FT, and GenSplat.
VISTA and GenSplat produce images that partly resemble real viewpoint changes,
whereas SHARP warps the source image in 2D and does not reproduce the full 3D
appearance changes caused by moving the camera.}
\label{fig:aug_examples}
\end{figure}

\noindent\textbf{Image generation.}~~
For each policy-training frame, GenSplat reconstructs the scene in a single forward pass
from two additional views at $\pm40^\circ$, using the same input configuration as during
generator training.
Access to these simulator-rendered views of each policy-training state gives GenSplat
an advantage in available visual information over SHARP and both VISTA variants, which use only the
source-view image for augmentation.
We use the known input-camera poses to map target camera poses into the reconstructed scene's coordinate system.
For each frame, we sample an azimuth offset uniformly from $[-90^\circ,90^\circ]$ relative to the source view
and render an image from that viewpoint.
The generated image replaces the source image while preserving the action,
wrist image, state, and instruction.
\hyperref[fig:aug_examples]{Figure~\ref*{fig:aug_examples}} presents the qualitative comparison.

\section{Detailed Viewpoint Generalization Results}
\label{app:detailed_results}

\subsection{Simulation Experiments}
\label{app:simulation_results}

\subsubsection[\texorpdfstring{$\pi_{0.5}$}{π₀.₅} Results on RLBench and LIBERO]{$\pi_{0.5}$ Results on RLBench and LIBERO}
\label{app:rlbench_task_results}
\label{app:suites}

\hyperref[tab:rlbench_average_results]{Table~\ref*{tab:rlbench_average_results}} and \hyperref[tab:libero_average_results]{Table~\ref*{tab:libero_average_results}} report the full viewpoint sweeps
underlying the mean success rates in \hyperref[fig:synthesis_cost]{Figure~\ref*{fig:synthesis_cost}}.
The sweep contains 13 viewpoints from $-90^\circ$ to $90^\circ$ in $15^\circ$ increments.
The five finetuned methods in these RLBench and LIBERO angular sweeps are averaged over three training seeds.
For each seed, we average success across tasks and all 13 viewpoints, then compute the standard error (SE).
Across the five methods, these SEs range from 0.05 to 0.20 percentage points on LIBERO and from 0.65 to 2.03 on RLBench.
For SHARP, the SEs are 0.12 and 0.98 percentage points, respectively, small relative to its mean gains over No augmentation (16.4 and 11.8 percentage points).
For RLBench, \hyperref[tab:rlbench_task_results]{Table~\ref*{tab:rlbench_task_results}} reports per-task results.
For LIBERO, \hyperref[tab:libero_suite_results]{Table~\ref*{tab:libero_suite_results}} reports results
for the Spatial, Object, Goal, and Long suites, each containing ten tasks.

\begin{figure}[htbp]
\centering
\includegraphics[width=\linewidth]{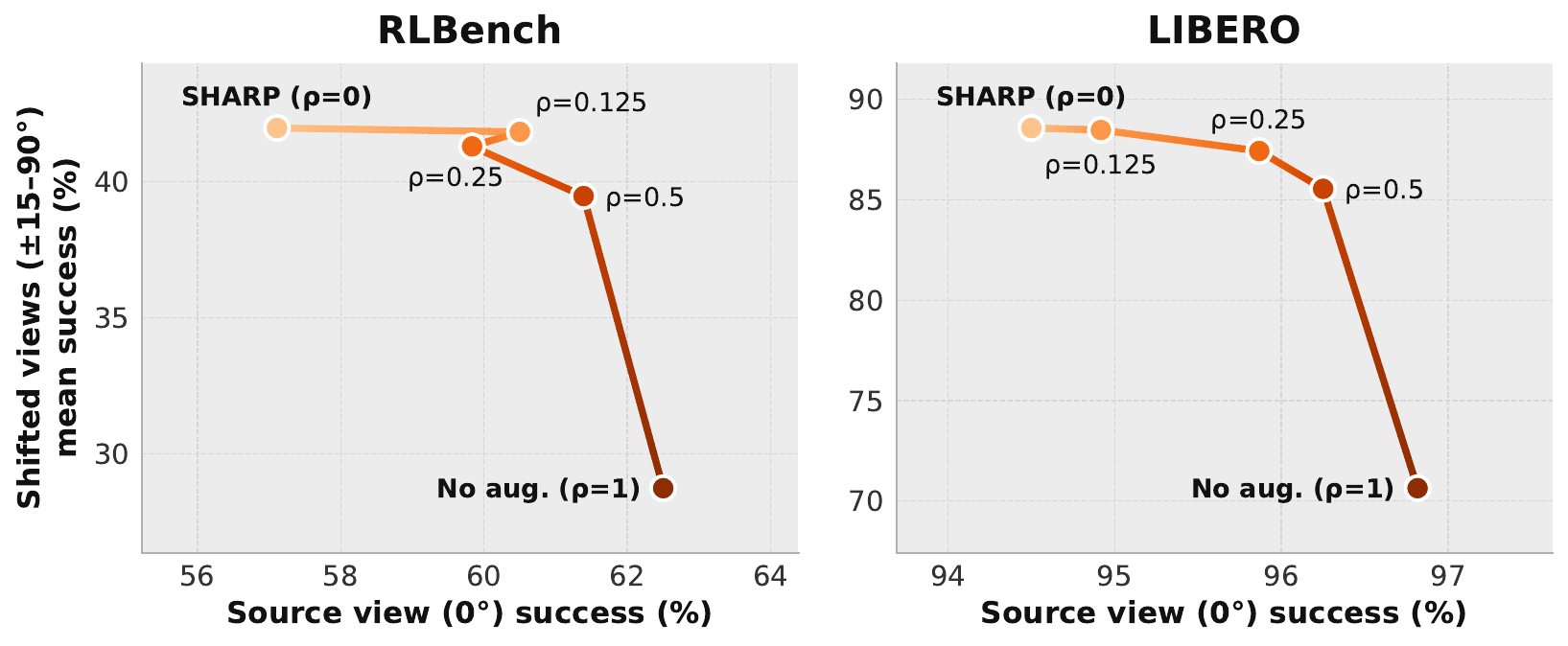}
\caption{Effect of mixing unaugmented images with SHARP-augmented images
with wrist observations on RLBench (left) and
LIBERO (right). Each point is the mean over three training seeds.
The horizontal axis shows source-view
($0^\circ$) success; the vertical axis averages the 12 shifted azimuths
($\pm15^\circ$ to $\pm90^\circ$). Points are connected in order of the fraction of unaugmented images
$\rho$, from SHARP ($\rho=0$) to No augmentation ($\rho=1$).}
\label{fig:clean_mixing}
\end{figure}

\noindent\textbf{Performance at the source viewpoint.}~~
The performance decrease at the source viewpoint ($0^\circ$) is not specific to SHARP.
VISTA, VISTA-FT, and GenSplat also underperform No augmentation on several tasks.
The three-seed task-averaged success rates are 62.5\% for No augmentation, 57.1\% for SHARP,
52.6\% for VISTA, 55.5\% for VISTA-FT, and 54.3\% for GenSplat
(\hyperref[tab:rlbench_average_results]{Table~\ref*{tab:rlbench_average_results}}).
We investigate whether mixing original source-view images with augmented images during
finetuning can recover source-view performance, following the mixing strategy used in
prior work~\citep{2023_yu_rosie,2024_chen_roviaug,2026_cai_robonvs}.
The mixing ratio $\rho$ is the fraction of training images used without homography
augmentation; the remaining fraction $1-\rho$ receives SHARP augmentation.
Thus, $\rho=0$ corresponds to SHARP and $\rho=1$ to No augmentation.
Standard image augmentation and all other training settings remain unchanged.
Figure~\ref{fig:clean_mixing} reports a sweep averaged over three training seeds
on both benchmarks.

On LIBERO, $\rho=0.25$ increases source-view success from 94.5\% to 95.9\%,
partially closing the gap to No augmentation (96.8\%), while mean success over
the 12 shifted viewpoints decreases from 88.6\% to 87.4\%.
Increasing $\rho$ to 0.5 further improves source-view success but reduces the
shifted-view average to 85.5\%.
On RLBench, source-view success also increases overall as the fraction of unaugmented images
approaches the No augmentation endpoint, although the trend is not strictly
monotonic.
At $\rho=0.125$, source-view success increases from 57.1\% to 60.5\%,
while shifted-view success changes from 42.0\% to 41.8\%.
At $\rho=0.5$, source-view success reaches 61.4\%, close to
No augmentation (62.5\%), while shifted-view success decreases to 39.5\%
but remains higher than No augmentation (28.7\%).
Although these results indicate a trade-off, they suggest that choosing an
appropriate mixing ratio can maintain source-view performance close to
No augmentation while substantially improving robustness to viewpoint shifts.

{
\scriptsize
\setlength{\tabcolsep}{2.6pt}
\renewcommand{\arraystretch}{1.02}
\begin{longtable}{@{}>{\columncolor{white}[0pt][\tabcolsep]}l|ccccccccccccc|>{\columncolor{white}[\tabcolsep][0pt]}c@{}}
\caption{Per-task success rates on RLBench (\%) over the full viewpoint sweep. Values are means across three training seeds. Columns give the third-person camera angle relative to the source view ($0^\circ$), with negative and positive angles denoting opposite azimuth directions. \textbf{Mean} equally averages all 13 viewpoints.}
\label{tab:rlbench_task_results} \\
\toprule
\textbf{Method} & $\boldsymbol{-90^\circ}$ & $\boldsymbol{-75^\circ}$ & $\boldsymbol{-60^\circ}$ & $\boldsymbol{-45^\circ}$ & $\boldsymbol{-30^\circ}$ & $\boldsymbol{-15^\circ}$ & $\boldsymbol{0^\circ}$ & $\boldsymbol{+15^\circ}$ & $\boldsymbol{+30^\circ}$ & $\boldsymbol{+45^\circ}$ & $\boldsymbol{+60^\circ}$ & $\boldsymbol{+75^\circ}$ & $\boldsymbol{+90^\circ}$ & \textbf{Mean} \\
\midrule
\endfirsthead
\multicolumn{15}{@{}l}{\scriptsize\textit{\hyperref[tab:rlbench_task_results]{Table~\ref*{tab:rlbench_task_results}} (continued)}} \\
\toprule
\textbf{Method} & $\boldsymbol{-90^\circ}$ & $\boldsymbol{-75^\circ}$ & $\boldsymbol{-60^\circ}$ & $\boldsymbol{-45^\circ}$ & $\boldsymbol{-30^\circ}$ & $\boldsymbol{-15^\circ}$ & $\boldsymbol{0^\circ}$ & $\boldsymbol{+15^\circ}$ & $\boldsymbol{+30^\circ}$ & $\boldsymbol{+45^\circ}$ & $\boldsymbol{+60^\circ}$ & $\boldsymbol{+75^\circ}$ & $\boldsymbol{+90^\circ}$ & \textbf{Mean} \\
\midrule
\endhead
\midrule
\multicolumn{15}{r@{}}{\scriptsize\textit{continued on the next page}} \\
\endfoot
\bottomrule
\endlastfoot
\multicolumn{15}{@{}l}{\textbf{Close box}} \\
\midrule
No augmentation & 34.7 & 38.0 & 40.7 & 62.0 & 68.0 & 88.7 & 88.0 & 54.0 & 32.0 & 50.0 & 48.7 & 56.0 & 51.3 & 54.8 \\
VISTA-FT & 59.3 & 58.7 & 57.3 & 48.7 & 59.3 & 74.7 & 80.0 & 73.3 & 68.0 & 60.0 & 60.7 & 68.7 & 64.7 & 64.1 \\
VISTA & 52.7 & 61.3 & 51.3 & 51.3 & 61.3 & 70.0 & 79.3 & 71.3 & 57.3 & 59.3 & 57.3 & 62.7 & 62.0 & 61.3 \\
GenSplat & 35.3 & 45.3 & 46.0 & 48.0 & 54.0 & 60.7 & 74.0 & 64.0 & 56.7 & 44.0 & 46.0 & 45.3 & 43.3 & 51.0 \\
\rowcolor{sky_blue!55}
\textbf{SHARP} & 57.3 & 71.3 & 67.3 & 70.7 & 74.0 & 90.0 & 89.3 & 68.7 & 58.7 & 62.0 & 60.7 & 64.7 & 60.7 & 68.9 \\
\midrule
\multicolumn{15}{@{}l}{\textbf{Close laptop lid}} \\
\midrule
No augmentation & 44.7 & 75.3 & 77.3 & 85.3 & 82.0 & 94.7 & 100.0 & 81.3 & 62.7 & 56.0 & 60.0 & 65.3 & 64.7 & 73.0 \\
VISTA-FT & 85.3 & 85.3 & 82.7 & 91.3 & 92.0 & 93.3 & 92.0 & 91.3 & 84.7 & 83.3 & 84.7 & 84.7 & 80.7 & 87.0 \\
VISTA & 82.0 & 83.3 & 84.0 & 88.0 & 92.0 & 90.0 & 87.3 & 89.3 & 83.3 & 82.0 & 84.7 & 82.7 & 86.7 & 85.8 \\
GenSplat & 81.3 & 82.0 & 86.7 & 90.7 & 90.7 & 89.3 & 95.3 & 94.0 & 88.0 & 80.7 & 84.0 & 82.7 & 78.0 & 86.4 \\
\rowcolor{sky_blue!55}
\textbf{SHARP} & 77.3 & 87.3 & 84.0 & 89.3 & 92.7 & 95.3 & 97.3 & 92.0 & 78.7 & 74.0 & 71.3 & 78.7 & 76.0 & 84.2 \\
\midrule
\multicolumn{15}{@{}l}{\textbf{Meat on grill}} \\
\midrule
No augmentation & 1.3 & 4.0 & 2.0 & 2.0 & 2.0 & 14.7 & 18.0 & 5.3 & 10.7 & 2.0 & 2.7 & 0.7 & 2.0 & 5.2 \\
VISTA-FT & 8.7 & 1.3 & 6.0 & 8.0 & 10.7 & 13.3 & 22.7 & 14.0 & 13.3 & 9.3 & 9.3 & 11.3 & 6.7 & 10.4 \\
VISTA & 4.0 & 8.0 & 12.0 & 9.3 & 8.7 & 16.7 & 18.0 & 10.7 & 10.0 & 8.0 & 6.7 & 9.3 & 12.7 & 10.3 \\
GenSplat & 6.7 & 4.7 & 7.3 & 7.3 & 8.7 & 11.3 & 14.0 & 7.3 & 10.7 & 7.3 & 8.0 & 8.7 & 10.7 & 8.7 \\
\rowcolor{sky_blue!55}
\textbf{SHARP} & 3.3 & 4.7 & 6.0 & 10.7 & 7.3 & 17.3 & 19.3 & 13.3 & 8.0 & 10.7 & 8.7 & 3.3 & 6.7 & 9.2 \\
\midrule
\multicolumn{15}{@{}l}{\textbf{Open box}} \\
\midrule
No augmentation & 12.7 & 4.0 & 5.3 & 10.7 & 10.0 & 14.7 & 32.0 & 19.3 & 15.3 & 14.0 & 14.7 & 18.7 & 12.0 & 14.1 \\
VISTA-FT & 19.3 & 16.0 & 19.3 & 15.3 & 24.0 & 22.7 & 38.7 & 29.3 & 23.3 & 18.7 & 13.3 & 19.3 & 12.7 & 20.9 \\
VISTA & 11.3 & 14.7 & 15.3 & 16.7 & 20.7 & 26.0 & 37.3 & 26.0 & 14.0 & 17.3 & 18.0 & 14.7 & 10.7 & 18.7 \\
GenSplat & 21.3 & 17.3 & 23.3 & 25.3 & 22.7 & 20.7 & 31.3 & 16.7 & 12.0 & 24.0 & 27.3 & 22.0 & 18.7 & 21.7 \\
\rowcolor{sky_blue!55}
\textbf{SHARP} & 16.7 & 14.0 & 18.0 & 18.0 & 12.0 & 23.3 & 30.7 & 26.7 & 13.3 & 16.7 & 21.3 & 25.3 & 24.0 & 20.0 \\
\midrule
\multicolumn{15}{@{}l}{\textbf{Push buttons}} \\
\midrule
No augmentation & 10.0 & 15.3 & 18.7 & 29.3 & 38.7 & 42.0 & 43.3 & 44.0 & 30.0 & 18.7 & 16.0 & 9.3 & 7.3 & 24.8 \\
VISTA-FT & 30.0 & 32.7 & 35.3 & 42.0 & 51.3 & 48.7 & 50.0 & 48.7 & 44.0 & 39.3 & 34.0 & 32.0 & 28.7 & 39.7 \\
VISTA & 32.7 & 40.7 & 40.7 & 46.0 & 53.3 & 48.0 & 52.0 & 49.3 & 44.0 & 37.3 & 39.3 & 36.0 & 34.0 & 42.6 \\
GenSplat & 32.7 & 40.0 & 42.0 & 46.7 & 44.7 & 51.3 & 48.0 & 42.7 & 49.3 & 41.3 & 35.3 & 37.3 & 32.0 & 41.8 \\
\rowcolor{sky_blue!55}
\textbf{SHARP} & 29.3 & 30.0 & 36.7 & 41.3 & 50.0 & 49.3 & 48.7 & 52.0 & 44.7 & 34.0 & 37.3 & 31.3 & 26.7 & 39.3 \\
\midrule
\multicolumn{15}{@{}l}{\textbf{Stack wine}} \\
\midrule
No augmentation & 2.7 & 4.0 & 3.3 & 7.3 & 7.3 & 18.7 & 67.3 & 12.7 & 12.7 & 12.7 & 5.3 & 4.0 & 4.0 & 12.5 \\
VISTA-FT & 10.7 & 9.3 & 11.3 & 12.7 & 18.0 & 34.0 & 47.3 & 28.7 & 22.7 & 22.0 & 21.3 & 16.0 & 22.7 & 21.3 \\
VISTA & 7.3 & 11.3 & 9.3 & 12.0 & 13.3 & 38.0 & 43.3 & 26.0 & 18.0 & 20.0 & 22.0 & 22.7 & 24.7 & 20.6 \\
GenSplat & 16.0 & 18.0 & 20.0 & 29.3 & 20.7 & 27.3 & 33.3 & 19.3 & 23.3 & 18.7 & 18.7 & 21.3 & 21.3 & 22.1 \\
\rowcolor{sky_blue!55}
\textbf{SHARP} & 8.7 & 14.7 & 19.3 & 17.3 & 16.7 & 33.3 & 44.7 & 6.7 & 12.0 & 11.3 & 10.0 & 11.3 & 10.7 & 16.7 \\
\midrule
\multicolumn{15}{@{}l}{\textbf{Take lid off saucepan}} \\
\midrule
No augmentation & 8.0 & 12.0 & 22.7 & 22.7 & 29.3 & 58.7 & 82.7 & 42.7 & 38.7 & 32.7 & 20.0 & 18.0 & 12.7 & 30.8 \\
VISTA-FT & 60.0 & 61.3 & 59.3 & 72.7 & 73.3 & 72.7 & 70.0 & 68.7 & 70.0 & 68.7 & 72.7 & 68.0 & 73.3 & 68.5 \\
VISTA & 57.3 & 56.7 & 63.3 & 72.7 & 76.0 & 76.7 & 69.3 & 62.0 & 66.0 & 70.0 & 64.7 & 70.0 & 70.7 & 67.3 \\
GenSplat & 67.3 & 65.3 & 71.3 & 68.7 & 70.0 & 70.7 & 78.0 & 80.0 & 76.7 & 72.7 & 70.7 & 71.3 & 66.7 & 71.5 \\
\rowcolor{sky_blue!55}
\textbf{SHARP} & 52.0 & 54.0 & 60.7 & 68.7 & 72.0 & 76.7 & 74.7 & 58.7 & 58.0 & 55.3 & 60.7 & 52.7 & 60.7 & 61.9 \\
\midrule
\multicolumn{15}{@{}l}{\textbf{Toilet seat down}} \\
\midrule
No augmentation & 62.0 & 68.7 & 65.3 & 64.0 & 66.7 & 80.7 & 82.7 & 82.0 & 76.7 & 70.0 & 64.7 & 66.7 & 56.0 & 69.7 \\
VISTA-FT & 85.3 & 85.3 & 82.7 & 82.7 & 88.0 & 85.3 & 87.3 & 84.7 & 86.0 & 83.3 & 88.0 & 80.0 & 86.0 & 85.0 \\
VISTA & 80.0 & 80.7 & 83.3 & 78.0 & 83.3 & 88.0 & 84.0 & 82.7 & 86.0 & 85.3 & 80.0 & 84.0 & 84.0 & 83.0 \\
GenSplat & 70.7 & 64.7 & 76.0 & 76.0 & 77.3 & 79.3 & 87.3 & 88.7 & 90.0 & 92.0 & 86.7 & 84.0 & 76.7 & 80.7 \\
\rowcolor{sky_blue!55}
\textbf{SHARP} & 86.7 & 85.3 & 79.3 & 76.0 & 86.7 & 84.0 & 84.0 & 81.3 & 84.0 & 87.3 & 91.3 & 86.7 & 82.7 & 84.3 \\
\midrule
\multicolumn{15}{@{}l}{\textbf{Sweep to dustpan}} \\
\midrule
No augmentation & 3.3 & 29.3 & 36.0 & 55.3 & 75.3 & 77.3 & 74.0 & 65.3 & 60.0 & 52.7 & 16.7 & 19.3 & 11.3 & 44.3 \\
VISTA-FT & 51.3 & 56.0 & 51.3 & 62.7 & 68.7 & 74.0 & 68.7 & 64.7 & 49.3 & 42.7 & 44.7 & 51.3 & 56.0 & 57.0 \\
VISTA & 55.3 & 56.0 & 54.7 & 64.7 & 68.7 & 72.7 & 64.0 & 64.7 & 52.0 & 50.7 & 52.7 & 55.3 & 53.3 & 58.8 \\
GenSplat & 66.0 & 72.7 & 78.0 & 86.0 & 79.3 & 83.3 & 91.3 & 87.3 & 78.7 & 74.0 & 64.0 & 72.0 & 63.3 & 76.6 \\
\rowcolor{sky_blue!55}
\textbf{SHARP} & 60.7 & 68.7 & 64.0 & 74.7 & 70.0 & 71.3 & 68.7 & 66.7 & 59.3 & 55.3 & 61.3 & 60.0 & 55.3 & 64.3 \\
\midrule
\multicolumn{15}{@{}l}{\textbf{Close jar}} \\
\midrule
No augmentation & 0.0 & 0.7 & 0.7 & 2.7 & 14.0 & 38.0 & 54.7 & 30.0 & 10.0 & 2.0 & 0.0 & 0.0 & 0.0 & 11.7 \\
VISTA-FT & 9.3 & 12.0 & 10.7 & 18.7 & 23.3 & 31.3 & 34.0 & 32.0 & 30.7 & 22.0 & 14.7 & 10.0 & 9.3 & 19.8 \\
VISTA & 14.7 & 16.7 & 16.0 & 18.7 & 24.0 & 29.3 & 22.7 & 24.0 & 26.0 & 22.7 & 18.0 & 12.7 & 10.7 & 19.7 \\
GenSplat & 17.3 & 20.0 & 24.7 & 23.3 & 25.3 & 32.7 & 30.0 & 29.3 & 24.0 & 26.0 & 23.3 & 16.0 & 16.7 & 23.7 \\
\rowcolor{sky_blue!55}
\textbf{SHARP} & 14.7 & 20.7 & 15.3 & 18.7 & 32.0 & 38.7 & 40.0 & 32.0 & 26.7 & 21.3 & 10.7 & 6.7 & 10.0 & 22.1 \\
\midrule
\multicolumn{15}{@{}l}{\textbf{Open drawer}} \\
\midrule
No augmentation & 6.7 & 13.3 & 24.7 & 21.3 & 32.0 & 34.7 & 33.3 & 19.3 & 15.3 & 15.3 & 9.3 & 8.7 & 3.3 & 18.3 \\
VISTA-FT & 28.7 & 37.3 & 29.3 & 39.3 & 32.7 & 34.0 & 32.7 & 26.7 & 24.7 & 16.7 & 17.3 & 13.3 & 16.7 & 26.9 \\
VISTA & 36.7 & 41.3 & 34.0 & 34.7 & 26.0 & 27.3 & 38.7 & 28.0 & 18.7 & 20.0 & 26.7 & 16.7 & 14.7 & 27.9 \\
GenSplat & 24.7 & 28.0 & 24.0 & 23.3 & 22.0 & 22.0 & 24.0 & 23.3 & 14.7 & 18.0 & 17.3 & 20.7 & 27.3 & 22.3 \\
\rowcolor{sky_blue!55}
\textbf{SHARP} & 34.7 & 39.3 & 41.3 & 36.0 & 32.7 & 29.3 & 42.0 & 39.3 & 28.0 & 29.3 & 29.3 & 27.3 & 20.7 & 33.0 \\
\midrule
\multicolumn{15}{@{}l}{\textbf{Slide block to target}} \\
\midrule
No augmentation & 0.0 & 0.0 & 0.7 & 11.3 & 17.3 & 48.7 & 74.0 & 47.3 & 13.3 & 4.7 & 0.7 & 0.0 & 0.0 & 16.8 \\
VISTA-FT & 0.7 & 2.7 & 5.3 & 13.3 & 28.0 & 33.3 & 42.7 & 38.0 & 15.3 & 4.7 & 2.7 & 0.7 & 0.7 & 14.5 \\
VISTA & 4.0 & 3.3 & 5.3 & 12.0 & 22.0 & 33.3 & 34.7 & 31.3 & 16.7 & 10.7 & 3.3 & 0.7 & 2.0 & 13.8 \\
GenSplat & 2.7 & 8.7 & 12.0 & 14.0 & 30.0 & 42.0 & 45.3 & 45.3 & 38.0 & 23.3 & 9.3 & 6.0 & 4.7 & 21.6 \\
\rowcolor{sky_blue!55}
\textbf{SHARP} & 0.0 & 0.7 & 4.0 & 8.7 & 19.3 & 38.7 & 46.0 & 38.7 & 22.7 & 2.7 & 0.0 & 0.0 & 0.0 & 13.9 \\
\end{longtable}
}

\begin{table}[!htbp]
\centering
\caption{Task-averaged success rates on RLBench (\%) over the full viewpoint sweep, reported as mean $\pm$ SE across three training seeds.}
\label{tab:rlbench_average_results}
\scriptsize
\setlength{\tabcolsep}{1pt}
\renewcommand{\arraystretch}{1.02}
\begin{tabularx}{\linewidth}{@{}>{\columncolor{white}[0pt][\tabcolsep]}l|*{13}{>{\centering\arraybackslash}X}|>{\centering\arraybackslash}>{\columncolor{white}[\tabcolsep][0pt]}X@{}}
\toprule
\textbf{Method} & $\boldsymbol{-90^\circ}$ & $\boldsymbol{-75^\circ}$ & $\boldsymbol{-60^\circ}$ & $\boldsymbol{-45^\circ}$ & $\boldsymbol{-30^\circ}$ & $\boldsymbol{-15^\circ}$ & $\boldsymbol{0^\circ}$ & $\boldsymbol{+15^\circ}$ & $\boldsymbol{+30^\circ}$ & $\boldsymbol{+45^\circ}$ & $\boldsymbol{+60^\circ}$ & $\boldsymbol{+75^\circ}$ & $\boldsymbol{+90^\circ}$ & \textbf{Mean} \\
\midrule
No augmentation & \makecell{15.5\\$\pm 0.7$} & \makecell{22.1\\$\pm 0.6$} & \makecell{24.8\\$\pm 0.6$} & \makecell{31.2\\$\pm 0.8$} & \makecell{36.9\\$\pm 1.0$} & \makecell{50.9\\$\pm 1.3$} & \makecell{62.5\\$\pm 0.4$} & \makecell{41.9\\$\pm 1.0$} & \makecell{31.4\\$\pm 1.6$} & \makecell{27.6\\$\pm 0.5$} & \makecell{21.6\\$\pm 0.6$} & \makecell{22.2\\$\pm 0.7$} & \makecell{18.7\\$\pm 0.6$} & \makecell{31.3\\$\pm 0.7$} \\
VISTA-FT & \makecell{37.4\\$\pm 0.4$} & \makecell{38.2\\$\pm 1.3$} & \makecell{37.6\\$\pm 1.1$} & \makecell{42.3\\$\pm 0.1$} & \makecell{47.4\\$\pm 1.1$} & \makecell{51.4\\$\pm 0.6$} & \makecell{55.5\\$\pm 1.1$} & \makecell{50.0\\$\pm 1.4$} & \makecell{44.3\\$\pm 2.4$} & \makecell{39.2\\$\pm 0.9$} & \makecell{38.6\\$\pm 0.6$} & \makecell{37.9\\$\pm 0.7$} & \makecell{38.2\\$\pm 0.6$} & \makecell{42.9\\$\pm 0.8$} \\
VISTA & \makecell{36.5\\$\pm 1.7$} & \makecell{39.5\\$\pm 1.2$} & \makecell{39.1\\$\pm 1.3$} & \makecell{42.0\\$\pm 1.2$} & \makecell{45.8\\$\pm 1.6$} & \makecell{51.3\\$\pm 2.0$} & \makecell{52.6\\$\pm 1.6$} & \makecell{47.1\\$\pm 1.6$} & \makecell{41.0\\$\pm 1.8$} & \makecell{40.3\\$\pm 1.3$} & \makecell{39.4\\$\pm 0.4$} & \makecell{38.9\\$\pm 1.1$} & \makecell{38.8\\$\pm 0.8$} & \makecell{42.5\\$\pm 1.1$} \\
GenSplat & \makecell{36.8\\$\pm 1.8$} & \makecell{38.9\\$\pm 1.7$} & \makecell{42.6\\$\pm 1.2$} & \makecell{44.9\\$\pm 3.0$} & \makecell{45.4\\$\pm 2.9$} & \makecell{49.2\\$\pm 2.6$} & \makecell{54.3\\$\pm 1.9$} & \makecell{49.8\\$\pm 2.4$} & \makecell{46.8\\$\pm 2.1$} & \makecell{43.5\\$\pm 1.8$} & \makecell{40.9\\$\pm 2.2$} & \makecell{40.6\\$\pm 2.1$} & \makecell{38.3\\$\pm 2.5$} & \makecell{44.0\\$\pm 2.0$} \\
\rowcolor{sky_blue!55}
\textbf{SHARP} & \makecell{36.8\\$\pm 1.6$} & \makecell{40.9\\$\pm 0.8$} & \makecell{41.3\\$\pm 2.0$} & \makecell{44.2\\$\pm 1.6$} & \makecell{47.1\\$\pm 0.8$} & \makecell{53.9\\$\pm 1.0$} & \makecell{57.1\\$\pm 2.1$} & \makecell{48.0\\$\pm 1.7$} & \makecell{41.2\\$\pm 0.8$} & \makecell{38.3\\$\pm 0.3$} & \makecell{38.6\\$\pm 0.7$} & \makecell{37.3\\$\pm 0.4$} & \makecell{36.2\\$\pm 0.3$} & \makecell{43.1\\$\pm 1.0$} \\
\bottomrule
\end{tabularx}
\end{table}

\begin{table}[htbp]
\centering
\caption{LIBERO success rates (\%) by suite, method, and viewpoint. Values are means across three training seeds. Mean averages all 13 viewpoints.}
\label{tab:libero_suite_results}
\scriptsize
\setlength{\tabcolsep}{1pt}
\renewcommand{\arraystretch}{1.15}
\begin{tabularx}{\linewidth}{@{}l|l|*{13}{>{\centering\arraybackslash}X}|>{\centering\arraybackslash}>{\columncolor{white}[\tabcolsep][0pt]}X@{}}
\toprule
\textbf{Suite} & \textbf{Method} & $\boldsymbol{-90^\circ}$ & $\boldsymbol{-75^\circ}$ & $\boldsymbol{-60^\circ}$ & $\boldsymbol{-45^\circ}$ & $\boldsymbol{-30^\circ}$ & $\boldsymbol{-15^\circ}$ & $\boldsymbol{0^\circ}$ & $\boldsymbol{+15^\circ}$ & $\boldsymbol{+30^\circ}$ & $\boldsymbol{+45^\circ}$ & $\boldsymbol{+60^\circ}$ & $\boldsymbol{+75^\circ}$ & $\boldsymbol{+90^\circ}$ & \textbf{Mean} \\
\midrule
\multirow{5}{*}{Spatial} & No augmentation & 49.5 & 60.3 & 69.0 & 79.3 & 95.2 & 97.7 & 98.4 & 99.3 & 98.1 & 91.1 & 76.4 & 55.4 & 28.0 & 76.7 \\
 & VISTA & 94.3 & 94.6 & 95.5 & 97.4 & 98.4 & 98.6 & 98.7 & 98.4 & 98.1 & 98.1 & 95.5 & 96.3 & 94.6 & 96.8 \\
 & VISTA-FT & 91.1 & 94.2 & 94.6 & 97.7 & 98.5 & 98.3 & 98.7 & 98.3 & 98.0 & 95.4 & 93.9 & 93.6 & 90.3 & 95.6 \\
 & GenSplat & 94.1 & 95.7 & 96.5 & 97.2 & 96.9 & 98.5 & 97.9 & 98.3 & 98.7 & 98.1 & 96.3 & 95.7 & 93.2 & 96.7 \\
\rowcolor{sky_blue!55}
\cellcolor{white} & \textbf{SHARP} & 95.0 & 97.7 & 98.3 & 98.6 & 98.7 & 98.9 & 98.3 & 98.7 & 97.4 & 95.9 & 94.4 & 92.3 & 92.3 & 96.7 \\
\midrule
\multirow{5}{*}{Object} & No augmentation & 64.3 & 80.4 & 91.9 & 93.7 & 98.5 & 98.3 & 98.9 & 98.1 & 97.0 & 97.1 & 92.4 & 74.3 & 33.2 & 86.0 \\
 & VISTA & 98.1 & 98.6 & 99.0 & 98.7 & 98.9 & 99.2 & 98.7 & 97.1 & 98.3 & 98.3 & 98.3 & 97.9 & 97.5 & 98.3 \\
 & VISTA-FT & 97.7 & 98.3 & 98.7 & 99.2 & 99.2 & 98.7 & 98.9 & 98.7 & 98.4 & 98.5 & 96.9 & 93.7 & 90.1 & 97.4 \\
 & GenSplat & 97.3 & 97.9 & 97.9 & 98.9 & 98.9 & 98.7 & 98.1 & 96.7 & 98.1 & 98.7 & 97.7 & 97.9 & 96.4 & 97.9 \\
\rowcolor{sky_blue!55}
\cellcolor{white} & \textbf{SHARP} & 98.9 & 98.5 & 99.1 & 98.7 & 99.2 & 98.9 & 98.4 & 98.1 & 98.5 & 98.3 & 98.5 & 97.3 & 95.7 & 98.3 \\
\midrule
\multirow{5}{*}{Goal} & No augmentation & 50.3 & 62.1 & 76.1 & 85.5 & 95.5 & 97.1 & 97.3 & 90.9 & 79.3 & 69.4 & 62.2 & 57.5 & 56.9 & 75.4 \\
 & VISTA & 88.5 & 89.3 & 89.1 & 92.7 & 93.1 & 96.0 & 94.9 & 91.2 & 89.5 & 89.9 & 89.3 & 88.1 & 84.0 & 90.4 \\
 & VISTA-FT & 81.1 & 90.6 & 91.7 & 94.1 & 95.3 & 97.6 & 96.8 & 92.9 & 85.9 & 86.1 & 87.0 & 83.5 & 76.1 & 89.1 \\
 & GenSplat & 85.4 & 91.1 & 92.6 & 94.3 & 94.9 & 96.0 & 95.4 & 93.4 & 89.8 & 90.7 & 90.7 & 88.1 & 80.7 & 91.0 \\
\rowcolor{sky_blue!55}
\cellcolor{white} & \textbf{SHARP} & 83.5 & 86.7 & 89.7 & 92.9 & 93.2 & 95.8 & 96.7 & 91.9 & 87.5 & 88.5 & 87.5 & 84.7 & 79.1 & 89.0 \\
\midrule
\multirow{5}{*}{Long} & No augmentation & 9.3 & 22.0 & 46.6 & 50.0 & 73.5 & 86.2 & 92.7 & 88.3 & 82.1 & 62.4 & 44.3 & 15.6 & 8.9 & 52.5 \\
 & VISTA & 64.1 & 67.5 & 68.7 & 69.3 & 73.5 & 79.8 & 83.4 & 78.9 & 74.8 & 69.5 & 67.6 & 66.3 & 64.5 & 71.4 \\
 & VISTA-FT & 61.1 & 64.7 & 67.0 & 67.8 & 74.9 & 83.5 & 89.1 & 84.9 & 81.9 & 74.2 & 67.6 & 61.3 & 54.9 & 71.8 \\
 & GenSplat & 61.3 & 68.5 & 71.0 & 70.3 & 77.1 & 82.3 & 86.3 & 81.7 & 79.0 & 75.2 & 74.1 & 68.7 & 63.9 & 73.8 \\
\rowcolor{sky_blue!55}
\cellcolor{white} & \textbf{SHARP} & 64.3 & 66.8 & 68.8 & 71.2 & 75.4 & 79.5 & 84.6 & 78.7 & 77.1 & 70.3 & 68.9 & 68.4 & 63.6 & 72.1 \\
\bottomrule
\end{tabularx}
\end{table}

\begin{table}[htbp]
\centering
\caption{Task-averaged success rates on LIBERO (\%) over the full viewpoint sweep, reported as mean $\pm$ SE across three training seeds.}
\label{tab:libero_average_results}
\scriptsize
\setlength{\tabcolsep}{1pt}
\renewcommand{\arraystretch}{1.15}
\begin{tabularx}{\linewidth}{@{}>{\columncolor{white}[0pt][\tabcolsep]}l|*{13}{>{\centering\arraybackslash}X}|>{\centering\arraybackslash}>{\columncolor{white}[\tabcolsep][0pt]}X@{}}
\toprule
\textbf{Method} & $\boldsymbol{-90^\circ}$ & $\boldsymbol{-75^\circ}$ & $\boldsymbol{-60^\circ}$ & $\boldsymbol{-45^\circ}$ & $\boldsymbol{-30^\circ}$ & $\boldsymbol{-15^\circ}$ & $\boldsymbol{0^\circ}$ & $\boldsymbol{+15^\circ}$ & $\boldsymbol{+30^\circ}$ & $\boldsymbol{+45^\circ}$ & $\boldsymbol{+60^\circ}$ & $\boldsymbol{+75^\circ}$ & $\boldsymbol{+90^\circ}$ & \textbf{Mean} \\
\midrule
No augmentation & \makecell{43.4\\$\pm 0.4$} & \makecell{56.2\\$\pm 0.5$} & \makecell{70.9\\$\pm 0.5$} & \makecell{77.1\\$\pm 0.3$} & \makecell{90.7\\$\pm 0.3$} & \makecell{94.9\\$\pm 0.4$} & \makecell{96.8\\$\pm 0.1$} & \makecell{94.1\\$\pm 0.4$} & \makecell{89.1\\$\pm 0.2$} & \makecell{80.0\\$\pm 0.4$} & \makecell{68.8\\$\pm 0.1$} & \makecell{50.7\\$\pm 0.4$} & \makecell{31.7\\$\pm 0.7$} & \makecell{72.7\\$\pm 0.1$} \\
VISTA & \makecell{86.3\\$\pm 0.4$} & \makecell{87.5\\$\pm 0.4$} & \makecell{88.1\\$\pm 0.3$} & \makecell{89.5\\$\pm 0.7$} & \makecell{91.0\\$\pm 0.2$} & \makecell{93.4\\$\pm 0.2$} & \makecell{93.9\\$\pm 0.4$} & \makecell{91.4\\$\pm 0.1$} & \makecell{90.1\\$\pm 0.3$} & \makecell{89.0\\$\pm 0.4$} & \makecell{87.7\\$\pm 0.1$} & \makecell{87.1\\$\pm 0.7$} & \makecell{85.1\\$\pm 0.1$} & \makecell{89.2\\$\pm 0.2$} \\
VISTA-FT & \makecell{82.8\\$\pm 0.9$} & \makecell{87.0\\$\pm 0.5$} & \makecell{88.0\\$\pm 0.4$} & \makecell{89.7\\$\pm 0.3$} & \makecell{92.0\\$\pm 0.1$} & \makecell{94.5\\$\pm 0.4$} & \makecell{95.9\\$\pm 0.5$} & \makecell{93.7\\$\pm 0.1$} & \makecell{91.0\\$\pm 0.2$} & \makecell{88.5\\$\pm 0.4$} & \makecell{86.4\\$\pm 0.5$} & \makecell{83.0\\$\pm 0.6$} & \makecell{77.9\\$\pm 0.7$} & \makecell{88.5\\$\pm 0.2$} \\
GenSplat & \makecell{84.5\\$\pm 0.3$} & \makecell{88.3\\$\pm 0.4$} & \makecell{89.5\\$\pm 0.4$} & \makecell{90.2\\$\pm 0.6$} & \makecell{91.9\\$\pm 0.1$} & \makecell{93.9\\$\pm 0.1$} & \makecell{94.4\\$\pm 0.2$} & \makecell{92.5\\$\pm 0.6$} & \makecell{91.4\\$\pm 0.1$} & \makecell{90.7\\$\pm 0.1$} & \makecell{89.7\\$\pm 0.3$} & \makecell{87.6\\$\pm 0.1$} & \makecell{83.5\\$\pm 0.2$} & \makecell{89.9\\$\pm 0.2$} \\
\rowcolor{sky_blue!55}
\textbf{SHARP} & \makecell{85.4\\$\pm 0.2$} & \makecell{87.4\\$\pm 0.2$} & \makecell{89.0\\$\pm 0.3$} & \makecell{90.3\\$\pm 0.6$} & \makecell{91.6\\$\pm 0.3$} & \makecell{93.3\\$\pm 0.3$} & \makecell{94.5\\$\pm 0.5$} & \makecell{91.9\\$\pm 0.4$} & \makecell{90.1\\$\pm 0.2$} & \makecell{88.3\\$\pm 0.3$} & \makecell{87.3\\$\pm 0.4$} & \makecell{85.7\\$\pm 0.7$} & \makecell{82.6\\$\pm 1.1$} & \makecell{89.0\\$\pm 0.1$} \\
\bottomrule
\end{tabularx}
\end{table}

\subsubsection{OpenVLA-OFT and X-VLA Results by Benchmark Suite}
\label{app:cross_model_suite_results}

\hyperref[tab:oft_suite_results]{Table~\ref*{tab:oft_suite_results}} and \hyperref[tab:xvla_suite_results]{Table~\ref*{tab:xvla_suite_results}} extend
\hyperref[tab:cross_model]{Table~\ref*{tab:cross_model}} with results by LIBERO suite at all six shifted viewpoints under the evaluation protocol in
\hyperref[app:cross_model_settings]{Appendix~\ref*{app:cross_model_settings}}.
In addition to No augmentation and SHARP, these tables include VISTA and GenSplat comparisons for both models.
Averaged across the four suites and six shifted viewpoints, SHARP achieves success rates comparable to VISTA and GenSplat on both backbones.
On OpenVLA-OFT, SHARP achieves 78.1\%, compared with 78.2\% for VISTA and 80.0\% for GenSplat.
On X-VLA, the corresponding success rates are 75.3\%, 73.4\%, and 74.1\%, respectively.

\begin{table}[htbp]
\centering
\caption{OpenVLA-OFT success rates (\%) by LIBERO suite and viewpoint.
Avg. averages the six shifted viewpoints.}
\label{tab:oft_suite_results}
\small
\setlength{\tabcolsep}{3pt}
\renewcommand{\arraystretch}{1.15}
\begin{tabularx}{\linewidth}{@{}l|l|*{6}{>{\centering\arraybackslash}X}|>{\centering\arraybackslash}>{\columncolor{white}[\tabcolsep][0pt]}X@{}}
\toprule
\textbf{Suite} & \textbf{Method} & $\boldsymbol{-75^\circ}$ & $\boldsymbol{-45^\circ}$ & $\boldsymbol{-15^\circ}$ & $\boldsymbol{+15^\circ}$ & $\boldsymbol{+45^\circ}$ & $\boldsymbol{+75^\circ}$ & \textbf{Avg.} \\
\midrule
\multirow{4}{*}{Spatial} & No augmentation & 23.0 & 55.2 & 83.8 & 94.4 & 60.4 & 32.2 & 58.2 \\
 & VISTA & 83.2 & 86.0 & 86.6 & 88.0 & 83.4 & 82.2 & 84.9 \\
 & GenSplat & 74.8 & 81.4 & 94.2 & 95.0 & 87.4 & 76.4 & 84.9 \\
\rowcolor{sky_blue!55}
\cellcolor{white} & \textbf{SHARP} & 80.4 & 81.6 & 85.8 & 86.0 & 82.4 & 80.0 & 82.7 \\
\midrule
\multirow{4}{*}{Object} & No augmentation & 55.6 & 90.2 & 99.2 & 96.0 & 86.8 & 57.4 & 80.9 \\
 & VISTA & 96.0 & 97.6 & 98.2 & 96.4 & 95.4 & 94.6 & 96.4 \\
 & GenSplat & 93.0 & 95.8 & 96.2 & 96.4 & 96.6 & 95.4 & 95.6 \\
\rowcolor{sky_blue!55}
\cellcolor{white} & \textbf{SHARP} & 93.8 & 96.6 & 96.4 & 97.4 & 95.0 & 91.8 & 95.2 \\
\midrule
\multirow{4}{*}{Goal} & No augmentation & 7.2 & 40.2 & 88.0 & 80.6 & 63.4 & 40.6 & 53.3 \\
 & VISTA & 53.8 & 64.2 & 80.4 & 78.2 & 78.8 & 72.8 & 71.4 \\
 & GenSplat & 57.8 & 73.0 & 90.4 & 90.2 & 87.4 & 69.2 & 78.0 \\
\rowcolor{sky_blue!55}
\cellcolor{white} & \textbf{SHARP} & 55.4 & 74.0 & 87.6 & 80.4 & 81.6 & 75.8 & 75.8 \\
\midrule
\multirow{4}{*}{Long} & No augmentation & 17.8 & 35.0 & 66.6 & 77.2 & 35.8 & 22.0 & 42.4 \\
 & VISTA & 48.8 & 54.8 & 70.4 & 74.2 & 62.0 & 50.2 & 60.1 \\
 & GenSplat & 45.2 & 57.4 & 76.4 & 78.0 & 67.2 & 45.4 & 61.6 \\
\rowcolor{sky_blue!55}
\cellcolor{white} & \textbf{SHARP} & 50.4 & 55.4 & 65.2 & 68.4 & 60.0 & 53.4 & 58.8 \\
\bottomrule
\end{tabularx}
\end{table}

\begin{table}[htbp]
\centering
\caption{X-VLA success rates (\%) by LIBERO suite and viewpoint.
Avg. averages the six shifted viewpoints.}
\label{tab:xvla_suite_results}
\small
\setlength{\tabcolsep}{3pt}
\renewcommand{\arraystretch}{1.15}
\begin{tabularx}{\linewidth}{@{}l|l|*{6}{>{\centering\arraybackslash}X}|>{\centering\arraybackslash}>{\columncolor{white}[\tabcolsep][0pt]}X@{}}
\toprule
\textbf{Suite} & \textbf{Method} & $\boldsymbol{-75^\circ}$ & $\boldsymbol{-45^\circ}$ & $\boldsymbol{-15^\circ}$ & $\boldsymbol{+15^\circ}$ & $\boldsymbol{+45^\circ}$ & $\boldsymbol{+75^\circ}$ & \textbf{Avg.} \\
\midrule
\multirow{4}{*}{Spatial} & No augmentation & 2.6 & 0.6 & 87.4 & 66.2 & 3.4 & 3.8 & 27.3 \\
 & VISTA & 66.4 & 83.2 & 84.8 & 80.4 & 70.4 & 63.2 & 74.7 \\
 & GenSplat & 52.6 & 82.8 & 87.4 & 76.0 & 73.8 & 60.0 & 72.1 \\
\rowcolor{sky_blue!55}
\cellcolor{white} & \textbf{SHARP} & 70.4 & 80.0 & 86.8 & 82.8 & 73.4 & 63.6 & 76.2 \\
\midrule
\multirow{4}{*}{Object} & No augmentation & 10.8 & 16.8 & 73.8 & 52.0 & 4.2 & 0.0 & 26.3 \\
 & VISTA & 79.0 & 85.0 & 84.0 & 77.0 & 79.4 & 82.2 & 81.1 \\
 & GenSplat & 72.8 & 94.0 & 90.4 & 80.6 & 89.0 & 83.6 & 85.1 \\
\rowcolor{sky_blue!55}
\cellcolor{white} & \textbf{SHARP} & 93.4 & 94.4 & 94.0 & 95.2 & 92.8 & 90.2 & 93.3 \\
\midrule
\multirow{4}{*}{Goal} & No augmentation & 4.2 & 18.0 & 92.2 & 95.2 & 16.2 & 7.8 & 38.9 \\
 & VISTA & 79.8 & 85.4 & 92.2 & 90.8 & 84.8 & 78.6 & 85.3 \\
 & GenSplat & 79.2 & 83.0 & 93.4 & 92.8 & 89.4 & 81.0 & 86.5 \\
\rowcolor{sky_blue!55}
\cellcolor{white} & \textbf{SHARP} & 76.8 & 84.6 & 91.0 & 92.6 & 89.8 & 83.2 & 86.3 \\
\midrule
\multirow{4}{*}{Long} & No augmentation & 2.4 & 13.4 & 69.0 & 72.8 & 11.0 & 5.8 & 29.1 \\
 & VISTA & 44.2 & 53.6 & 60.6 & 56.0 & 54.6 & 46.0 & 52.5 \\
 & GenSplat & 34.4 & 61.0 & 63.6 & 61.2 & 58.6 & 38.8 & 52.9 \\
\rowcolor{sky_blue!55}
\cellcolor{white} & \textbf{SHARP} & 32.6 & 42.6 & 53.8 & 51.8 & 48.4 & 41.8 & 45.2 \\
\bottomrule
\end{tabularx}
\end{table}

\Needspace{14\baselineskip}
\subsubsection{Generalization Beyond Azimuth Shifts}
\label{app:elevation_distance}

\begin{figure}[htbp]
\centering
\includegraphics[width=\linewidth]{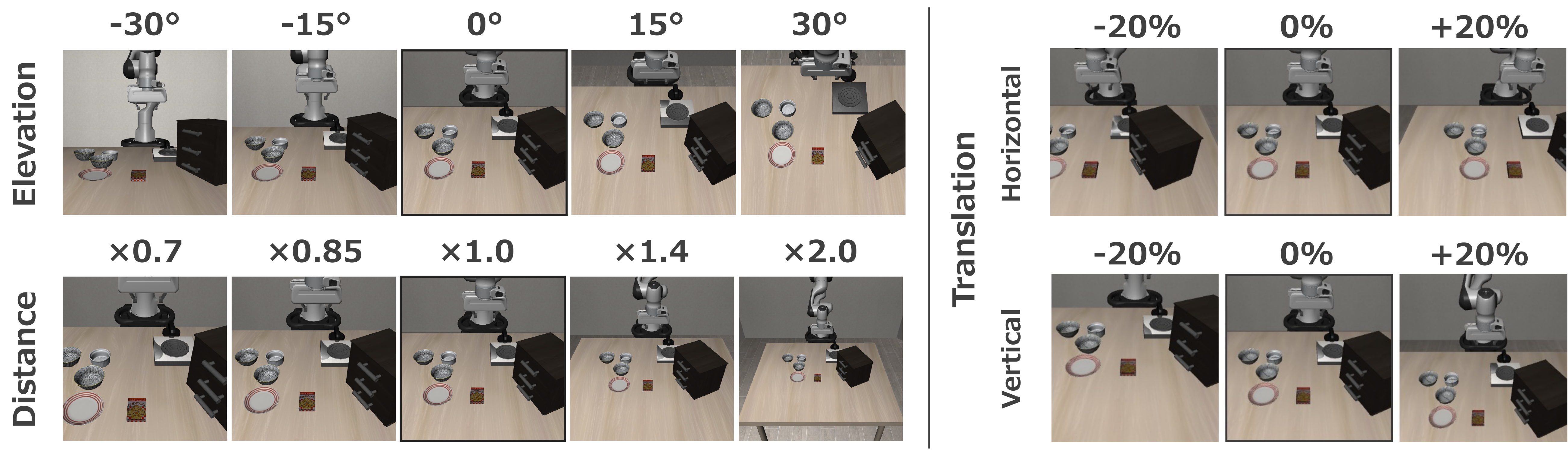}
\caption{Camera viewpoint changes on LIBERO. Left: elevation offsets (top) and
distance ratios (bottom) relative to the source view. Right: horizontal (top)
and vertical (bottom) translations with camera orientation fixed, expressed
as percentages of the source camera's distance $D$ to the reference point $P$.
}
\label{fig:elevation_distance}
\end{figure}

\begingroup
We test whether SHARP's robustness extends beyond azimuth changes through
individual changes in camera elevation, distance, and position, as well as
combined shifts in multiple viewpoint parameters.
We evaluate the existing $\pi_{0.5}$ checkpoints for SHARP, No augmentation,
VISTA, and GenSplat without further training, using 50 episodes per task and
viewpoint on all 40 LIBERO tasks.

\paragraph{Evaluation conditions.}
Starting from the source view, we change how steeply the camera looks down,
how far it is from the scene, or where it is positioned
(\hyperref[fig:elevation_distance]{Figure~\ref*{fig:elevation_distance}}).
To specify these movements, we use a fixed point $P$ that the source camera
looks at in the center of its image.\footnote{We choose $P$ as the point on
the source camera's viewing ray closest to the vertical axis through the
scene origin, the rotation axis used for the azimuth sweep.}
The source camera's distance to $P$ is denoted by $D$
($0.71$--$1.06$\,m across scenes).
\textbf{Elevation} changes the viewing angle by $\pm15^\circ$ or $\pm30^\circ$:
the camera moves higher or lower along an arc while continuing to look at
$P$ from the same distance. Positive offsets give a steeper downward view.
\textbf{Distance} moves the camera straight toward or away from $P$, to
$0.7D$, $0.85D$, $1.4D$, or $2.0D$.
\textbf{Translation} moves the camera sideways or vertically by $\pm0.2D$.
Unlike the elevation change, these translations do not turn the camera to
keep $P$ centered. The scene therefore shifts within the image, sometimes
moving task objects partly out of view.
\textbf{Combined shifts} change several camera parameters together.
We first change azimuth, then elevation and distance, and finally roll.
We test four combinations, C1--C4, with parameters in
\hyperref[tab:combined_viewpoint_parameters]{Table~\ref*{tab:combined_viewpoint_parameters}}
and example images in
\hyperref[fig:combined_viewpoints]{Figure~\ref*{fig:combined_viewpoints}}.
\endgroup

\begingroup
\begin{table}[htbp]
\centering
\begin{minipage}[t]{0.47\linewidth}
\vspace{0pt}
\centering
\includegraphics[width=\linewidth]{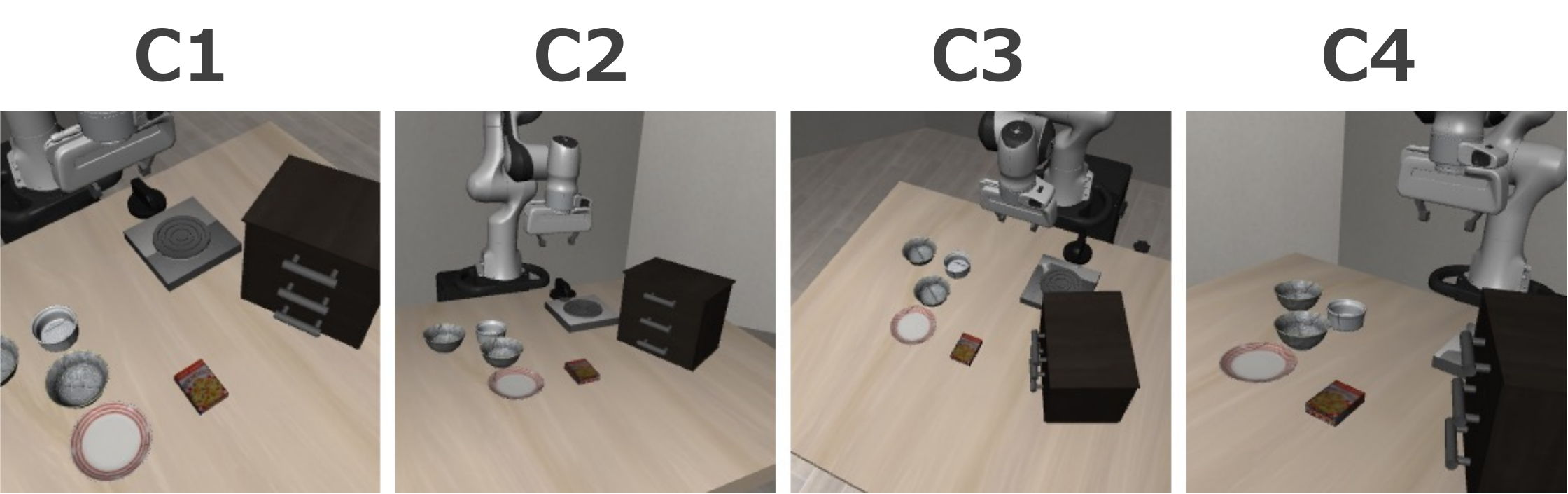}
\captionsetup{type=figure,skip=3pt}
\caption{Example third-person views for the combined shifts C1--C4.
The corresponding camera parameters are listed in
\hyperref[tab:combined_viewpoint_parameters]{Table~\ref*{tab:combined_viewpoint_parameters}}.}
\label{fig:combined_viewpoints}
\end{minipage}\hfill
\begin{minipage}[t]{0.51\linewidth}
\vspace{0pt}
\centering
\captionsetup{type=table,skip=3pt}
\caption{Camera parameters for the combined viewpoint shifts C1--C4.
Angles indicate changes relative to the source camera pose.
Distance is a ratio to the source camera's
distance $D$ to the reference point $P$. Transformations are applied in row order.}
\label{tab:combined_viewpoint_parameters}
\small
\renewcommand{\arraystretch}{1.1}
\setlength{\tabcolsep}{2pt}
\begin{tabularx}{\linewidth}{@{}l*{4}{>{\centering\arraybackslash}X}@{}}
\toprule
\textbf{Parameter} & \textbf{C1} & \textbf{C2} & \textbf{C3} & \textbf{C4} \\
\midrule
Azimuth & $+30^\circ$ & $+30^\circ$ & $-30^\circ$ & $-30^\circ$ \\
Elevation & $+15^\circ$ & $-15^\circ$ & $+15^\circ$ & $-15^\circ$ \\
Distance & $0.85$ & $1.4$ & $1.4$ & $0.85$ \\
Roll & $+5^\circ$ & $-5^\circ$ & $+5^\circ$ & $-5^\circ$ \\
\bottomrule
\end{tabularx}
\end{minipage}
\end{table}

\begin{table}[htbp]
\centering
\caption{Mean success rates (\%) across camera shift types on LIBERO.
Each column averages four shifted viewpoints over all 40 tasks; the source view
is excluded. All methods use existing checkpoints from one training seed,
with 50 episodes per task and viewpoint.}
\label{tab:viewpoint_shift_summary}
\small
\renewcommand{\arraystretch}{1.1}
\begin{tabularx}{\linewidth}{@{}>{\columncolor{white}[0pt][\tabcolsep]}l*{3}{>{\centering\arraybackslash}X}>{\centering\arraybackslash}>{\columncolor{white}[\tabcolsep][0pt]}X@{}}
\toprule
\textbf{Method} & \textbf{Elevation} & \textbf{Distance} & \textbf{Translation} & \textbf{Combined} \\
\midrule
No augmentation & 77.8 & 87.5 & 79.7 & 73.6 \\
VISTA & 87.8 & 90.1 & 88.2 & 87.4 \\
GenSplat & 88.2 & 89.5 & 85.4 & 86.7 \\
\midrule
\rowcolor{sky_blue!55}
\textbf{SHARP} & \textbf{90.5} & \textbf{92.4} & \textbf{90.7} & \textbf{89.7} \\
\bottomrule
\end{tabularx}
\end{table}

\paragraph{Results.}
\hyperref[tab:viewpoint_shift_summary]{Table~\ref*{tab:viewpoint_shift_summary}}
reports mean success over the four shifted viewpoints in each category,
excluding the source view.
SHARP improves over No augmentation in all four categories: by 12.7 percentage
points for elevation, 4.9 for distance, 11.0 for translation, and 16.1 for
combined shifts.
These results show that SHARP's gains extend beyond azimuth shifts to other
camera movements, including changes in several viewpoint parameters at once,
without further training.
Results for each viewpoint are provided in
\hyperref[tab:elevation_distance]{Table~\ref*{tab:elevation_distance}}
(elevation, distance, and translation) and
\hyperref[tab:combined_viewpoint]{Table~\ref*{tab:combined_viewpoint}}
(combined shifts).

SHARP also achieves higher mean success than VISTA and GenSplat across all
four shift categories.
For VISTA and GenSplat, we reuse the checkpoints from the main experiments,
trained with view augmentation designed for azimuth shifts; augmenting a
broader range of viewpoints could further improve their performance.
SHARP's low computational cost makes it practical to apply diverse geometric
transformations online during training.
These results suggest that such inexpensive augmentation can enable a single
policy to handle a broad range of viewpoint changes.

\begin{table}[htbp]
\centering
\caption{Success rates (\%) under individual camera viewpoint changes on LIBERO.
Distance is relative to the source camera's distance $D$ to the reference point $P$.
H and V denote horizontal and vertical translations with camera orientation fixed.
Each entry averages 40 tasks with 50 episodes per task
and one training seed.}
\label{tab:elevation_distance}
\small
\renewcommand{\arraystretch}{1.1}
\setlength{\tabcolsep}{1.5pt}
\begin{tabularx}{\linewidth}{@{}>{\columncolor{white}[0pt][\tabcolsep]}l|*{4}{>{\centering\arraybackslash}X}|*{4}{>{\centering\arraybackslash}X}|*{3}{>{\centering\arraybackslash}X}>{\centering\arraybackslash}>{\columncolor{white}[\tabcolsep][0pt]}X@{}}
\toprule
& \multicolumn{4}{c|}{\textbf{Elevation offset}} & \multicolumn{4}{c|}{\textbf{Relative distance}}
& \multicolumn{4}{c}{\textbf{Translation}} \\
\textbf{Method} & $-30^\circ$ & $-15^\circ$ & $+15^\circ$ & $+30^\circ$
& $0.7$ & $0.85$ & $1.4$ & $2.0$
& \shortstack{H\\$-0.2$} & \shortstack{H\\$+0.2$} & \shortstack{V\\$-0.2$} & \shortstack{V\\$+0.2$} \\
\midrule
No aug. & 74.0 & 89.2 & 86.0 & 62.2 & 88.6 & \textbf{95.6} & 90.1 & 75.6 & 82.1 & 84.0 & 72.0 & 80.8 \\
VISTA & 85.1 & 89.8 & 90.2 & 86.4 & 90.5 & 93.3 & 89.4 & 87.1 & 90.2 & 86.8 & 87.0 & 89.1 \\
GenSplat & 84.6 & 91.8 & 90.3 & 86.3 & 89.5 & 94.4 & 89.5 & 84.6 & 88.6 & 87.8 & 78.8 & 86.5 \\
\midrule
\rowcolor{sky_blue!55}
\textbf{SHARP} & \textbf{88.5} & \textbf{93.2} & \textbf{92.2} & \textbf{88.4}
& \textbf{93.5} & 94.5 & \textbf{92.2} & \textbf{89.5}
& \textbf{90.9} & \textbf{88.0} & \textbf{92.9} & \textbf{91.0} \\
\bottomrule
\end{tabularx}
\end{table}

\begin{table}[htbp]
\centering
\caption{Success rates (\%) under combined viewpoint shifts on LIBERO.
C1--C4 jointly vary azimuth, elevation, camera distance, and roll, using the parameters in
\hyperref[tab:combined_viewpoint_parameters]{Table~\ref*{tab:combined_viewpoint_parameters}}.
Existing checkpoints are evaluated without further training.
Success rates are averaged over 40 tasks, with 50 episodes per task and one training seed.
}
\label{tab:combined_viewpoint}
\small
\renewcommand{\arraystretch}{1.1}
\setlength{\tabcolsep}{2pt}
\begin{tabularx}{\linewidth}{@{}>{\columncolor{white}[0pt][\tabcolsep]}l*{3}{>{\centering\arraybackslash}X}>{\centering\arraybackslash}>{\columncolor{white}[\tabcolsep][0pt]}X@{}}
\toprule
\textbf{Method} & \textbf{C1} & \textbf{C2} & \textbf{C3} & \textbf{C4} \\
\midrule
No augmentation & 80.1 & 75.5 & 61.6 & 77.3 \\
VISTA & 89.0 & 85.0 & 87.9 & 87.9 \\
GenSplat & 89.4 & 85.6 & 85.3 & 86.6 \\
\midrule
\rowcolor{sky_blue!55}
\textbf{SHARP} & \textbf{90.8} & \textbf{88.7} & \textbf{89.7} & \textbf{89.7} \\
\bottomrule
\end{tabularx}
\end{table}

\endgroup

\begingroup
\Needspace{7\baselineskip}
\subsubsection{Joint Third-Person and Wrist-Camera Shifts}
\label{app:wrist_shifts}
The preceding evaluations vary only the third-person camera while keeping the wrist-camera mounting fixed.
Since our analysis suggests that SHARP benefits from stable wrist observations, we next test whether
its advantage over No augmentation persists when the wrist-camera orientation also changes.

We evaluate SHARP, No augmentation, VISTA, and GenSplat
checkpoints on all 40 LIBERO tasks with 50 episodes per task.
The third-person azimuth is $0^\circ$, $\pm45^\circ$, or $\pm75^\circ$;
the wrist camera is simultaneously rotated by $\pm10^\circ$ about its local
$x$ axis. Positive tilt increases gripper occlusion,
while negative tilt exposes more of the scene.
\hyperref[fig:wrist_shifts]{Figure~\ref*{fig:wrist_shifts}} \textbf{(Left)} illustrates the wrist-camera observations
with negative tilt, no tilt, and positive tilt.

\begin{figure}[t]
\centering
\begin{minipage}[c]{0.53\linewidth}
\centering
\includegraphics[width=\linewidth]{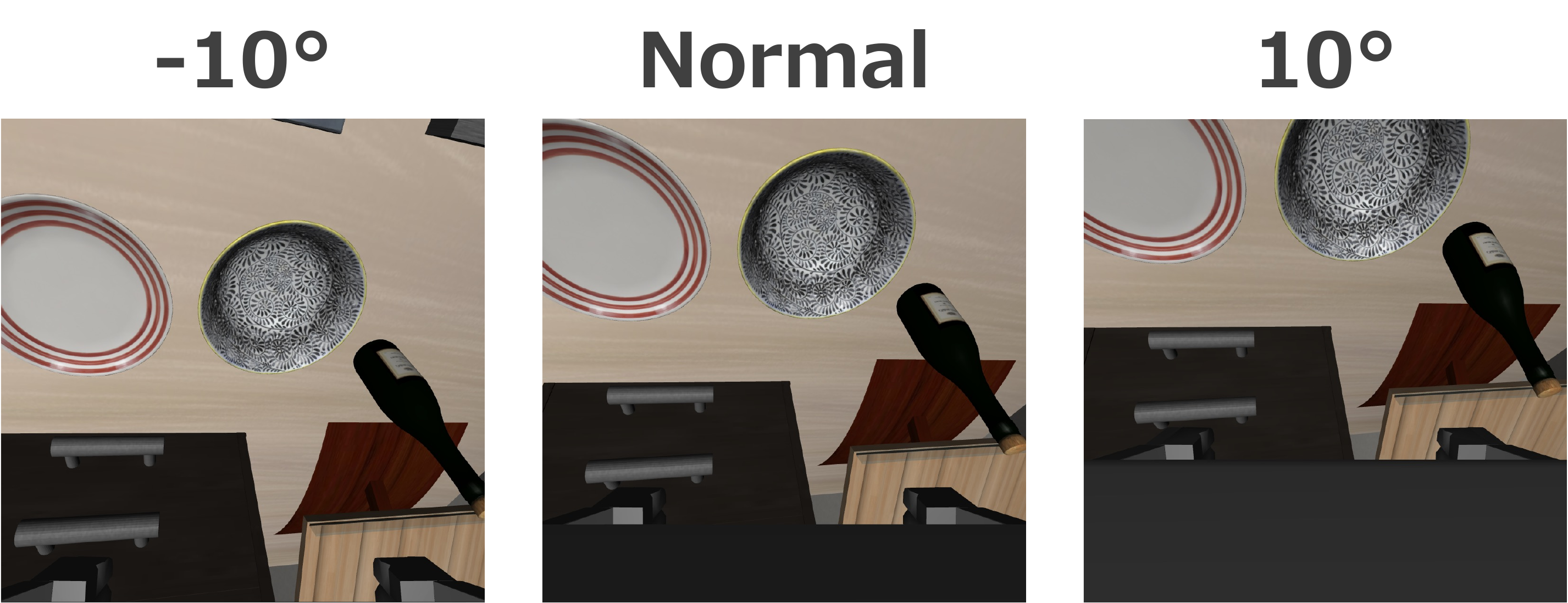}
\end{minipage}\hfill
\begin{minipage}[c]{0.45\linewidth}
\centering
\includegraphics[width=\linewidth]{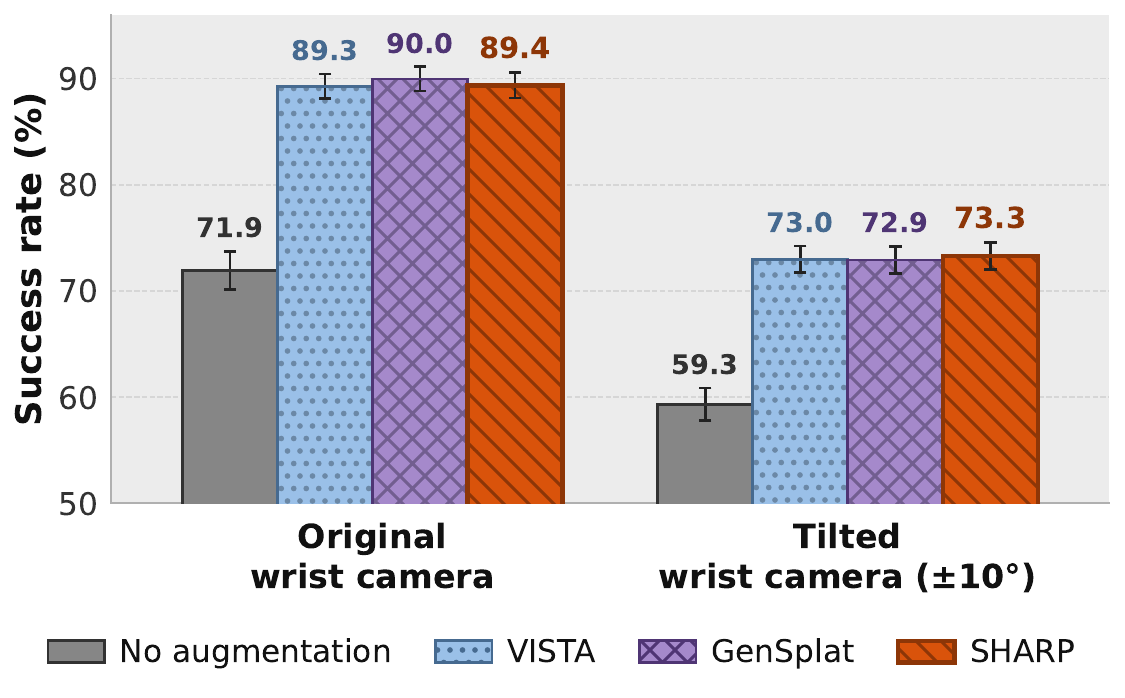}
\end{minipage}
\caption{Wrist-camera robustness on LIBERO. \textbf{(Left)} Wrist-camera observations
at $-10^\circ$, $0^\circ$, and $+10^\circ$ tilt. \textbf{(Right)} Average success with
the original and tilted wrist camera. SHARP retains higher average success
than No augmentation with a tilted wrist camera.}
\label{fig:wrist_shifts}
\end{figure}

\hyperref[fig:wrist_shifts]{Figure~\ref*{fig:wrist_shifts}} \textbf{(Right)} compares success with the original and tilted wrist camera.
Success averages 40 tasks and the five third-person azimuths.
Error bars combine task-level SEs over the averaged conditions, using one
training seed.
Tilting the wrist camera reduces average success for all methods.
Nevertheless, SHARP achieves 73.3\% mean success with wrist tilt, compared
with 59.3\% for No augmentation, retaining an advantage of 14.0 percentage
points. Its performance is also comparable to VISTA (73.0\%) and GenSplat
(72.9\%). Thus, SHARP retains its average advantage over No augmentation
when the third-person viewpoint and wrist-camera orientation change together.
\endgroup

\begingroup
\subsection{Real-Robot Experiments}
\label{app:real_robot_results}

\hyperref[tab:real_robot_per_task]{Table~\ref*{tab:real_robot_per_task}} breaks down the
real-robot comparison by task and viewpoint, using the setup in
\hyperref[app:real_robot_setup]{Appendix~\ref*{app:real_robot_setup}}.
The gains vary across tasks.
Across the two shifted viewpoints, SHARP achieves 24/30 successes on
\textit{put the mushroom on the white dish} and 25/30 on
\textit{push the sponge next to the red bowl}, compared with 20/30 and 13/30 for No augmentation.
On \textit{put the duck in the black bowl}, SHARP obtains 15/30,
below No augmentation (20/30) and VISTA (17/30).
Relative to VISTA, SHARP has a higher shifted-view success count on
\textit{put the mushroom on the white dish} but lower counts on the other two tasks.
Pooling all three viewpoints, including Source, SHARP and VISTA both achieve 99/135
successes (73.3\%), compared with 80/135 (59.3\%) for No augmentation.
At Source, SHARP achieves 35/45 successes, compared with 27/45 for No augmentation
and 37/45 for VISTA.

\begin{table}[htbp]
\centering
\caption{Real-robot task success by task and viewpoint (successful trials / total trials).}
\label{tab:real_robot_per_task}
\small
\setlength{\tabcolsep}{8pt}
\begin{tabularx}{\linewidth}{l|l|*{3}{>{\centering\arraybackslash}X}}
\toprule
Task & Method & Source & Small shift & Large shift \\
\midrule
\multirow{3}{*}{\makecell[l]{Put the duck\\in the black bowl}}
 & No augmentation & 9/15 & 9/15 & 11/15 \\
 & VISTA & 9/15 & 8/15 & 9/15 \\
 & \cellcolor{sky_blue!55}\textbf{SHARP} & \cellcolor{sky_blue!55}11/15 & \cellcolor{sky_blue!55}7/15 & \cellcolor{sky_blue!55}8/15 \\
\midrule
\multirow{3}{*}{\makecell[l]{Put the mushroom\\on the white dish}}
 & No augmentation & 9/15 & 10/15 & 10/15 \\
 & VISTA & 15/15 & 8/15 & 11/15 \\
 & \cellcolor{sky_blue!55}\textbf{SHARP} & \cellcolor{sky_blue!55}12/15 & \cellcolor{sky_blue!55}10/15 & \cellcolor{sky_blue!55}14/15 \\
\midrule
\multirow{3}{*}{\makecell[l]{Push the sponge\\next to the red bowl}}
 & No augmentation & 9/15 & 9/15 & 4/15 \\
 & VISTA & 13/15 & 12/15 & 14/15 \\
 & \cellcolor{sky_blue!55}\textbf{SHARP} & \cellcolor{sky_blue!55}12/15 & \cellcolor{sky_blue!55}14/15 & \cellcolor{sky_blue!55}11/15 \\
\bottomrule
\end{tabularx}
\end{table}
\par
\endgroup

\section{Additional Ablation Experiments}
\label{app:additional_ablations}

\subsection{Benefit of Online Augmentation}
\label{app:fixed_homography}

SHARP's low image-synthesis cost (\hyperref[tab:cost]{Table~\ref*{tab:cost}}) makes online augmentation
practical, allowing it to sample a fresh homography whenever a frame is drawn during training.
In comparison, our VISTA and GenSplat pipelines precompute augmented images and reuse
them throughout finetuning. We examine how SHARP performs when its number of stored
augmented images is matched to these baselines, and whether its low cost contributes
to performance by enabling fresh augmentations throughout training.

We compare online SHARP with a fixed-image variant, denoted \textbf{SHARP (fixed)}, which stores one homography-augmented
third-person image per source frame and reuses it throughout finetuning.
This matches the number of stored augmented images per frame used by VISTA and GenSplat.
For each frame, we independently sample one transformation from the same distribution
as online SHARP (\hyperref[app:homography_sampling]{Appendix~\ref*{app:homography_sampling}}).
Both conditions use the main comparison's source demonstrations, checkpoints, and
$\pi_{0.5}$ training settings (\hyperref[app:pi05_settings]{Appendix~\ref*{app:pi05_settings}}), with all other inputs and labels retained.
Evaluation follows the full sweep in \hyperref[app:detailed_results]{Appendix~\ref*{app:detailed_results}}.
Percentage-point differences are computed before rounding.

\noindent\textbf{Results.}~~
In \hyperref[tab:fixed_homography]{Table~\ref*{tab:fixed_homography}}, SHARP (fixed) still outperforms No augmentation
in mean success on both RLBench (40.6\% versus 32.5\%) and LIBERO (86.7\% versus 72.7\%).
However, it falls below online SHARP (44.0\% and 89.3\%, respectively),
with gaps of 3.3 and 2.6 percentage points.
On LIBERO, the gap increases to 6.1 percentage points at $-90^\circ$ and 5.7 percentage points at $+90^\circ$.
With this matched number of stored augmented images, SHARP (fixed) also falls below
VISTA on both RLBench (40.6\% versus 44.0\%) and LIBERO (86.7\% versus 89.2\%),
and below GenSplat on LIBERO (89.5\%).

These results highlight low augmentation cost as a key strength of SHARP.
This low cost makes it practical to generate a fresh geometric transformation each time a
source frame is sampled, exposing the policy to more diverse augmented observations
throughout training while retaining the original action labels.
The improvement over SHARP (fixed) suggests that this online diversity contributes
to SHARP's competitive performance relative to learned view synthesis.
Thus, SHARP's efficiency provides both a computational advantage and a practical
means of improving policy performance through online augmentation.

\begin{table}[htbp]
\centering
\caption{No augmentation, one fixed homography image per source frame, and online resampling with $\pi_{0.5}$ (success rate in \%). Each condition uses one training seed. Mean denotes the average over all 13 viewpoints.}
\label{tab:fixed_homography}
\scriptsize
\setlength{\tabcolsep}{1pt}
\renewcommand{\arraystretch}{1.15}
\begin{tabularx}{\linewidth}{@{}>{\columncolor{white}[0pt][\tabcolsep]}l|*{13}{>{\centering\arraybackslash}X}|>{\centering\arraybackslash}>{\columncolor{white}[\tabcolsep][0pt]}X@{}}
\toprule
\textbf{Method} & $\boldsymbol{-90^\circ}$ & $\boldsymbol{-75^\circ}$ & $\boldsymbol{-60^\circ}$ & $\boldsymbol{-45^\circ}$ & $\boldsymbol{-30^\circ}$ & $\boldsymbol{-15^\circ}$ & $\boldsymbol{0^\circ}$ & $\boldsymbol{+15^\circ}$ & $\boldsymbol{+30^\circ}$ & $\boldsymbol{+45^\circ}$ & $\boldsymbol{+60^\circ}$ & $\boldsymbol{+75^\circ}$ & $\boldsymbol{+90^\circ}$ & \textbf{Mean} \\
\midrule
\multicolumn{15}{c}{\textbf{RLBench}} \\
\midrule
No augmentation & 16.5 & 23.2 & 26.0 & 32.5 & 38.2 & 53.5 & 63.2 & 42.3 & 34.7 & 28.2 & 22.5 & 23.2 & 19.2 & 32.5 \\
SHARP (fixed) & 35.7 & 38.8 & 40.2 & 43.0 & 48.8 & 52.7 & 54.3 & 43.0 & 38.7 & 33.5 & 33.8 & 33.8 & 32.0 & 40.6 \\
\rowcolor{sky_blue!55}
SHARP (online) & 38.7 & 41.2 & 43.8 & 44.8 & 47.7 & 55.5 & 59.8 & 49.5 & 41.7 & 38.5 & 38.2 & 36.7 & 35.8 & 44.0 \\
\midrule
\multicolumn{15}{c}{\textbf{LIBERO}} \\
\midrule
No augmentation & 44.0 & 55.2 & 70.0 & 76.8 & 91.0 & 95.0 & 97.0 & 93.9 & 89.4 & 79.4 & 68.9 & 51.4 & 33.2 & 72.7 \\
SHARP (fixed) & 79.7 & 83.5 & 86.6 & 88.6 & 90.3 & 92.8 & 94.0 & 92.0 & 89.4 & 85.6 & 84.7 & 81.6 & 77.9 & 86.7 \\
\rowcolor{sky_blue!55}
SHARP (online) & 85.8 & 87.0 & 88.4 & 91.0 & 91.7 & 93.0 & 94.1 & 92.8 & 90.5 & 88.0 & 87.8 & 86.9 & 83.6 & 89.3 \\
\bottomrule
\end{tabularx}
\end{table}

\begingroup
\subsection{Homography Components}
\label{app:homography_components}

\hyperref[tab:homography_components]{Table~\ref*{tab:homography_components}} provides the per-angle
success rates underlying \hyperref[fig:homography_components]{Figure~\ref*{fig:homography_components}},
using three training seeds for each condition.
Translation removal sets $t_x=t_y=0$, and scaling removal sets $t_z=0$.
At each angle, we average success over 40 LIBERO tasks before computing the
mean and standard error across seeds. For the figure, we subtract full SHARP
within each seed, average the two signed angles of each magnitude, and then
compute the mean and standard error across seeds.
Removing pitch or yaw causes the largest mean performance drops at large viewpoint
shifts, followed by translation. Removing roll or scaling changes the signed-angle-pair
mean by at most 0.9 percentage points.
At $\pm15^\circ$, removing translation, pitch, or yaw instead raises mean success
slightly, by 0.7--0.9 percentage points.

\begin{table}[!htbp]
\centering
\caption{Homography component ablation across the LIBERO angular sweep.
Task-averaged success rates (\%) are reported as mean $\pm$ SE across three training seeds.
Full uses all components;
each ablated variant removes the named component while retaining all others.
Mean averages all 12 shifted angles within each seed before aggregation.}
\label{tab:homography_components}
\scriptsize
\setlength{\tabcolsep}{1pt}
\renewcommand{\arraystretch}{1.15}
\begin{tabularx}{\linewidth}{@{}>{\columncolor{white}[0pt][\tabcolsep]}l|*{12}{>{\centering\arraybackslash\leavevmode}X}|>{\centering\arraybackslash\leavevmode}>{\columncolor{white}[\tabcolsep][0pt]}X@{}}
\toprule
\textbf{Method} & $\boldsymbol{-90^\circ}$ & $\boldsymbol{-75^\circ}$ & $\boldsymbol{-60^\circ}$ & $\boldsymbol{-45^\circ}$ & $\boldsymbol{-30^\circ}$ & $\boldsymbol{-15^\circ}$ & $\boldsymbol{+15^\circ}$ & $\boldsymbol{+30^\circ}$ & $\boldsymbol{+45^\circ}$ & $\boldsymbol{+60^\circ}$ & $\boldsymbol{+75^\circ}$ & $\boldsymbol{+90^\circ}$ & \textbf{Mean} \\
\midrule
\textbf{SHARP} (w/o translation) & \makecell{80.8\\$\pm 0.2$} & \makecell{85.8\\$\pm 0.3$} & \makecell{88.7\\$\pm 0.1$} & \makecell{89.6\\$\pm 0.2$} & \makecell{92.4\\$\pm 0.4$} & \makecell{94.2\\$\pm 0.2$} & \makecell{92.9\\$\pm 0.4$} & \makecell{90.8\\$\pm 0.3$} & \makecell{88.2\\$\pm 0.2$} & \makecell{86.0\\$\pm 0.2$} & \makecell{82.8\\$\pm 0.2$} & \makecell{78.7\\$\pm 0.4$} & \makecell{87.6\\$\pm 0.1$} \\
\textbf{SHARP} (w/o scaling) & \makecell{84.8\\$\pm 0.5$} & \makecell{87.0\\$\pm 0.3$} & \makecell{88.4\\$\pm 0.2$} & \makecell{89.7\\$\pm 0.5$} & \makecell{91.3\\$\pm 0.5$} & \makecell{93.2\\$\pm 0.2$} & \makecell{92.4\\$\pm 0.4$} & \makecell{90.2\\$\pm 0.2$} & \makecell{88.0\\$\pm 0.7$} & \makecell{86.1\\$\pm 0.7$} & \makecell{85.1\\$\pm 0.2$} & \makecell{82.1\\$\pm 0.6$} & \makecell{88.2\\$\pm 0.3$} \\
\textbf{SHARP} (w/o roll) & \makecell{84.5\\$\pm 0.3$} & \makecell{87.1\\$\pm 0.7$} & \makecell{88.8\\$\pm 0.4$} & \makecell{89.8\\$\pm 0.3$} & \makecell{91.5\\$\pm 0.2$} & \makecell{93.1\\$\pm 0.4$} & \makecell{92.2\\$\pm 0.2$} & \makecell{90.4\\$\pm 0.4$} & \makecell{88.3\\$\pm 0.0$} & \makecell{86.7\\$\pm 0.4$} & \makecell{85.8\\$\pm 0.2$} & \makecell{82.4\\$\pm 0.2$} & \makecell{88.4\\$\pm 0.2$} \\
\textbf{SHARP} (w/o pitch) & \makecell{79.8\\$\pm 0.4$} & \makecell{84.3\\$\pm 0.8$} & \makecell{87.6\\$\pm 0.5$} & \makecell{89.4\\$\pm 0.3$} & \makecell{92.0\\$\pm 0.0$} & \makecell{94.6\\$\pm 0.2$} & \makecell{92.1\\$\pm 0.2$} & \makecell{90.5\\$\pm 0.2$} & \makecell{86.1\\$\pm 0.4$} & \makecell{83.5\\$\pm 0.3$} & \makecell{78.3\\$\pm 0.4$} & \makecell{72.5\\$\pm 0.8$} & \makecell{85.9\\$\pm 0.2$} \\
\textbf{SHARP} (w/o yaw) & \makecell{78.3\\$\pm 0.9$} & \makecell{83.5\\$\pm 0.9$} & \makecell{86.8\\$\pm 0.4$} & \makecell{89.7\\$\pm 0.3$} & \makecell{91.9\\$\pm 0.3$} & \makecell{93.9\\$\pm 0.1$} & \makecell{92.6\\$\pm 0.1$} & \makecell{90.2\\$\pm 0.1$} & \makecell{86.8\\$\pm 0.4$} & \makecell{84.0\\$\pm 1.1$} & \makecell{80.5\\$\pm 0.9$} & \makecell{74.5\\$\pm 0.7$} & \makecell{86.0\\$\pm 0.4$} \\
\midrule
\rowcolor{sky_blue!55}
\textbf{SHARP} (full) & \makecell{85.4\\$\pm 0.2$} & \makecell{87.4\\$\pm 0.2$} & \makecell{89.0\\$\pm 0.3$} & \makecell{90.3\\$\pm 0.6$} & \makecell{91.6\\$\pm 0.3$} & \makecell{93.3\\$\pm 0.3$} & \makecell{91.9\\$\pm 0.4$} & \makecell{90.1\\$\pm 0.2$} & \makecell{88.3\\$\pm 0.3$} & \makecell{87.3\\$\pm 0.4$} & \makecell{85.7\\$\pm 0.7$} & \makecell{82.6\\$\pm 1.1$} & \makecell{88.6\\$\pm 0.2$} \\
\bottomrule
\end{tabularx}
\end{table}
\endgroup

\subsection{Warp Strength}
\label{app:warp_strength}

\begin{wrapfigure}{r}{0.40\textwidth}
\centering
\includegraphics[width=\linewidth]{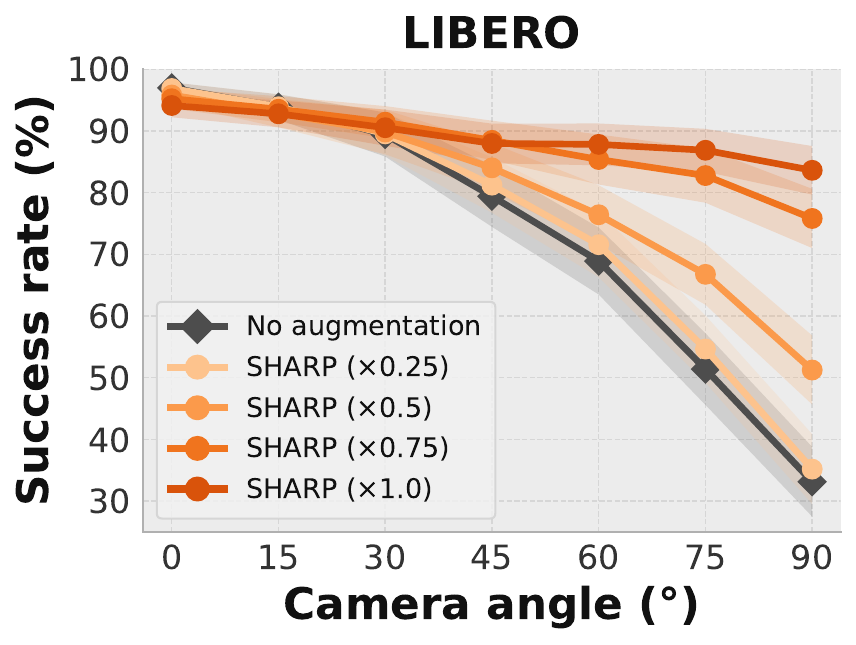}
\caption{Warp-strength ablation on LIBERO.
Increasing the overall homography strength improves success rates particularly
at large viewpoint shifts.}
\label{fig:warp_strength_sweep_appendix}
\end{wrapfigure}

The strength ablation in the main text (\hyperref[fig:homography_component_strength]{Figure~\ref*{fig:homography_component_strength}})
varies the maximum magnitude of one homography component at a time while keeping the
other components at their default settings. In this section, we complement that analysis by
varying the overall warp strength. We jointly multiply the sampling ranges for
virtual-camera rotation and translation by the same factor $s\in\{0.25,0.5,0.75,1\}$.
Here, $s=1$ is the full SHARP augmentation in
\hyperref[app:homography_sampling]{Appendix~\ref*{app:homography_sampling}}, while $s=0.5$, for example, halves these ranges
and produces milder warps. All other training settings follow
\hyperref[app:pi05_settings]{Appendix~\ref*{app:pi05_settings}}. We evaluate each policy on LIBERO at
$0^\circ$ to $90^\circ$ in $15^\circ$ steps.
No augmentation denotes source-view finetuning without added viewpoint augmentation.

\begin{figure}[htbp]
\centering
\includegraphics[width=\linewidth]{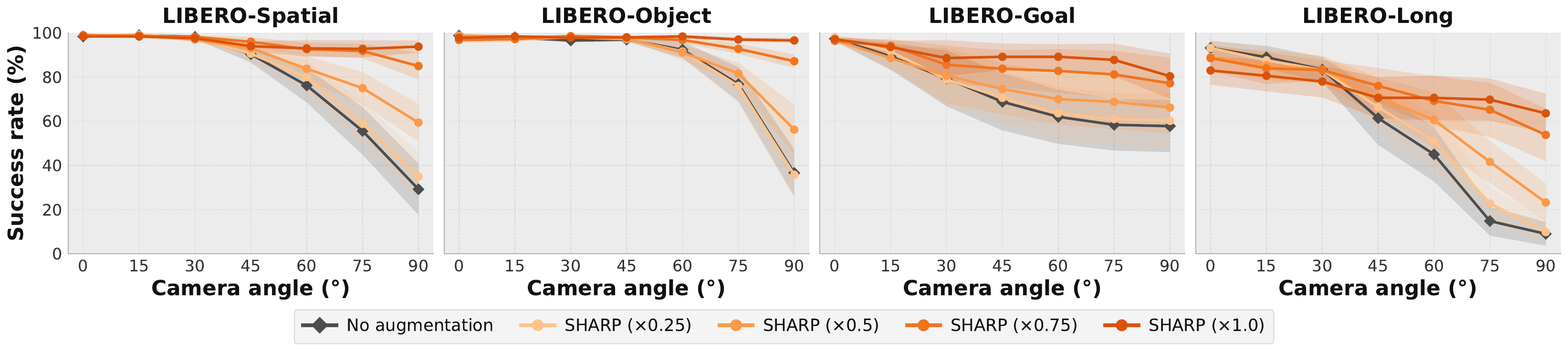}
\caption{Warp-strength ablation by LIBERO suite. Each panel reports the
mean over ten tasks at each angle for No augmentation and SHARP with
$s\in\{0.25,0.5,0.75,1\}$.}
\label{fig:warp_strength_bysuite}
\end{figure}

\noindent\textbf{Results.}~~
\hyperref[fig:warp_strength_sweep_appendix]{Figure~\ref*{fig:warp_strength_sweep_appendix}} reports the average across all tasks,
and \hyperref[fig:warp_strength_bysuite]{Figure~\ref*{fig:warp_strength_bysuite}} separates the four suites.
Consistent with the component-wise ablation in the main text, stronger augmentation
is especially beneficial at large viewpoint shifts.
At $90^\circ$, success rises from 35.2\% with $s=0.25$ to 83.6\% with $s=1$.
This improvement with each increase in strength holds in all four suites,
with Long remaining the most challenging. Stronger warps do not uniformly improve
performance near the source view. Their main benefit is robustness to larger shifts.

\subsection{Third-Person-Camera-Only Comparison}
\label{app:main_camera_only}

\begin{figure}[t]
\centering
\begin{minipage}[t]{0.48\linewidth}
\vspace{0pt}
\centering
\includegraphics[width=\linewidth]{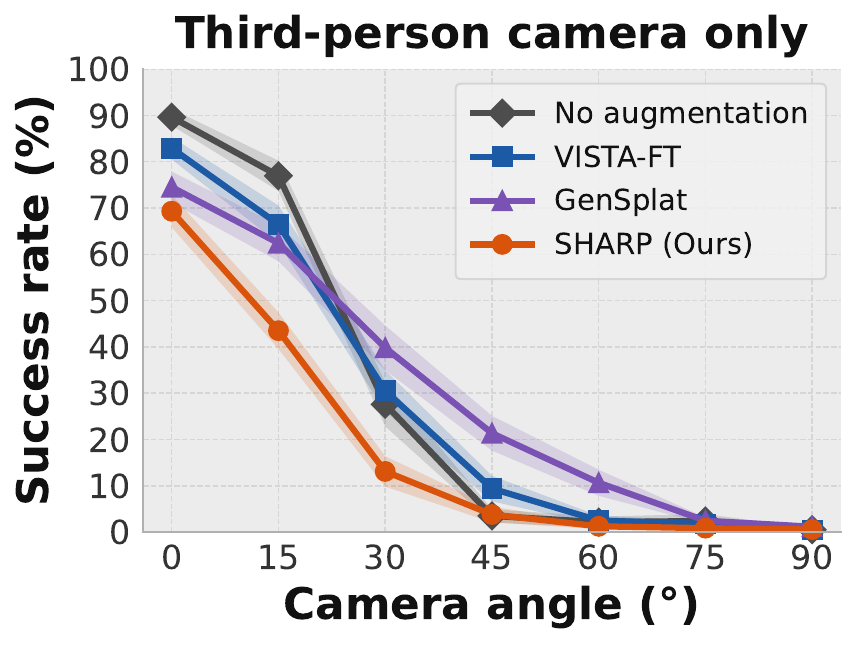}
\end{minipage}\hfill
\begin{minipage}[t]{0.48\linewidth}
\vspace{0pt}
\centering
\includegraphics[width=\linewidth]{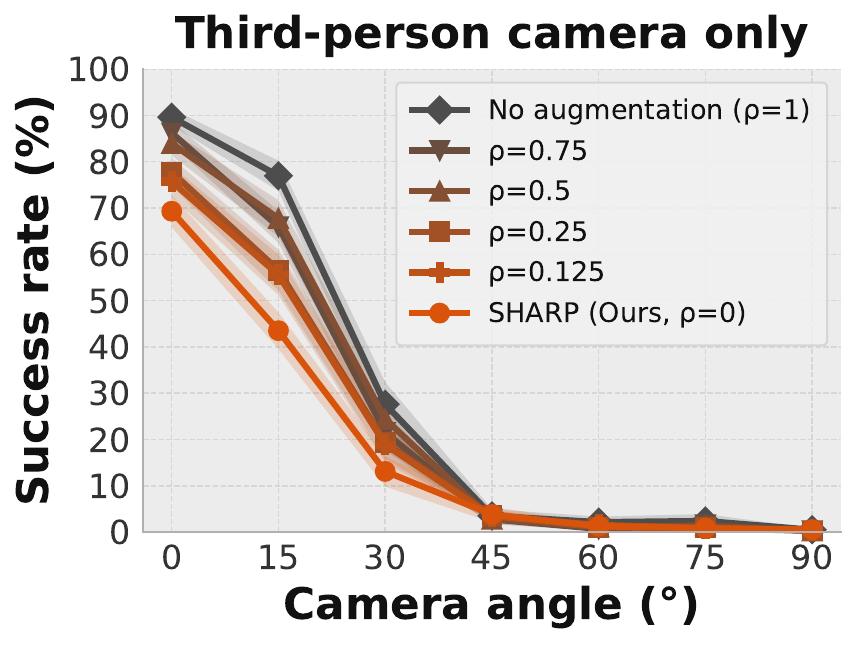}
\end{minipage}
\caption{\textbf{(Left)} Viewpoint generalization on LIBERO using only the third-person
camera images, with wrist images omitted during both finetuning and evaluation.
\textbf{(Right)} Mixing unaugmented images with SHARP-augmented images
without wrist observations on LIBERO.
Curves show mean success over 40 tasks; shaded bands denote $\pm1$ task-level SE.
All policies start from the checkpoint fully
finetuned without wrist inputs.}
\label{fig:main_camera_only}
\label{fig:nowrist_clean_mixing}
\end{figure}

We examine whether the benefits of SHARP and learned view-synthesis augmentation
persist when wrist images are unavailable, testing the role of stable wrist
observations in our hypothesis.
All four policies in \hyperref[fig:main_camera_only]{Figure~\ref*{fig:main_camera_only}} \textbf{(Left)} start
from a wrist-free checkpoint obtained by full finetuning for 25,000 updates, with zero wrist
pixels and a disabled wrist-image mask.
No augmentation, SHARP, VISTA-FT, and GenSplat are then finetuned for 1,000 updates using the same training
hyperparameters as their counterparts with wrist-camera input
(\hyperref[app:pi05_settings]{Appendix~\ref*{app:pi05_settings}}).

\noindent\textbf{Results.}~~
In \hyperref[fig:main_camera_only]{Figure~\ref*{fig:main_camera_only}} \textbf{(Left)}, SHARP does not improve average success over
No augmentation under this third-person-only training setup: it achieves 18.9\%
across the seven evaluated viewpoints, compared with 29.0\% for No augmentation.
VISTA-FT also falls below No augmentation at 27.7\%, while GenSplat reaches 30.3\%,
with gains concentrated at viewpoint shifts from $30^\circ$ to $60^\circ$.
SHARP, VISTA-FT, and GenSplat all perform substantially worse than their two-camera
counterparts at the corresponding viewpoints
(\hyperref[tab:libero_average_results]{Table~\ref*{tab:libero_average_results}}).

We also test whether mixing unaugmented images with SHARP-augmented images
can improve SHARP's success rate without wrist-camera input, using the same training setup and the mixing ratio $\rho$ defined in
\hyperref[app:suites]{Appendix~\ref*{app:suites}}. \hyperref[fig:nowrist_clean_mixing]{Figure~\ref*{fig:nowrist_clean_mixing}} \textbf{(Right)}
reports results on the seven azimuths from $0^\circ$ to $90^\circ$ in $15^\circ$ increments,
with 50 episodes per task.
At $\rho=0.5$, source-view success increases from 69.3\% to 84.0\%, and average
success increases from 18.9\% to 26.0\%.
Nevertheless, every tested mixing fraction remains below No augmentation in
average success (29.0\%). Mixing unaugmented images therefore mitigates the degradation without
yielding an average robustness advantage in this wrist-free setting.

Together with the analyses in \hyperref[sec:analysis]{Section~\ref*{sec:analysis}},
these results suggest that the gains from geometric augmentation rely on stable
wrist observations. The augmentations produced by SHARP, VISTA-FT, and GenSplat
do not necessarily reproduce actual viewpoint changes faithfully.
Stable wrist observations may help the policy tolerate these imperfect augmentations.
Without them, mismatches between augmented training images and observations at new
viewpoints may have a greater impact on control, which could explain the lower
performance when only third-person images are available.
These results do not contradict our hypothesis that geometric augmentation improves
viewpoint robustness when stable wrist observations are available
(\hyperref[sec:motivating]{Section~\ref*{sec:motivating}}).

\section{Ablation Protocols}
\label{app:ablation_protocols}

\subsection{Attention Measurement}
\label{app:attention_measurement}

For the camera-attention analyses in \hyperref[fig:motivating_attention]{Figure~\ref*{fig:motivating_attention}} and \hyperref[fig:attention_maps]{Figure~\ref*{fig:attention_maps}} \textbf{(Left)}, we measure
how much attention action tokens assign to third-person and wrist-image tokens.
The LIBERO analysis uses the same 600 source-view observations for Pretrained and the finetuned policies.
\hyperref[fig:motivating_attention]{Figure~\ref*{fig:motivating_attention}} compares Pretrained, No augmentation, and VISTA.
\hyperref[fig:attention_maps]{Figure~\ref*{fig:attention_maps}} \textbf{(Left)} reports changes from Pretrained for No augmentation, VISTA, VISTA-FT, GenSplat, and SHARP on RLBench and LIBERO.
We sample five frames from each of three demonstrations
per LIBERO task: one at the start and the others at 25\%, 50\%, 75\%, and 95\%
of the demonstration's length in timesteps.
Let $x_\tau$ denote the action-chunk variable supplied to the action expert at flow time $\tau$.
The action probe fixes $x_\tau=\mathbf{0}$ and $\tau=0.5$.
For each observation and camera stream, we sum attention over its image tokens and average over action queries,
all heads, and 18 layers to obtain $A_{\mathrm{third}}$ and $A_{\mathrm{wrist}}$.
We then compute the wrist-image attention share
$r=A_{\mathrm{wrist}}/(A_{\mathrm{third}}+A_{\mathrm{wrist}})$ for each observation,
average $r$ first within each task and then across tasks, and report the share in \%.
For changes from Pretrained, we compute $100(r-r_{\mathrm{pretrained}})$ on paired observations
before averaging within and across tasks, and report the result in percentage points.
Error bars show SE across task means.

\subsection{Camera-Input Controls}
\label{app:camera_input_controls}

\begingroup
\noindent\textbf{Third-person blackout.}~~
\hyperref[tab:mainblank_success]{Table~\ref*{tab:mainblank_success}} reports the absolute success rates underlying
\hyperref[fig:mainblank_drop]{Figure~\ref*{fig:mainblank_drop}} \textbf{(Right)}.
Normal uses both current camera images at the source viewpoint ($0^\circ$).
Black replaces only the third-person image with zeros at inference time,
retaining the current wrist image and all other inputs.
We average success equally over 40 LIBERO tasks, with 50 trials per task.
The drop is Normal minus Black in percentage points, computed before rounding.
The figure's error bars show the standard error of the 40 paired task-level drops.

\begin{table}[!t]
\centering
\captionsetup{justification=raggedright,singlelinecheck=false}
\begin{minipage}[t]{0.485\linewidth}
\vspace{0pt}
\caption{LIBERO success (\%) with normal and blacked-out third-person inputs.
Wrist inputs are retained; Drop is the decrease in percentage points.}
\label{tab:mainblank_success}
\end{minipage}\hfill
\begin{minipage}[t]{0.485\linewidth}
\vspace{0pt}
\caption{Strength-matched augmentation on LIBERO ($\pi_{0.5}$).
Mean $\pm$ SE over three seeds; each seed averages 40 tasks and four views ($\pm45^\circ$, $\pm75^\circ$).}
\label{tab:augmentation_strength_matched}
\end{minipage}
\par\smallskip
\begin{minipage}[t]{0.485\linewidth}
\vspace{0pt}
\centering
\small
\setlength{\tabcolsep}{3pt}
\renewcommand{\arraystretch}{1.0}
\begin{tabular*}{\linewidth}{@{\extracolsep{\fill}}lrrr@{}}
\toprule
\textbf{Method} & \makecell{\textbf{Normal}\\\textbf{(\%)}} & \makecell{\textbf{Black}\\\textbf{(\%)}} & \makecell{\textbf{Drop}\\\textbf{(pp)}} \\
\midrule
No augmentation & 96.95 & 54.00 & 42.95 \\
VISTA & 93.20 & 83.45 & 9.75 \\
GenSplat & 94.20 & 78.10 & 16.10 \\
\midrule
SHARP & 94.10 & 85.25 & 8.85 \\
\bottomrule
\end{tabular*}
\end{minipage}\hfill
\begin{minipage}[t]{0.485\linewidth}
\vspace{0pt}
\begingroup
\centering
\small
\setlength{\tabcolsep}{8pt}
\renewcommand{\arraystretch}{1.0}
\begin{tabularx}{\linewidth}{@{}>{\columncolor{white}[0pt][\tabcolsep]}l>{\raggedleft\arraybackslash}>{\columncolor{white}[\tabcolsep][0pt]}X@{}}
\toprule
\textbf{Augmentation} & \textbf{Success (\%)} \\
\midrule
No augmentation & $66.0\pm0.2$ \\
Random crop & $85.4\pm0.3$ \\
Affine & $84.1\pm0.5$ \\
Random masking & $84.0\pm0.1$ \\
\midrule
\rowcolor{sky_blue!55}
\textbf{SHARP} & $\mathbf{87.9\pm0.1}$ \\
\bottomrule
\end{tabularx}
\par
\endgroup

\end{minipage}
\end{table}

\par
\endgroup

\noindent\textbf{Wrist-only reference and oracle.}~~
For the comparison in \hyperref[fig:wrist_only_comparison]{Figure~\ref*{fig:wrist_only_comparison}} \textbf{(Right)}, we train a wrist-only
reference and a target-view oracle using the same pretrained checkpoint and
finetuning hyperparameters as the other $\pi_{0.5}$ LIBERO experiments
(\hyperref[app:pi05_settings]{Appendix~\ref*{app:pi05_settings}}).
The wrist-only reference uses the same source demonstrations.
It blacks out the third-person image during both training and evaluation
while retaining wrist images and instruction inputs.
Unlike the inference-time Black intervention, this policy is trained separately.
It is evaluated once, yielding the horizontal reference in the figure.
For the oracle, we render demonstration observations in the simulator at each
target camera angle and finetune a separate policy on the resulting target-view data.
Each policy is evaluated at the same camera angle used for training, providing
a reference for performance when target-view demonstrations are available.

\subsection{Augmentation Controls}
\label{app:augmentation_controls}

\begin{figure}[htbp]
\centering
\includegraphics[width=\linewidth]{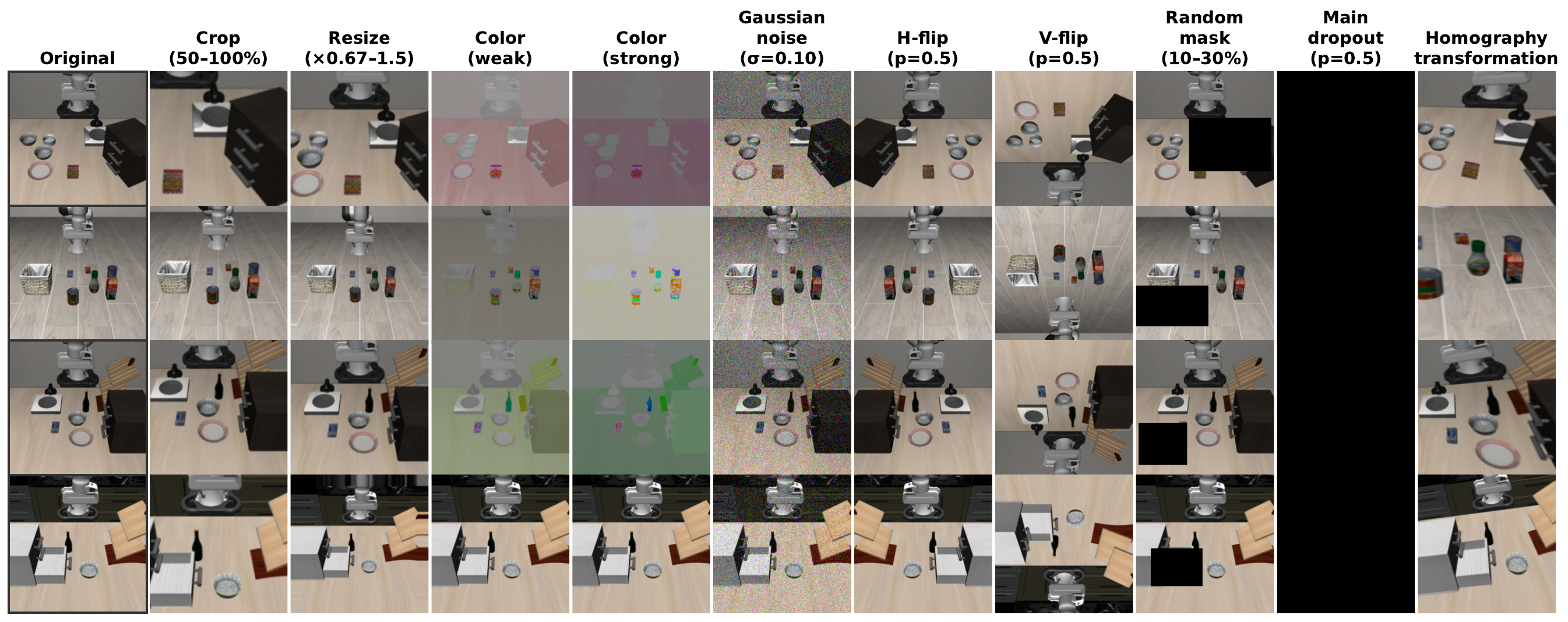}
\caption{Sample third-person images for the augmentation-type ablation in
\hyperref[tab:strength]{Table~\ref*{tab:strength}}.
Each row shows the same source frame under the different augmentations, with the original
image in the first column and SHARP's homography transformation in the last.
The dropout and flip columns show transformed samples. Each transformation is applied
with probability 0.5 during training.}
\label{fig:augmentation_samples}
\end{figure}

For the augmentation comparison in \hyperref[tab:strength]{Table~\ref*{tab:strength}}, all finetuned policies
use the same source demonstrations, checkpoint, optimizer, LoRA configuration,
and training budget (\hyperref[app:pi05_settings]{Appendix~\ref*{app:pi05_settings}}).
These augmentations modify only the third-person training images, retaining wrist images and
action labels. No augmentation finetunes on the source images without additional
perturbations. Crop extracts a randomly positioned square region, with its side length
sampled uniformly between 50\% and 100\% of the original, and resizes it to the
original resolution. Resize scales the image about its center by a factor sampled
log-uniformly between $2/3$ and $1.5$, filling uncovered borders by repeating edge pixels.
Color (weak) and Color (strong) apply color augmentation at two intensity levels.
Noise adds independent
zero-mean Gaussian noise to each pixel and color channel, with standard deviation
0.10 on the $[0,1]$ intensity scale, and clips the result to this range.
Horizontal flip and Vertical flip apply their respective reflection with probability
0.5. Random mask covers 10--30\% of each image with a randomly placed black rectangle. Dropout replaces the entire
third-person image with a black image with probability 0.5. SHARP applies the homography
augmentation specified in \hyperref[app:homography_sampling]{Appendix~\ref*{app:homography_sampling}}.
These perturbations are sampled independently for each frame.
At evaluation, all controls receive both current camera images without these perturbations.
\hyperref[fig:augmentation_samples]{Figure~\ref*{fig:augmentation_samples}} illustrates each image transformation.

\begingroup
For \hyperref[tab:augmentation_strength_matched]{Table~\ref*{tab:augmentation_strength_matched}},
we measure perturbations on 400 source frames at $224\times224$ resolution.
Mean induced flow is the mean Euclidean distance between an output pixel and
its corresponding source-image coordinate, computed analytically from the
geometric transformation and averaged over pixels and frames.
Pixel L1 is the mean absolute image difference over pixels and RGB channels
on the $[0,1]$ intensity scale.
Crop and affine are calibrated by mean flow; masking is calibrated by L1.
Mean flow measures the spatial displacement induced by crop and affine
transformations. Masking changes pixel values without moving their locations,
so flow cannot capture its perturbation strength; we therefore use pixel L1
to measure the resulting image change.
Mean flow is 40.4\,px for SHARP, 40.5\,px for crop, and 40.2\,px for affine;
mean pixel L1 is 0.139 for both SHARP and masking.
For crop, we select a square region and resize it to the original image size.
Its side length is sampled uniformly between 31.25\% and 100\% of the
original image side length.
For masking, we hide a rectangular region whose area is sampled uniformly
between 20.63\% and 40.62\% of the total image area.
For affine augmentation, we combine rotation, shear, resizing, and translation.
The rotation angle is sampled uniformly from $[-13.125^\circ,13.125^\circ]$,
and the shear angle from $[-17.5^\circ,17.5^\circ]$.
Horizontal and vertical translations are each sampled uniformly between
$-17.5\%$ and $+17.5\%$ of the image width.
Resizing changes both the overall scale $s$ and the aspect ratio $r$.
We sample $s$ from $[1.25^{-1.75},1.25^{1.75}]$ and
$r$ from $[1.20^{-1.75},1.20^{1.75}]$, uniformly in log space.
These controls are applied independently to each third-person frame with
probability one, retaining wrist observations and action labels.
We use three training seeds, 1,000 updates, batch size 64,
and LoRA rank 32, evaluating 50 episodes per task and viewpoint.
We average over tasks and viewpoints within each seed, then report the
mean and SE across seeds.
\endgroup

\section{One-Shot Viewpoint Adaptation}
\label{app:one_shot_details}

Although SHARP requires no target-view demonstrations, a small amount of target-view
data may be available at deployment and provide useful information about the new viewpoint.
This motivates examining whether homography augmentation can also improve performance
when combined with one-shot adaptation.
In this section, we extend SHARP to this setting and compare it with existing adaptation
methods.

\subsection{Problem Setting}
\label{app:one_shot_setting}
Let $\mathcal{T}=\{T_1,T_2,\ldots,T_N\}$ denote a set of tasks that a pretrained policy
can perform under the source camera viewpoint.
Let $\mathcal{D}_{\mathrm{src}}$ and $\mathcal{D}_{\mathrm{tgt}}$ denote successful demonstrations recorded at
$v_{\mathrm{src}}$ and $v_{\mathrm{tgt}}$, respectively, with the wrist camera, embodiment, and
action coordinates unchanged. The source-only setting assumes $\mathcal{D}_{\mathrm{tgt}}=\emptyset$.

Following DART~\citep{2026_kang_dart}, one-shot adaptation uses a single target demonstration
of task $T_j\in\mathcal{T}$ to recover performance across $\mathcal{T}$ under the same viewpoint change.
DART uses only source and target demonstrations of $T_j$.
SHARP jointly finetunes on $\mathcal{D}_{\mathrm{src}}$ and $\mathcal{D}_{\mathrm{tgt}}$ with either the same source
demonstrations as DART or one source demonstration per task in $\mathcal{T}$.
Access to source demonstrations across tasks is a natural assumption when the data used
to train the source policy are retained. Reusing these demonstrations provides broader
source-task coverage without requiring additional target-view data collection.

We retain the source loss $\mathcal{L}_s$ from \hyperref[eq:source_loss]{Equation~\ref*{eq:source_loss}}
and add the target-view loss
\begin{equation}
    \mathcal{L}_t(\theta)
      = \mathbb{E}_{(o_t,a_{t:t+H})\sim\mathcal{D}_{\mathrm{tgt}}}
         [\mathcal{L}_{\mathrm{FM}}(\theta,o_t,a_{t:t+H})].
\end{equation}
Each update draws half of its samples from $\mathcal{D}_{\mathrm{src}}$ and half from $\mathcal{D}_{\mathrm{tgt}}$
and minimizes $\mathcal{L}_s+\mathcal{L}_t$. Homography augmentation applies only to the source images.

\subsection{Experimental Setup}

\subsubsection{LIBERO Task Groups}
\label{app:one_shot_tasks}

Following the scene-wise LIBERO protocol of \citet{2026_kang_dart}, each task group contains five
target-view demonstrations, one per scene category
(\hyperref[tab:task_groups]{Table~\ref*{tab:task_groups}}). The source set is shared across task groups.

\begin{table}[!t]
\caption{Target-demo task groups. Short descriptions identify each task. Each cell contributes
one demonstration.}
\label{tab:task_groups}
\centering
\small
\setlength{\tabcolsep}{7pt}
\renewcommand{\arraystretch}{1.15}
\begin{tabularx}{\linewidth}{@{}>{\bfseries}l|*{3}{>{\raggedright\arraybackslash}X}@{}}
\toprule
\textbf{Scene} & \textbf{Group 1} & \textbf{Group 2} & \textbf{Group 3} \\
\midrule
Living room & Alphabet soup and tomato sauce into basket & Alphabet soup and cream cheese box into basket & Cream cheese box and butter into basket\vspace{0.7em} \\
Kitchen & Turn on stove and place moka pot on it & Bowl into bottom drawer and close it & Yellow/white mug into microwave and close it\vspace{0.7em} \\
Study & Book into back compartment of caddy & Book into back compartment of caddy & Book into back compartment of caddy\vspace{0.7em} \\
Floor & Alphabet soup into basket & Ketchup into basket & BBQ sauce into basket\vspace{0.7em} \\
Tabletop & Bowl between plate and ramekin onto plate & Open middle drawer & Bowl in top drawer onto plate \\
\bottomrule
\end{tabularx}
\end{table}

\subsubsection{Camera Configurations}
\label{app:one_shot_cameras}
\begin{figure}[!t]
\centering
\begin{minipage}[t]{0.43\linewidth}
\vspace{0pt}
\centering
\includegraphics[width=\linewidth]{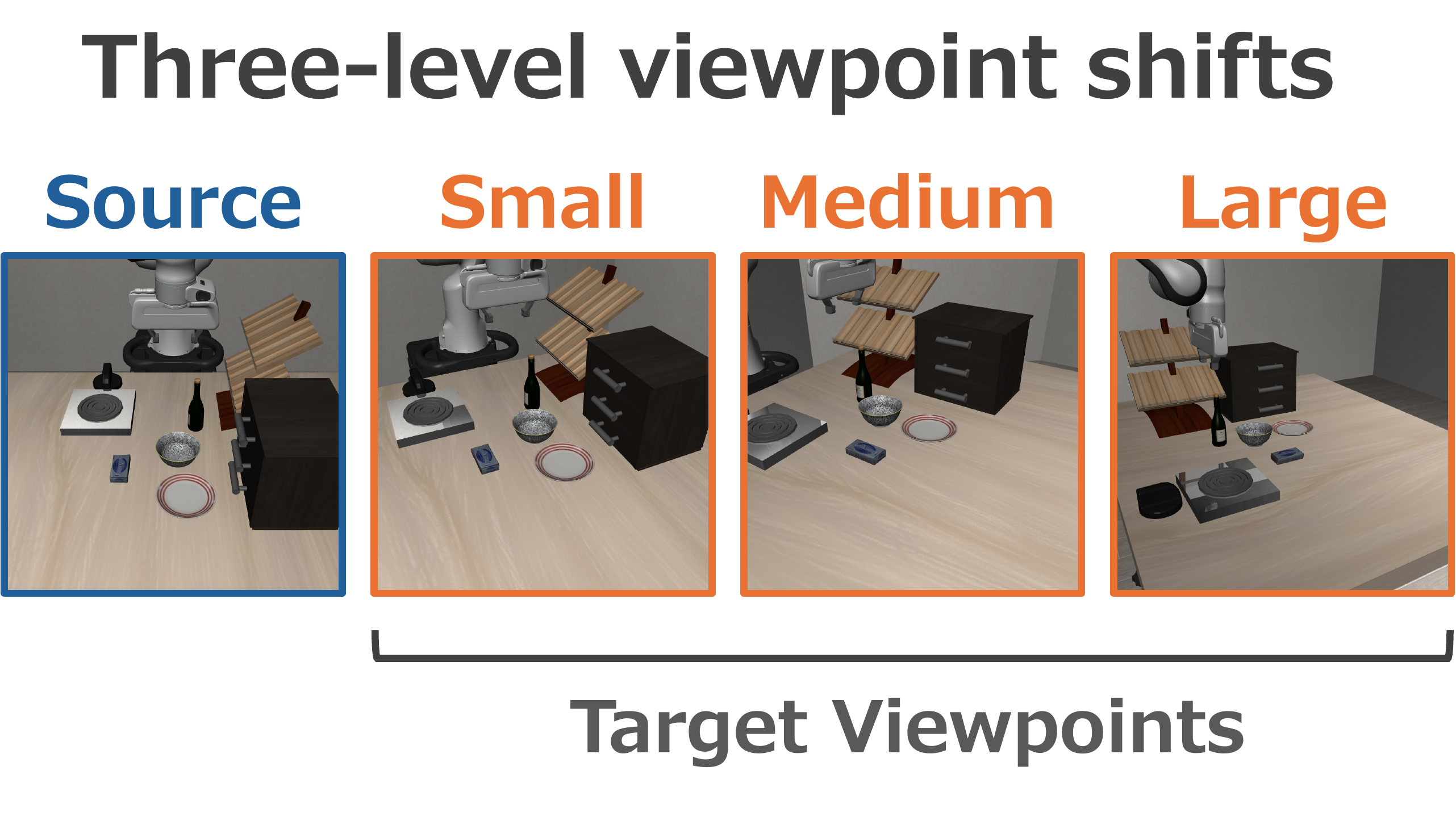}
\caption{LIBERO source view and the Small, Medium, and Large target viewpoints used for
one-shot adaptation.}
\label{fig:discrete_viewpoints}
\end{minipage}\hfill
\begin{minipage}[t]{0.54\linewidth}
\vspace{0pt}
\centering
\captionof{table}{Third-person camera pose changes from the source view on LIBERO.
The displacement vector is $\Delta\mathbf{p}=(\Delta x,\Delta y,\Delta z)^\top$.
Position offsets and displacement norms are in meters. Rotation reports the range
of relative rotation angles across scenes, in degrees.}
\label{tab:camera_offsets}
\small
\setlength{\tabcolsep}{2.5pt}
\begin{tabular}{@{}cccccc@{}}
\toprule
\textbf{View} & $\Delta x$ & $\Delta y$ & $\Delta z$ & $\|\Delta\mathbf{p}\|$ & \makecell{\textbf{Rotation}\\($^\circ$)} \\
\midrule
Original & 0.0 & 0.0 & 0.0 & 0.000 & 0.0 \\
Small & 0.0 & 0.3 & $-0.1$ & 0.316 & 19.4--33.4 \\
Medium & $-0.2$ & 0.7 & $-0.2$ & 0.755 & 46.5--70.6 \\
Large & $-1.2$ & 1.0 & $-0.2$ & 1.575 & 107.4--128.0 \\
\bottomrule
\end{tabular}
\end{minipage}
\end{figure}

Following DART~\citep{2026_kang_dart}, we use scene-specific Small, Medium, and Large shifts
(\hyperref[fig:discrete_viewpoints]{Figure~\ref*{fig:discrete_viewpoints}}), with third-person camera
offsets in \hyperref[tab:camera_offsets]{Table~\ref*{tab:camera_offsets}} and corresponding orientation changes.

\subsubsection{Baselines}
\textbf{Pretrained} evaluates the publicly released $\pi_{0.5}$ LIBERO checkpoint without additional finetuning.
\textbf{One-shot FT} uses full-parameter or LoRA~\citep{2021_hu_lora}
finetuning on a single target-view demonstration per scene.
\textbf{FLA}~\citep{2026_li_fla} adapts the visual backbone using the same demonstration budget.
\textbf{RETAIN}~\citep{2026_yadav_retain} merges the model finetuned on the target domain
with the pretrained model to preserve pretrained capabilities.
\textbf{DART}~\citep{2026_kang_dart} extracts a transferable domain-specific update from paired
source- and target-domain finetuning updates.

All adaptation methods use the same five target-view demonstrations. One-shot FT, FLA, and RETAIN
use only these demonstrations, while DART and SHARP additionally use the source-view demonstrations
described in \hyperref[app:one_shot_setting]{Appendix~\ref*{app:one_shot_setting}}.

\subsubsection{Training and Evaluation Details}
\label{sec:one_shot_implementation}

For One-shot FT (LoRA) and SHARP, we apply rank-32 LoRA to the vision encoder,
language backbone, and action expert, following the configuration in
\hyperref[app:pi05_settings]{Appendix~\ref*{app:pi05_settings}}.

FLA instead uses rank-16 adaptation of the visual backbone.
DART forms its domain update from separate full finetuning runs on the five source and five target
demonstrations.

All one-shot runs train for 1,000 updates, except FLA, which trains for 1,500.
Full finetuning, the DART finetuning runs, and target-only LoRA use batch size 64, and FLA uses 32.
SHARP uses a batch size of 64, with 32 target-view and 32 source-view samples per update.
Its ablation without homography augmentation uses the same batch composition.
SHARP results use the same homography distribution as the source-only setting, specified in
\hyperref[app:homography_sampling]{Appendix~\ref*{app:homography_sampling}}.

We tune the RETAIN and DART coefficients on LIBERO-Long under the Medium viewpoint shift
using task group 1, then fix them across all evaluations.

We evaluate each adapted policy on all 40 LIBERO tasks, including the 35 tasks without target demonstrations.
We average adapted-policy results over the three task groups of
\hyperref[app:one_shot_tasks]{Appendix~\ref*{app:one_shot_tasks}}.

\subsection{Results}
\label{sec:one_shot}

\subsubsection{Comparison with Baselines}

\begin{table}[t]
\caption{Success rates across viewpoint-shift scales on LIBERO (\%). Results for adapted policies are averaged
over three task groups. All adapted policies use the same five target demonstrations, one per scene.
SHARP (5 source demos) uses the same source demonstrations as DART, while SHARP (40 source demos) uses one per task.
Both SHARP variants use the same homography range as the source-only setting.
Green denotes the average gain over
the strongest baseline in percentage points.}
\label{tab:one_shot}
\label{tab:main_results}
\begin{center}
{
\renewcommand{\arraystretch}{1.05}
\small
\newcommand{\tableonewidth}{0.9\linewidth}
\begin{tabularx}{\tableonewidth}{
  >{\hsize=1.8\hsize\linewidth=\hsize\centering\arraybackslash}X|
  *{3}{>{\hsize=.65\hsize\linewidth=\hsize\centering\arraybackslash}X}|
  >{\hsize=1.25\hsize\linewidth=\hsize\centering\arraybackslash}X}
\toprule
\textbf{Method} & \textbf{Small} & \textbf{Medium} & \textbf{Large} & \makecell{\textbf{Avg.}\\\textbf{Success}} \\
\midrule
Pretrained & 89.2 & 64.4 & 11.8 & 55.1 \\
One-shot FT (full) & 41.1 & 27.0 & 21.9 & 30.0 \\
One-shot FT (LoRA) & 89.7 & 79.2 & 60.8 & 76.6 \\
FLA~\citep{2026_li_fla} & 91.3 & 76.4 & 49.3 & 72.3 \\
RETAIN~\citep{2026_yadav_retain} & 86.6 & 70.9 & 43.8 & 67.1 \\
DART~\citep{2026_kang_dart} & 91.7 & 78.2 & 61.3 & 77.1 \\
\midrule
\rowcolor{sky_blue!55}
\textbf{SHARP} (5 source demos) & 87.7 & 82.8 & 76.9 & 82.5\;\textcolor{cb_green}{(+5.4)} \\
\rowcolor{sky_blue!55}
\textbf{SHARP} (40 source demos) & 91.2 & 85.1 & 79.7
    & \textbf{85.3}\;\textcolor{cb_green}{(+8.2)} \\
\bottomrule
\end{tabularx}
}
\end{center}
\end{table}

In \hyperref[tab:one_shot]{Table~\ref*{tab:one_shot}}, SHARP with 40 source demonstrations achieves \textbf{85.3\%} average success,
exceeding the strongest baseline, DART, by 8.2 percentage points,
with its largest gain under the Large shift.
At matched demonstration budgets, five-demo SHARP exceeds DART by 5.4 percentage points on average,
although it performs worse on Small. Increasing SHARP's source set to 40 demonstrations adds
2.8 percentage points.
These results show that combining one-shot adaptation with homography augmentation
of source-view demonstrations outperforms the existing adaptation methods in average success rate.

\subsubsection{Contribution of the Homography Transformation}
To test whether homography augmentation contributes beyond access to more source data,
we compare SHARP with and without it using the same 40 source and five target
demonstrations (\hyperref[tab:homography_ablation]{Table~\ref*{tab:homography_ablation}}).
Simply adding source demonstrations without homography augmentation reduces average success
from 76.6\% for target-only One-shot FT (LoRA)
(\hyperref[tab:one_shot]{Table~\ref*{tab:one_shot}}) to 73.1\%, with lower success at all three shift scales.
Combining the source demonstrations with homography augmentation raises average success to 85.3\%,
exceeding One-shot FT (LoRA) by 8.7 percentage points.
The largest gain over training on source and target data without homography occurs under
the Large shift (54.3\% to 79.7\%).
These results show that source-data reuse improves one-shot adaptation when combined with
homography augmentation in this setting.

\begin{table}[t]
\caption{Effect of the additional homography transformation in one-shot adaptation.
Both rows use 40 source demonstrations, five target demonstrations, 32+32 samples per update,
and identical training settings.}
\label{tab:homography_ablation}
\begin{center}
\small
\begin{tabular}{c|ccc|c}
\toprule
\textbf{Method} & \textbf{Small} & \textbf{Medium} & \textbf{Large} & \textbf{Avg.} \\
\midrule
\textbf{SHARP} (w/o homography transformation) & 89.1 & 76.0 & 54.3 & 73.1 \\
\rowcolor{sky_blue!55}
\textbf{SHARP} & 91.2 & 85.1 & 79.7
    & \textbf{85.3} \\
\bottomrule
\end{tabular}
\end{center}
\end{table}

\subsubsection{Results by Benchmark Suite}
\hyperref[tab:suite_results]{Table~\ref*{tab:suite_results}} breaks down
\hyperref[tab:one_shot]{Table~\ref*{tab:one_shot}} by suite and viewpoint shift.

\begin{table}[htbp]
\caption{LIBERO success rates by suite and viewpoint shift (\%). Target-adapted policies report means over three task groups. Pretrained is evaluated without additional finetuning. Average equally weights the four suites, matching \hyperref[tab:one_shot]{Table~\ref*{tab:one_shot}}.}
\label{tab:suite_results}
\begin{center}
\renewcommand{\arraystretch}{1.05}
\begin{tabular}{c|cccc|c}
\toprule
 & \multicolumn{5}{c}{\textbf{Novel viewpoints (success rate, \%)}} \\
\cmidrule(l){2-6}
\multicolumn{1}{c|}{\textbf{Method}} & \textbf{Spatial} & \textbf{Object} & \textbf{Goal} & \textbf{Long} & \textbf{Average} \\
\midrule
\multicolumn{6}{@{}l}{\textbf{Small viewpoint shift}} \\
\midrule
Pretrained & 92.2 & 95.6 & 85.4 & 83.6 & 89.2 \\
One-shot FT (full) & 63.5 & 35.4 & 39.5 & 25.8 & 41.1 \\
One-shot FT (LoRA) & 97.5 & 95.0 & 83.5 & 82.9 & 89.7 \\
FLA~\citep{2026_li_fla} & 97.8 & 96.5 & 84.7 & 86.3 & 91.3 \\
RETAIN~\citep{2026_yadav_retain} & 95.7 & 90.1 & 79.7 & 80.9 & 86.6 \\
DART~\citep{2026_kang_dart} & 97.6 & 97.5 & 83.5 & 88.2 & \textbf{91.7} \\
\midrule
\rowcolor{sky_blue!55}
\textbf{SHARP} (5 demos) & 97.2 & 96.7 & 79.1 & 77.9 & 87.7 \\
\rowcolor{sky_blue!55}
\textbf{SHARP} (40 demos) & 97.4 & 97.6 & 84.5 & 85.2 & 91.2 \\
\midrule
\multicolumn{6}{@{}l}{\textbf{Medium viewpoint shift}} \\
\midrule
Pretrained & 68.2 & 84.8 & 74.4 & 30.0 & 64.4 \\
One-shot FT (full) & 38.6 & 28.5 & 23.7 & 17.3 & 27.0 \\
One-shot FT (LoRA) & 84.2 & 96.1 & 72.3 & 64.1 & 79.2 \\
FLA~\citep{2026_li_fla} & 83.7 & 95.0 & 68.6 & 58.2 & 76.4 \\
RETAIN~\citep{2026_yadav_retain} & 78.6 & 86.5 & 62.1 & 56.3 & 70.9 \\
DART~\citep{2026_kang_dart} & 82.9 & 96.1 & 76.0 & 57.7 & 78.2 \\
\midrule
\rowcolor{sky_blue!55}
\textbf{SHARP} (5 demos) & 91.5 & 96.7 & 76.7 & 66.3 & 82.8 \\
\rowcolor{sky_blue!55}
\textbf{SHARP} (40 demos) & 91.0 & 96.7 & 82.5 & 69.9 & \textbf{85.1} \\
\midrule
\multicolumn{6}{@{}l}{\textbf{Large viewpoint shift}} \\
\midrule
Pretrained & 10.2 & 0.2 & 31.0 & 5.6 & 11.8 \\
One-shot FT (full) & 29.5 & 29.3 & 13.6 & 15.4 & 21.9 \\
One-shot FT (LoRA) & 65.5 & 84.1 & 45.4 & 48.4 & 60.8 \\
FLA~\citep{2026_li_fla} & 47.9 & 58.1 & 45.1 & 46.0 & 49.3 \\
RETAIN~\citep{2026_yadav_retain} & 37.8 & 66.1 & 32.1 & 39.2 & 43.8 \\
DART~\citep{2026_kang_dart} & 60.3 & 85.4 & 46.7 & 52.9 & 61.3 \\
\midrule
\rowcolor{sky_blue!55}
\textbf{SHARP} (5 demos) & 83.6 & 95.7 & 71.2 & 56.9 & 76.9 \\
\rowcolor{sky_blue!55}
\textbf{SHARP} (40 demos) & 90.3 & 92.7 & 73.5 & 62.2 & \textbf{79.7} \\
\bottomrule
\end{tabular}
\end{center}
\end{table}

\end{document}